\pdfoutput=1
\documentclass[sigconf,nonacm]{aamas}

\usepackage{algorithm}
\usepackage{algorithmic}
\usepackage{chngcntr}
\setcopyright{none}
\renewcommand\footnotetextcopyrightpermission[1]{}

\title[Successor Targets for Representation Alignment]{Successor Targets for Representation Alignment in Decoder-Free World Models}

\author{Zeqiang Zhang$^{1}$, Zhao Yang$^{2}$, Fabian Wurzberger$^{1}$,\\ Vincent Fran\c{c}ois-Lavet$^{2}$, Arne Peter Raulf$^{3}$, Daniel Alexander Braun$^{1}$}
\affiliation{%
  \institution{$^{1}$Universit\"at Ulm, Institut f\"ur Neuroinformatik}
  \institution{$^{2}$Vrije Universiteit Amsterdam}
  \institution{$^{3}$German Aerospace Center (DLR)}\city{}\country{}}

\begin{abstract}
A representation-learning target commits a world model to a temporal horizon, yet current objectives rarely require latent states to capture structure that stays stable over long timescales: reconstruction and embedding-alignment objectives ground the target in the current frame, and predictive variants look one step ahead or at the individual steps of a short fixed window. However, many embodied tasks are governed by slowly drifting hidden factors, visible only through noisy instantaneous cues. We treat this horizon as an explicit choice for decoder-free world models. Replacing instantaneous embedding alignment with a $\gamma$-discounted successor-alignment target yields a spectrum of objectives with two familiar endpoints: $\gamma=0$ recovers the instantaneous R2-Dreamer objective exactly, while the limit $\gamma \rightarrow 1$ yields a Barlow-Twins form of Slow Feature Analysis. We propose \stream{}, which instantiates the interior of this spectrum inside a split RSSM, pairing a fast stream for reactive control with a slow stream that low-passes a bootstrapped successor target into a stable task context. Empirically, \stream{} outperforms or matches baselines on most tasks in slow-context DMC and Meta-World, and on standard benchmarks where no slow factor exists, it stays close to R2-Dreamer. Probing analyses show that the split routes the slow context into the slow stream, and that this structure remains more stable throughout multi-step imagination compared to single-horizon baselines.
\end{abstract}

\keywords{Reinforcement learning, World models, Successor representations, Slow feature analysis}

\newcommand{\E}{\mathbb{E}}
\newcommand{\R}{\mathbb{R}}
\newcommand{\BT}{\mathrm{BT}}
\newcommand{\sg}{\mathrm{sg}}

\newcommand{\Corr}{\mathrm{Corr}}
\newcommand{\code}[1]{\texttt{#1}}
\DeclareMathOperator{\KL}{KL}
\newcommand{\stream}{\textsc{Stream}}

\newcommand{\Var}{\operatorname{Var}}

\fancypagestyle{arxiv}{\fancyhf{}\fancyfoot[C]{\small\thepage}}

\begin{document}
\pagestyle{arxiv}
\addtocontents{toc}{\protect\setcounter{tocdepth}{-1}}

\maketitle
\thispagestyle{arxiv}

\section{Introduction}
\label{sec:intro}
Latent-space world models in model-based RL~\citep{m2023model} learn compact representations of high-dimensional observations together with a forward dynamics model, enabling agents to learn behaviors entirely in imagination, either by training policies on imagined rollouts~\citep{hafner2025mastering} or by planning through the learned dynamics~\citep{hansen2024tdmpc}. The dominant recipe shapes the latent state with a reconstruction objective: an encoder compresses each observation into a latent, and a decoder is trained to reproduce the observation from it. However, reconstruction is a demanding target. It forces the latent to retain every pixel-level detail, including textured backgrounds, distractors, and task-irrelevant content, and thus spends representational capacity on information that is useless, or even harmful, for control~\citep{wang2022denoised,fu2021learning,zhang2020learning}.

A growing line of work removes the decoder from this recipe and shapes the latent state by aligning a projection of it to encoder embeddings~\citep{morihira2026rdreamer, maes2026leworldmodel}. These objectives differ in what they predict but agree on how far ahead they look: reconstruction and embedding alignment ground the target in the current observation, while variants such as next-latent dynamics~\citep{ni2024bridging}, next-embedding prediction~\citep{bredis2026next} and video JEPA~\citep{bardes2024revisiting} ground it a single step ahead. Multi-step predictive objectives look further, but they predict the individual latents inside a fixed window: SPR unrolls a latent transition model for five steps~\citep{schwarzer2021spr}, and TWISTER adds contrastive prediction at ten offsets to a reconstruction-based world model~\citep{burchi2025twister}. In all of these, every target is the content of one particular frame, and none is designed to represent structure that persists over long timescales. However, many tasks may depend on hidden parameters that drift slowly, such as a target that slowly drifts out of view, and are observable only through noisy, instantaneous signals.
Such tasks make two demands at once: integrating observations over time to filter the noise, and exploiting the slow structure rather than chasing it frame by frame.

This motivates treating the temporal horizon itself as a design axis. We introduce \stream{} (\textbf{S}uccessor \textbf{T}argets for \textbf{RE}presentation \textbf{A}lignment \textbf{M}odels), a decoder-free world model for model-based RL that aligns latent projections to discounted successor embeddings, defined as exponentially weighted averages of future encoder embeddings in the spirit of the successor representation~\citep{barreto2017successor}. Averaging over the future is exactly what the two demands call for: slowly drifting factors survive the exponentially weighted sum while zero-mean per-frame noise is suppressed, so the target itself integrates over time and retains the persistent structure that instantaneous and one-step objectives discard. A single parameter $\gamma$ spans a spectrum with familiar endpoints: $\gamma=0$  gives instantaneous embedding alignment (the objective of R2-Dreamer, i.e. focusing only on the current frame), and $\gamma \rightarrow 1$ converges to Slow Feature Analysis (SFA)~\citep{wiskott2002slow}, i.e. retaining only what stays stable across many frames. \stream{} instantiates this spectrum inside a split RSSM~\citep{hafner2019learning}: a fast stream is trained for reactive control while a slow stream is aligned to the discounted successor target. \textbf{Our contributions are}:
\begin{itemize}
    \item We propose discounted successor embeddings as representation targets for decoder-free world models, making the temporal horizon of the representation objective an explicit and tunable design axis.

    \item We introduce \texttt{ChronoControl}, a diagnostic task whose reward depends on a slowly drifting hidden context, isolating whether a world model both represents and acts on that context.
    \item Across 10 DMC-Visual and 5 Meta-World slow-context variants, \stream{} outperforms or matches three strong baselines. Detailed analyses and ablations attribute the gains to the successor-target objective and to the split between the fast and slow streams.
\end{itemize}

\begin{figure*}[t!]
    \centering
    \includegraphics[width=1\linewidth]{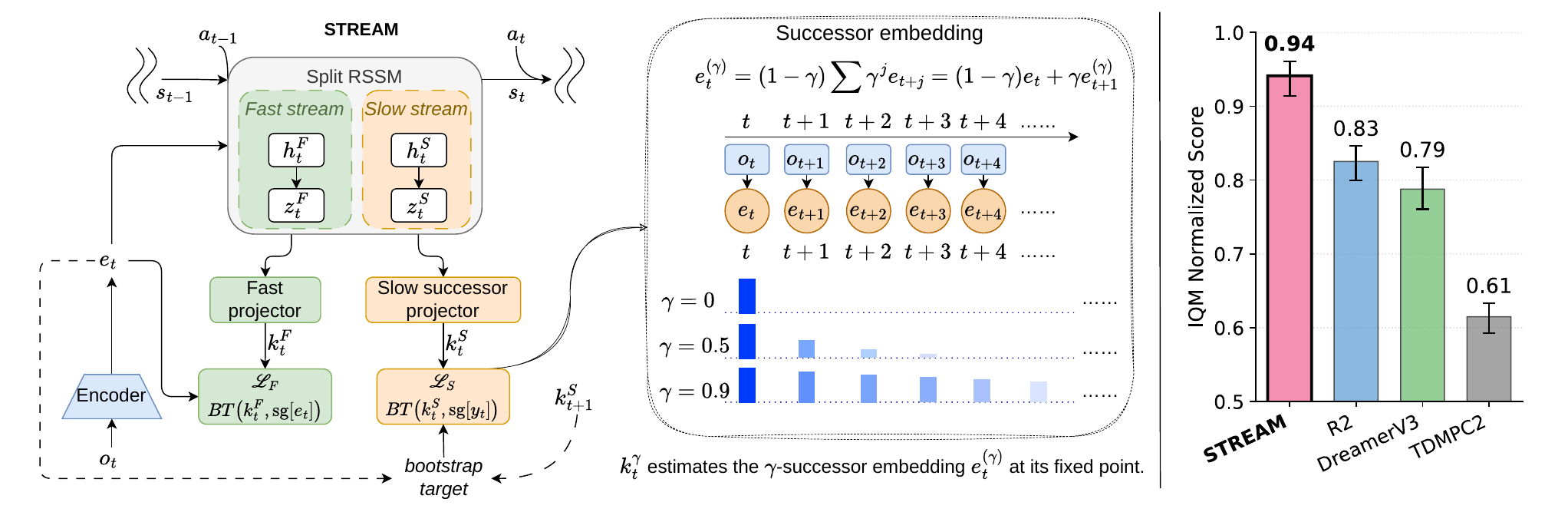}
    \caption{\textbf{\stream{} and its multi-discount successor alignment.}
\emph{Left:} \stream{} splits the RSSM into a fast and a slow stream.
Each stream reads an encoder embedding $e_t$ and produces a readout: the fast readout $k_t^F$ is aligned to the instantaneous embedding ($\gamma_F{=}0$), while the slow readout $k_t^S$ is trained against a semi-gradient bootstrap target $y_t^\gamma=(1-\gamma)e_t+\gamma\,k_{t+1}^\gamma$ under a Barlow-Twins loss.
\emph{Middle:} unrolling the bootstrap recursion shows that $k_t^\gamma$ estimates the discounted successor embedding $e_t^{(\gamma)}$, whose effective horizon is set by $\gamma$.
\emph{Right:} aggregate performance (Interquartile Mean [IQM] of per-task max-normalized return; see \citet{agarwal2021deep}) over 15 moving-target DMC and Meta-World tasks; \stream{} leads all baselines. }
    \label{fig:fig_overview}
\end{figure*}
\section{Background}
\label{sec:background}

\paragraph{Problem setting.}
We consider control from pixels, formulated as a POMDP
\citep{vincent2018introduction,andrew2018reinforcement, KAELBLING199899}: the agent receives a visual observation $o_t$, acts by $\pi(a_t\mid o_t)$, and maximizes the expected
discounted return $\mathbb{E}_\pi[\sum_t \gamma_r^t r_t]$ with a fixed reward discount factor $\gamma_r$.

\paragraph{Dreamer-style latent world models.}
Dreamer~\citep{hafner2020dream} learns a recurrent state-space model (RSSM)~\citep{hafner2019learning} and trains policies by rolling this model forward in latent space. Given an image observation $o_t$, the encoder produces $e_t=f_\phi^{\rm enc}(o_t)$ and the RSSM maintains a state $s_t=(h_t,z_t)$:
\begin{align}
    e_t &= f_\phi^{\rm enc}(o_t), &
    h_t &= f_\phi^{\rm rec}(s_{t-1},a_{t-1}), \nonumber\\
    z_t &\sim q_\phi(z_t\mid h_t,e_t), &
    \hat z_t &\sim p_\phi(z_t\mid h_t), \nonumber\\
    \hat r_t &\sim p_\phi(r_t\mid s_t), &
    \hat c_t &\sim p_\phi(c_t\mid s_t).
    \label{eq:rssm-background}
\end{align}
During training, the posterior uses the current observation embedding; during imagination, the prior is rolled forward under the actor.

\paragraph{Decoder-free representation learning.}
Rather than reconstructing pixels as DreamerV3 does, R2-Dreamer removes the decoder
and aligns a projection $k_t=g_\phi(s_t)$ of the RSSM state to the current encoder
embedding \citep{morihira2026rdreamer}, $\mathcal{L}_{\rm R2}=\BT(k_t,\sg[e_t])$,
keeping the rest of the Dreamer pipeline unchanged. The alignment uses the Barlow
Twins loss \citep{zbontar2021barlow}: for two batches $u,v\in\mathbb{R}^{N\times D}$
($N$ flattening batch and time), it standardizes each dimension, forms the
cross-correlation $C$ with $C_{ij}$ the correlation between dimension $i$ of $u$ and
$j$ of $v$, and forms the loss
$    \BT(u,v)=\sum_i(1-C_{ii})^2+\rho\sum_{i\ne j}C_{ij}^2$. The diagonal term aligns paired features; the off-diagonal term and standardization
discourage redundant or collapsed solutions.

\paragraph{Successor embeddings.}
Given encoder embeddings $e_t$, a discount $\gamma\in[0,1)$ defines the normalized successor embedding \citep{barreto2017successor}
\begin{equation}
    e_t^{(\gamma)}
    =
    (1-\gamma)\sum_{j\ge0}\gamma^j e_{t+j}
    =
    (1-\gamma)e_t+\gamma e_{t+1}^{(\gamma)}.
    \label{eq:successor-background}
\end{equation}
This object summarizes future encoder features over a discount-controlled horizon. Small discounts place most weight on the current embedding, while larger discounts aggregate information over a longer temporal window. \stream{} uses this idea as a representation-learning target inside a decoder-free world model.

\paragraph{Slow feature analysis.}
SFA extracts slowly varying features by minimizing each feature's temporal change subject to constraints that rule out trivial solutions \citep{wiskott2002slow}:
\begin{equation}
\label{eq:sfa-background}
\begin{aligned}
    \min_g\;
    &\mathbb{E}\big[\|g(x_{t+1})-g(x_t)\|^2\big]\\
    \text{s.t.}\;\;
    &\mathbb{E}[g_i]{=}0,\quad
    \mathbb{E}[g_i^2]{=}1,\quad
    \mathbb{E}[g_i g_j]{=}0\ (i{\ne}j).
\end{aligned}
\end{equation}
The unit-variance and decorrelation constraints prevent collapse to constant or duplicated features. \stream{}'s high-discount limit recovers this structure, with Barlow-Twins supplying the constraints SFA imposes explicitly (Appendix~\ref{sec:endpoints}).

\section{Method}
\label{sec:method}

\stream{} is a decoder-free world model that learns latent streams at different temporal horizons. The method keeps the Dreamer-style RSSM, reward and continuation heads, and imagination-based actor--critic training, but replaces the single instantaneous representation target with discount-controlled successor targets in encoder space. We first describe the generic successor-alignment objective and then instantiate it with two streams. Figure~\ref{fig:fig_overview} provides an overview of this mechanism.

\subsection{Multi-discount successor alignment}
\label{sec:multi-discount-alignment}

Let $e_t=f_\phi^{\mathrm{enc}}(o_t)$ denote the encoder embedding of the current observation. For a latent readout $k_t^\gamma$ associated with a discount $\gamma\in[0,1)$, we define the one-step successor target
\begin{equation}
\label{eq:generic-gamma-target}
    y_t^\gamma
    =
    (1-\gamma)e_t+\gamma k_{t+1}^\gamma,
    \qquad
    \mathcal{L}_\gamma
    =
    \BT\big(k_t^\gamma,\sg[y_t^\gamma]\big).
\end{equation}

We treat $y_t^\gamma$ as a semi-gradient target: gradients do not pass through the target-side $e_t$ or $k_{t+1}^\gamma$. The left panel of Figure~\ref{fig:fig_overview} illustrates this bootstrapped alignment. Unrolling the recursion shows that its fixed point makes $k_t^\gamma$ estimate the $\gamma$-successor embedding $e_t^{(\gamma)}$, a normalized discounted summary of future encoder embeddings. The middle panel of Figure~\ref{fig:fig_overview} illustrates how $\gamma$ controls the effective horizon of this target: small discounts emphasize the current observation, while larger discounts bias the readout toward more persistent predictive structure.

When $\gamma=0$, Eq.~\ref{eq:generic-gamma-target} reduces to the same-step R2-Dreamer alignment loss. As $\gamma$ increases, the target becomes increasingly dominated by the next-step readout $k_{t+1}^\gamma$, approaching an adjacent-time consistency objective ($k_t^\gamma \approx k_{t+1}^\gamma$). Adjacent-time consistency is degenerate when optimized alone because any constant readout trivially satisfies $k_t^\gamma = k_{t+1}^\gamma$. Here, the Barlow-Twins objective removes this degeneracy by enforcing the exact constraints of SFA (Eq.~\ref{eq:sfa-background}): batch standardization ensures zero mean and unit variance, the invariance term penalizes constant features (which have zero correlation with the target), and the redundancy-reduction term decorrelates coordinates. Consequently, in the limit $\gamma \to 1$, Eq.~\ref{eq:generic-gamma-target} serves as a differentiable surrogate for SFA in standardized coordinates. We provide the endpoint derivation in Appendix~\ref{sec:endpoints}.

This objective can in principle be attached to several readout heads or latent streams with different discounts. \stream{} uses the simplest nontrivial case: a fast stream with $\gamma_F=0$ and a slow stream with $\gamma_S>0$.

\subsection{\stream{}: a two-stream instantiation}
\label{sec:two-stream-instantiation}

\paragraph{Fast and slow streams.}
Figure~\ref{fig:fig_overview} summarizes the resulting world-model architecture. \stream{} implements Eq.~\ref{eq:generic-gamma-target} with two recurrent streams.  The RSSM state splits into fast and slow components,
$h_t=[h_t^F;h_t^S]$ and $z_t=[z_t^F;z_t^S]$, with
$s_t^m=(h_t^m,z_t^m)$ for $m\in\{F,S\}$.
Each stream has its own recurrent
cell and its own prior and posterior heads. Each cell reads the previous
action together with a stop-gradient view of the other stream, so that a
stream can use the other as context while the representation loss of one
does not backpropagate through the other's recurrent state.

The \emph{fast} stream tracks rapidly changing, immediately controllable
information with a standard GRU cell:
\begin{align}
    h_t^F &= \mathrm{GRU}_F\!\big(h_{t-1}^F,\,
        [z_{t-1}^F,a_{t-1},\sg(s_{t-1}^S)]\big),
    \label{eq:fast-stream}\\
    z_t^F &\sim q_\phi^F(\,\cdot\mid h_t,e_t),
    \qquad
    \hat z_t^F \sim p_\phi^F(\,\cdot\mid h_t).
    \nonumber
\end{align}
The \emph{slow} stream low-passes a GRU candidate with gain
$\alpha_S\in(0,1)$, so that small $\alpha_S$ yields a gradually evolving
state:
\begin{align}
    \tilde h_t^S &= \mathrm{GRU}_S\!\big(h_{t-1}^S,\,
        [z_{t-1}^S,a_{t-1},\sg(s_{t-1}^F)]\big),
    \nonumber\\
    h_t^S &= (1-\alpha_S)\,h_{t-1}^S + \alpha_S\,\tilde h_t^S,
    \label{eq:slow-stream}\\
    z_t^S &\sim q_\phi^S(\,\cdot\mid h_t,e_t),
    \qquad
    \hat z_t^S \sim p_\phi^S(\,\cdot\mid h_t).
    \nonumber
\end{align}

The representation readouts are computed per stream, with a
$\gamma_S$-discounted successor target on the slow side:
\begin{align}
    k_t^F &= g_\phi^F(s_t^F),
    &
    \mathcal{L}_F &= \BT\!\big(k_t^F,\,\sg[e_t]\big),
    \nonumber\\
    k_t^S &= g_\phi^S(s_t^S,a_t),
    &
    \mathcal{L}_S &= \BT\!\big(k_t^S,\,\sg[y_t^S]\big),
    \label{eq:fast-slow-losses}\\
    &&
    y_t^S &= (1-\gamma_S)\,e_t + \gamma_S\,k_{t+1}^S.
    \nonumber
\end{align}
As in Eq.~\eqref{eq:generic-gamma-target}, $y_t^S$ is a semi-gradient target.
Conditioning the slow readout on $a_t$ makes $k_t^S$ an action-conditional
successor estimate in the sense of successor features
\citep{barreto2017successor}: because $k_{t+1}^S$ is evaluated at the next state
and the recorded next action from the replay sequence,
Eq.~\ref{eq:fast-slow-losses} is a backup of $e_t^{(\gamma)}$ along the recorded behavior trajectory. At the final element of a replay sequence
or at an episode boundary, we use $y_{T-1}^S=e_{T-1}$.

\paragraph{World-model loss.}
To discourage redundant encodings across streams, \stream{} adds a cross-stream decorrelation penalty. Let $C^{F,S}$ be the cross-correlation matrix between standardized $k_t^F$ and $k_t^S$ over the flattened batch--time axis. We define
\begin{equation}
\label{eq:cross-stream-loss}
    \mathcal{L}_\perp
    =
    \frac{1}{D^2}\sum_{i,j}(C_{ij}^{F,S})^2 .
\end{equation}

The remaining terms follow DreamerV3 and are applied per stream. The prediction loss $\mathcal{L}_{\mathrm{pred}}$ is the negative log-likelihood of reward and continuation under the concatenated state $s_t=[s_t^F;s_t^S]$; the dynamics and representation losses $\mathcal{L}_{\mathrm{dyn}},\mathcal{L}_{\mathrm{rep}}$ are DreamerV3's free-bits KL between prior and posterior, computed for each stream $m\in\{F,S\}$ and summed. The complete world-model loss is
\begin{equation}
\label{eq:hr2-world-model-loss}
\begin{split}
    \mathcal{L}_{\mathrm{WM}}
    ={}&
    \mathcal{L}_{\mathrm{pred}}
    + \beta_{\mathrm{dyn}}\mathcal{L}_{\mathrm{dyn}}
    + \beta_{\mathrm{rep}}\mathcal{L}_{\mathrm{rep}}
    \\
    &+ \beta_{\BT}(\mathcal{L}_F+\mathcal{L}_S)
    + \beta_\perp\mathcal{L}_\perp .
\end{split}
\end{equation}
Full definitions of the DreamerV3 terms are given in Appendix~\ref{app:implementation}.

\paragraph{Policy learning.}

Policy learning follows DreamerV3 and R2-Dreamer. Imagined trajectories start from posterior states inferred from replay. During imagination, the posterior is unavailable, so both streams are advanced with their priors under actions sampled from the actor. Reward and continuation are predicted from the concatenated state $s_t=[s_t^F;s_t^S]$, and the critic is trained on imagined $\lambda$-returns.

We keep the actor and critic architectures, imagination horizon, return normalization, entropy regularization, optimizer, replay setting, and KL balancing coefficients unchanged from R2-Dreamer. Thus, the empirical comparison isolates the effect of the split multi-discount representation objective rather than changes to the control algorithm.

\paragraph{Implementation details.}
Unless otherwise stated, \stream{} uses two streams with $\gamma_F=0$ and $\gamma_S=0.9$, slow residual gain $\alpha_S=0.1$, and cross-stream decorrelation weight $\beta_\perp=0.01$. These values were set a priori and are shared by all tasks; Section~\ref{sec:sensitivity} varies them. The method remains decoder-free and data-augmentation-free.

\paragraph{Intuitive interpretation.} The two streams divide labor by horizon: the fast stream captures directly controllable quantities that reactive control needs frame by frame, while the slow stream integrates noisy observations into a stable factor, letting a feedforward actor read a reactive signal and a stable context at once.

\section{Experiments}
We ask three questions. (i) Does \stream{} track the hidden slow context where single-horizon baselines do not, and does this raise return? (ii) Which components produce the gain, and is it capacity or cue denoising? (iii) What representational differences accompany it? We further test whether the mechanism reproduces a documented human inductive bias outside RL.

\paragraph{Baselines and implementation setup.}
We compare \stream{} against three baselines that span reconstruction-based and decoder-free world models, each of which fixes its representation target
at a single short temporal horizon: \textbf{DreamerV3}~\citep{hafner2025mastering}, which grounds the latent state in the current frame through pixel
reconstruction; \textbf{R2-Dreamer}~\citep{morihira2026rdreamer}, which replaces the pixel decoder with an instantaneous
redundancy-reduction alignment to the current encoder embedding, recovering
the $\gamma=0$ endpoint of our objective; and
\textbf{TD-MPC2}~\citep{hansen2024tdmpc}, a strong decoder-free agent that plans over a learned latent dynamics model. \stream{}, DreamerV3, and R2-Dreamer act through a learned policy, while
TD-MPC2 serves as a planning reference point.

We evaluate in three benchmarks: \texttt{ChronoControl}, a self-built image-based diagnostic in which reward is steered by a hidden, slowly evolving task phase; and slow-context variants of the DeepMind Control Suite \citep{tassa2018deepmind} and Meta-World \citep{yu2020metaworld} for policy benchmarking (Appendix~\ref{app:environments}). Because no standard pixel-control suite isolates a slowly drifting hidden factor, we create a task with slow-context tracking in established benchmarks. ChronoControl lets us verify that the model both represents and acts on the hidden context, while the slow-context DMC and Meta-World variants, spanning locomotion, reaching, and manipulation, test whether that benefit transfers to standard continuous control on widely used, comparable tasks. All methods use identical observation resolutions and training budgets, are trained from pixels; we report mean and standard deviation over 3 seeds.

\subsection{\texttt{ChronoControl}: a diagnostic task}
\label{sec:chronocontrol}
\begin{figure}[t]
    \centering
    \includegraphics[width=1\linewidth]{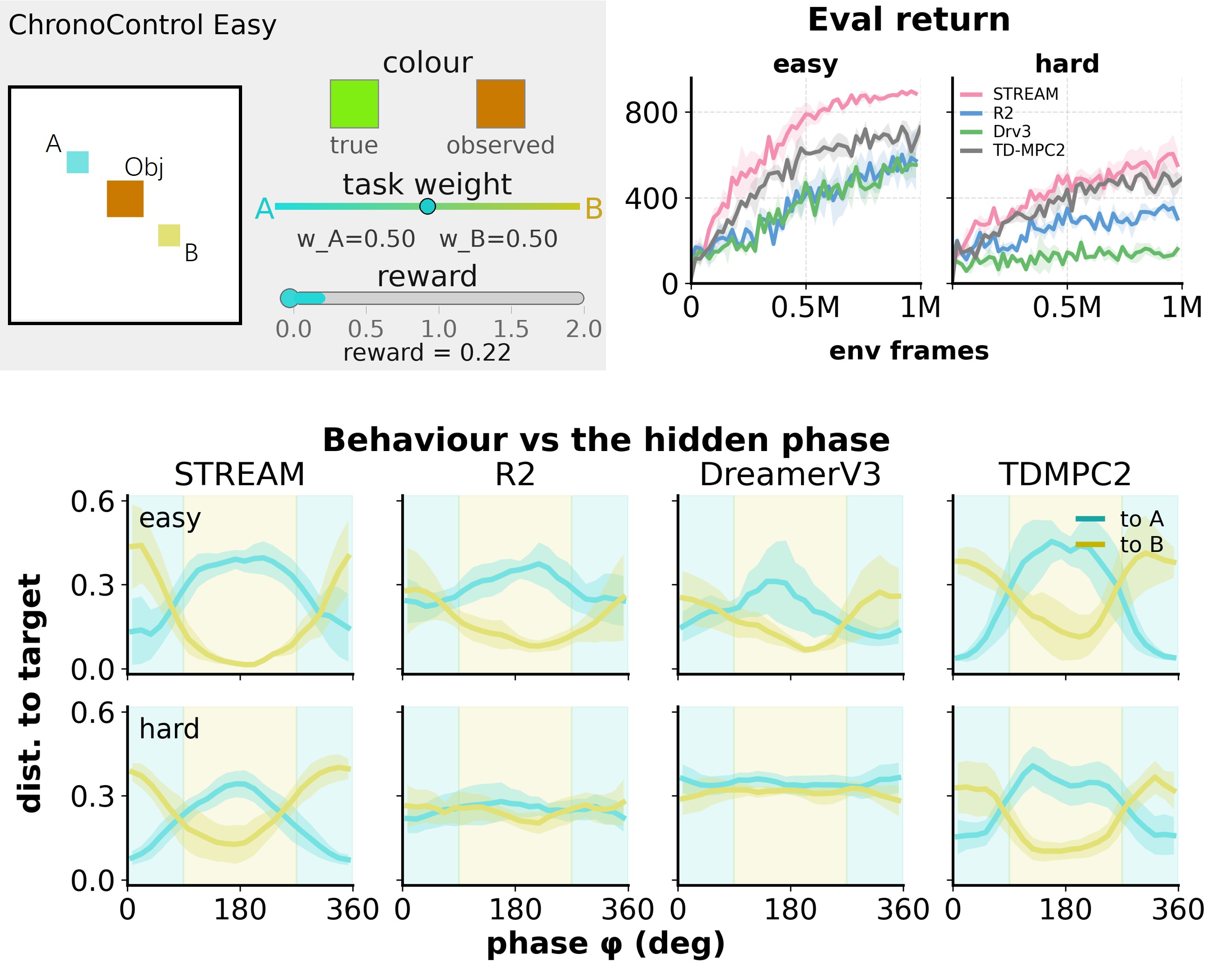}
    \caption{\textbf{\texttt{ChronoControl}.}
\emph{Top left:} the environment. The agent controls a fast dot and must reach
whichever of two visible targets ($A$/$B$) the hidden slow phase $\phi$ makes
active; $\phi$ is exposed only through a noisy phase-dependent dot color (true vs.\
observed), and the reward mixes the two target-reaching terms by a
phase-dependent weight.
\emph{Top right:} evaluation return on the \texttt{Easy}
and \texttt{Hard} tiers.
\emph{Bottom:} behavioral phase tracking. For each method we bin rollouts by
$\phi$ and plot the distance to target $A$ (blue) and $B$ (yellow) against $\phi$.}
     \label{fig:chronocontrol}
\end{figure}

\begin{figure*}[t!]
    \centering
    \includegraphics[width=1\linewidth]{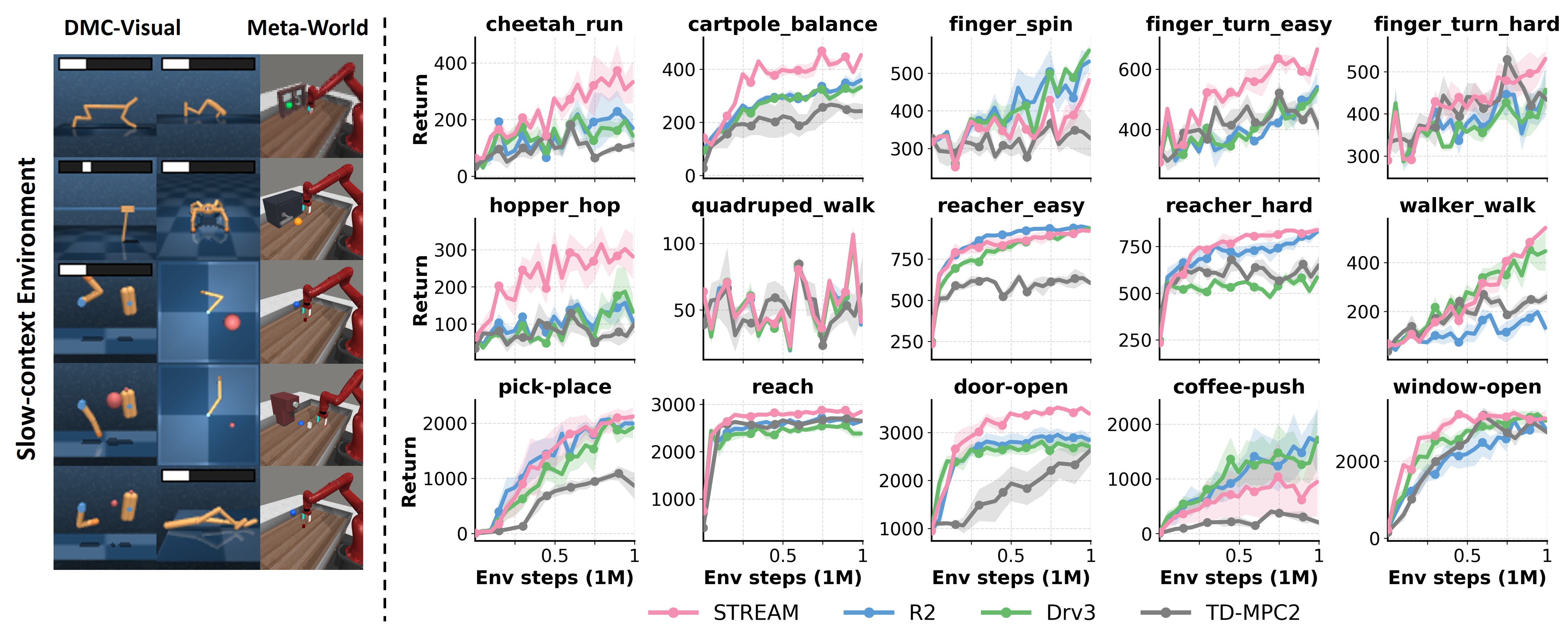}
    \caption{\emph{Left}: Environments used in our work, including 10 tasks from DMC-Visual and 5 from Meta-World. \emph{Right}: Results on 10 Visual-DMC tasks (first two rows) and 5 Meta-World tasks (last row). Mean $\pm$ s.d.\ of evaluation return over 3 seeds; the nominal return ceiling is 1000 on DMC and 5000 on Meta-World. \stream{} is best or tied for best on 13 of the 15 tasks, with the largest margins on high-inertia locomotion, and trails on finger-spin and coffee-push.}
    \label{fig:dmc-slowcontext-curves}
\end{figure*}

Standard pixel-control benchmarks measure final return but rarely reveal whether a world model has learned temporally organized structure, or whether the policy uses it. We therefore introduce \texttt{ChronoControl}, a compact image-based task (Figure~\ref{fig:chronocontrol}; Appendix~\ref{app:environments}) built around three properties: (i) a \emph{fast controllable factor}, the position $p_t$ of a directly actuated dot; (ii) a \emph{slow hidden context}, a task phase $\phi_t$ that drifts gradually and gates the reward by selecting which of two visible targets, $A$ or $B$, is currently active; and (iii) \emph{partial observability}, since $\phi_t$ is exposed only through a noisy phase-dependent dot color and cannot be read reliably from any single frame. The reward is a phase-weighted mixture of two target-reaching terms, so the agent must both actuate $p_t$ to reach the active target and integrate observations over time to track $\phi_t$. Both targets remain visible throughout the episode, so the task tests whether the agent switches to the active one as the phase drifts. Two difficulty tiers,
\texttt{Easy} and \texttt{Hard}, vary the slow-phase period, color noise, and
target size.

\paragraph{Return and behavior.}
We report evaluation return together with a behavioral phase-tracking readout (Figure~\ref{fig:chronocontrol}). An agent that acts on $\phi_t$ stays close to the active target and far from the inactive one, producing an anti-phase crossing between the two distance curves; a flat readout indicates phase-independent behavior. Among the learned-policy methods, \stream{} learns fastest and reaches the highest return on both tiers, while R2-Dreamer plateaus below it and DreamerV3 fails to progress on the hard tier. TD-MPC2, the planning reference, reaches a comparable return regime through online search. The behavioral readout explains the pattern: \stream{} and TD-MPC2 produce a clean anti-phase crossing and reorient as the phase drifts, whereas R2-Dreamer and DreamerV3 show only a weak crossing on the easy tier and flatten into a static compromise on the hard tier. Phase-appropriate behavior thus emerges either from online planning (TD-MPC2) or from a dedicated slow representation (\stream{}), but not from instantaneous alignment (R2-Dreamer) or reconstruction (DreamerV3) alone. \stream{} is the only method that obtains this behavior from a feedforward actor, at a fraction of the per-step cost of planning.

\subsection{Policy performance on slow-context control}
\label{sec:policy-performance}

We next ask whether the objective helps on standard continuous control once a slow
hidden context is injected. We evaluate on ten slow-context DMC tasks and five
slow-context Meta-World tasks, in which
each task's native control target is replaced by a setpoint $c(t)$ that drifts
along a smooth random path and is revealed only through a noisy on-screen cue, so the target cannot be recovered from a single frame and the agent must integrate the cue over time.

\paragraph{Slow-context DMC and Meta-World.}
Figure~\ref{fig:dmc-slowcontext-curves} shows per-task learning curves on the
slow-context DMC and Meta-World tasks. \stream{} is best or tied for best on 13 of the 15 tasks, with the largest margins on the
high-inertia locomotion tasks such as \texttt{hopper-hop} and
\texttt{cheetah-run}.
R2-Dreamer and DreamerV3 track each other closely
across most tasks, so the gain is specific to the multi-timescale objective rather
than to being decoder-free or reconstruction-based. TD-MPC2, strong on
\texttt{ChronoControl}, is a middling baseline here: absent a reward model whose
optimum is directly steered by the hidden context, its planner has no comparable
shortcut. An aggregate summary is reported in Appendix~\ref{app:aggregate}.

\stream{} underperforms on two tasks. On \texttt{finger-spin}, whose signed spin
setpoint reverses and must be tracked almost reactively, the slow stream's
low-pass integration offers little while the split adds mild overhead, and the
decoder-free baselines finish slightly above \stream{}. On \texttt{coffee-push},
\stream{} plateaus below R2-Dreamer and DreamerV3. These two cases mark the boundary of the method: the slow stream helps when the context drifts slowly relative to control, and is neutral to harmful when the nominally slow factor is neither slow nor smooth.

\paragraph{Clean-cue tasks and standard tasks.}
\begin{figure}[htbp!]
    \centering
    \includegraphics[width=1\linewidth]{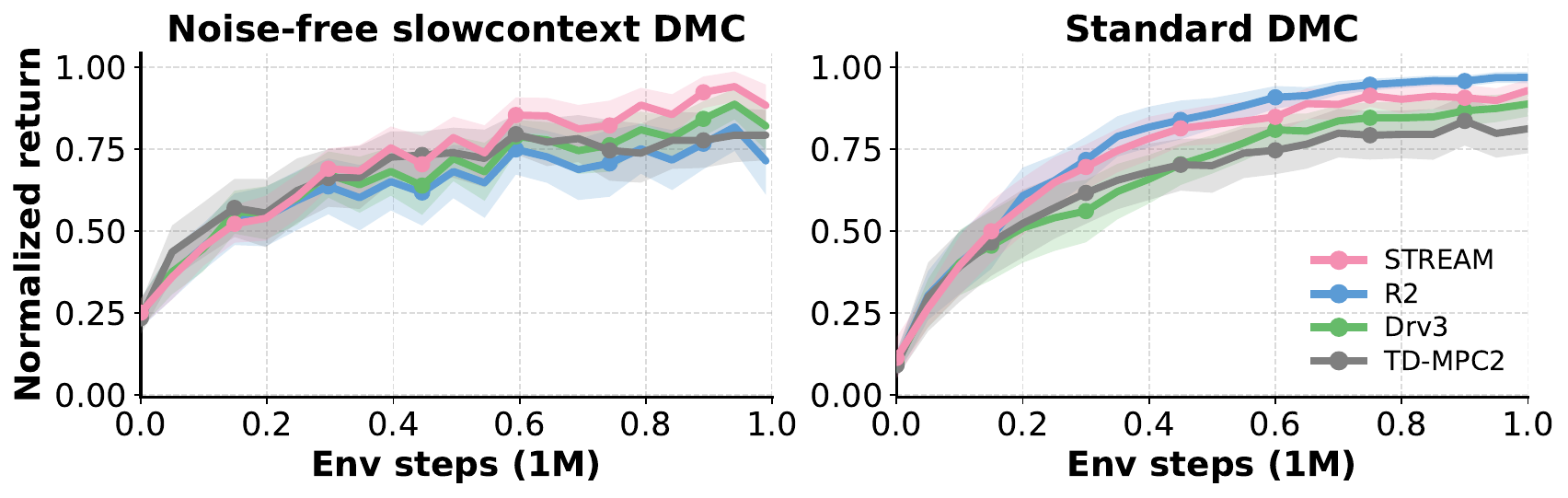}
    \caption{Aggregate performance (per-task-max normalized task mean) on clean-cue and standard DMC tasks.}
     \label{fig:t4}
\end{figure}

The advantage is not merely noise averaging. When evaluated on DMC with a noise-free cue ($\sigma_{\mathrm{cue}}=0$) where the setpoint is readable from a single frame (Figure~\ref{fig:t4}), \stream{} still leads all learned-policy methods. On standard DMC without injected slow context, it matches the baselines in aggregate, ranking just behind R2-Dreamer and ahead of the others. (Appendix~\ref{app:standard_dmc}).

\subsection{Ablation studies}
\label{sec:ablation}
We isolate the contribution of each slow-stream ingredient on 4 slow-context tasks
spanning locomotion, reaching, and manipulation: cheetah-run, hopper-hop, cartpole-balance and finger-turn-easy. The slow stream has two
ingredients: a low-pass state update with gain $\alpha_S$, and a
$\gamma_S$-discounted successor target ($\gamma_S{=}0$ recovers the instantaneous
R2-Dreamer objective). Turning each off ($\alpha_S{\to}1$, a non-leaky stream;
$\gamma_S{\to}0$, an instantaneous target) individually or together gives the \emph{w/o slow dyn.},
\emph{w/o slow obj.}, and \emph{two fast streams} configurations. We further test
making both streams slow (\emph{two slow streams}), the mirror of \emph{two fast
streams}, and a single slow stream (\emph{single slow stream}): R2-Dreamer's single-stream
architecture with the slow objective and dynamics in place of its instantaneous
ones. Finally, \emph{EMA target} tests whether the slow target has to look into the future: it keeps the two streams and the low-pass state, and replaces only the successor target by a causal exponential moving average of past embeddings, $\bar y_t=(1-\lambda)e_t+\lambda\bar y_{t-1}$ with $\lambda=0.9$. Figure~\ref{fig:ablation-bars} reports aggregate results; per-task numbers
and protocol are in Appendix~\ref{app:ablation}.

The fixed $(\alpha_S,\gamma_S)$ set time constants of order ten steps. This window
need not match the drift period: it only has to be long relative to the per-frame
cue noise, so that averaging suppresses it, and short relative to the drift, so
that the estimate does not lag. \stream{} therefore uses a single
$(\alpha_S,\gamma_S)$ across all tasks without per-task tuning.

\begin{figure}[htbp!]
    \centering
    \includegraphics[width=\linewidth]{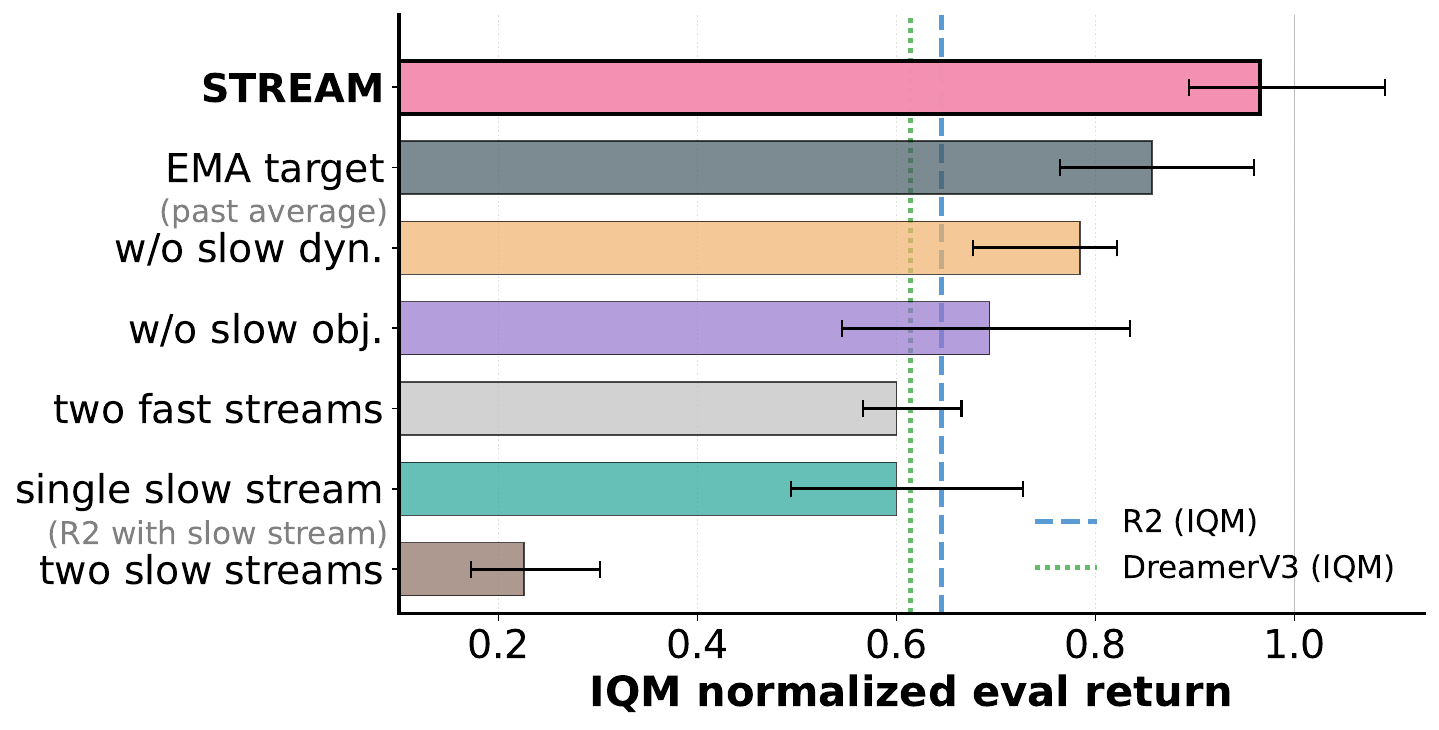}
    \caption{Factorial ablation studies. Per-task-normalized
    (\stream{}${=}1$) IQM of evaluation return (95\% CI). Dashed lines: single-stream R2-Dreamer and DreamerV3 IQMs. }
    \label{fig:ablation-bars}
\end{figure}

\paragraph{The gain is not extra capacity.}
Splitting the RSSM does not enlarge the state: the two streams share the
single-stream budget (halved each), so the feature seen by the actor and critic
matches that of R2-Dreamer and DreamerV3. The split does add a few parameters, which the
two fast streams configuration controls for: the same split at identical
parameter count but with all slow structure removed ($\alpha_S{=}1,\gamma_S{=}0$).
It does not improve over the single-stream baselines, so the gain comes from the
multi-timescale objective.

\paragraph{Both slow-stream ingredients are needed.}
Removing either ingredient alone, the successor objective (\emph{w/o slow obj.}) or
the low-pass dynamics (\emph{w/o slow dyn.}), drops return well below \stream{}
toward the single-stream level. The two are complementary: the low-pass update
gives the slow stream a stable substrate, while the successor target gives it
slowly varying structure to encode, and only their combination realizes the
multi-timescale representation.

\paragraph{Future successor targets outperform past moving averages.}
Replacing the successor target with a causal EMA of past embeddings recovers part of the gain, reaching a normalized IQM of $0.86$ (vs.\ $0.97$ for \stream{}): it matches \stream{} on \texttt{hopper-hop} and \texttt{finger-turn-easy}, but drops to R2-Dreamer's level on \texttt{cheetah-run} and \texttt{cartpole-balance}. Probing shows that while both heads suppress per-frame cue noise equally well, they encode opposite temporal directions: the EMA head fits a past average, whereas the successor head tracks a future one (Appendix~\ref{app:ablation}). This distinction explains why forward-looking targets perform better. At decision time, the slow state $s_t^S$ is computed causally from past observations; because future frame noise is unpredictable and the current frame carries only $(1-\gamma_S)$ weight, matching a future successor target forces $s_t^S$ to isolate persistent, predictable scene structure, thereby solving a causal filtering problem. In contrast, a past EMA is a deterministic function of history (noise included), asking the state merely to remember past observations. Thus, while temporal smoothing accounts for part of \stream{}'s benefit, forward-looking successor alignment provides the decisive edge.

\paragraph{The fast--slow split is essential.}
Neither stream configuration alone recovers \stream{}. A single slow stream
(\emph{single slow stream}) sits at the baseline level: the slow objective on its
own, without a companion fast stream, does not improve over R2-Dreamer. Making both streams
slow (\emph{two slow streams}) is far worse, the lowest of all configurations,
since no stream is left to handle reactive control. Performance therefore requires
the pairing of a fast and a slow stream.

\subsection{Sensitivity to timescales}
\label{sec:sensitivity}

While Section~\ref{sec:ablation} toggles each slow-stream component on or off, we now sweep the two hyperparameters continuously under the noisy-cue protocol of Section~\ref{sec:policy-performance} (full tables in Appendix~\ref{app:sens}).

\begin{figure}[htbp!]
    \centering
    \includegraphics[width=1\linewidth]{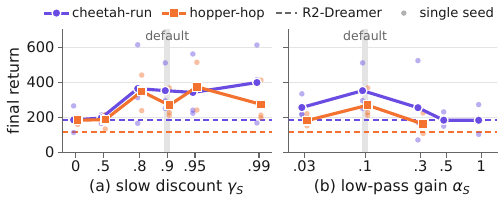}
    \caption{Hyperparameter sensitivity of the slow stream. Solid lines show mean final return across 3 seeds, dots show individual seeds, and dashed lines show R2-Dreamer. (a) Varying the slow discount $\gamma_S$ at $\alpha_S=0.1$. (b) Varying the low-pass gain $\alpha_S$ at $\gamma_S=0.9$ on a log scale. Performance stays on a broad plateau for $\gamma_S \in [0.8, 0.99]$ and peaks at the default $\alpha_S=0.1$.}
    \Description{Two line charts of final return for cheetah-run and hopper-hop. Left: against the slow discount, the return is near the R2-Dreamer level at 0 and 0.5 and about twice as high from 0.8 to 0.99. Right: against the low-pass gain, the return is highest at 0.1 and falls on both sides, reaching the R2-Dreamer level at 0.5 and 1.}
    \label{fig:sweeps}
\end{figure}

\paragraph{Sensitivity to the slow discount $\gamma_S$.}
Performance remains stable across a broad plateau of $\gamma_S \in [0.8, 0.99]$ and drops to the instantaneous-target baseline when $\gamma_S \le 0.5$ on both tasks (Figure~\ref{fig:sweeps}a). Representation probes across this sweep (Appendix~\ref{app:sens}) confirm that longer discounts monotonically increase the stream's effective horizon while shifting its encoding from per-frame cue noise toward the clean hidden context, explaining the return plateau once $\gamma_S \ge 0.8$.

\paragraph{Sensitivity to the low-pass gain $\alpha_S$.}
Return is more sensitive to $\alpha_S$ and peaks at the default $\alpha_S=0.1$ (Figure~\ref{fig:sweeps}b), whose ten-step time constant matches the nominal horizon of $\gamma_S=0.9$. Overall, \stream{} is robust to $\gamma_S$ and moderately tolerant to $\alpha_S$, and neither hyperparameter was tuned per task.

\subsection{Mechanisms}
\label{sec:mechanism}
The evidence so far is behavioral and return-level. We now turn to the
representation itself, asking what horizon the discount actually realizes, how the
two streams divide the ground-truth factors between them, and whether the slow
factor persists under open-loop rollout.

\paragraph{The slow stream integrates the cue over a longer horizon.}
\begin{figure}[htbp!]
    \centering
    \includegraphics[width=1\linewidth]{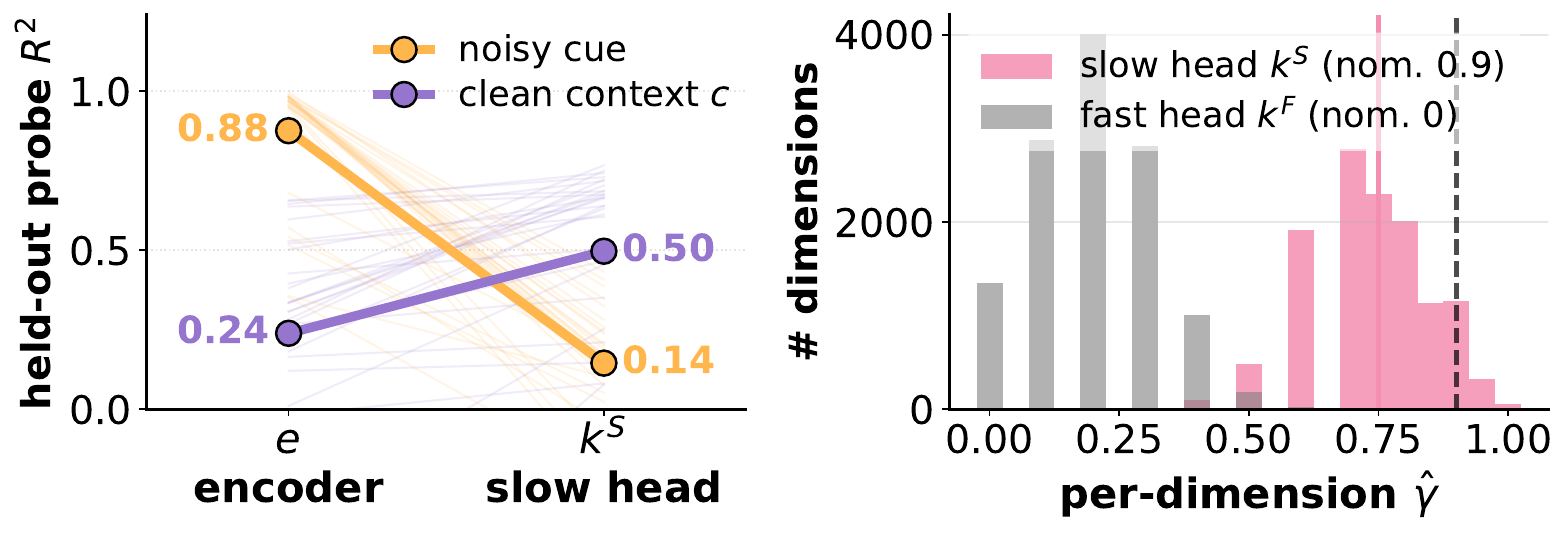}
\caption{The slow head integrates the cue over a longer horizon.
\emph{Left:} held-out probe $R^2$ from the encoder embedding $e$ and from the slow
readout $k^S$ to the noisy cue and to the clean context $c$ (faint lines are individual
runs). \emph{Right:} per-dimension best-fit discount $\hat\gamma$ for the slow head and fast head.}
     \label{fig:gamma}
\end{figure}
Two probes evaluate what the slow stream encodes and over what effective horizon: while the encoder embedding $e$ decodes the noisy cue nearly perfectly but captures the clean context $c$ poorly, the slow readout $k^S$ reverses this pattern by recovering $c$ and discarding the cue (Figure~\ref{fig:gamma}, left; Appendix~\ref{app:encoder-cue}), confirming that it integrates cues into a stable context. Matching each readout dimension to its most correlated Monte-Carlo successor embedding $e^{(\gamma)}$ yields a median realized discount of $\hat\gamma=0.75$ for the slow head versus $\hat\gamma\approx0.2$ for the fast head across 4 tasks (Figure~\ref{fig:gamma}, right; Appendix~\ref{app:gamma-hat}), corresponding to an effective window of roughly four steps that filters cue noise while tracking context drift. This realized discount is shorter than the nominal ten-step horizon ($\gamma_S=0.9$) as Eq.~\ref{eq:generic-gamma-target} fixes the horizon only up to a per-coordinate scale: Barlow Twins standardizes every coordinate and is invariant to any positive affine map $k_t^\gamma = a\,y_t^\gamma + b$ ($a>0$), whereas the bootstrap mixes $e_t$ and $k_{t+1}^\gamma$ in raw space, so unrolling gives $k_t^\gamma \propto \sum_{j\ge0}(a\gamma)^j e_{t+j}$ with effective discount $a\gamma$. In Appendix~\ref{app:sens} we show that the realized horizon scales monotonically with the configured $\gamma_S$ in practice even without exact scale identification.

\paragraph{The split routes the slow context into the slow stream.}
\begin{figure}[htbp!]
    \centering
    \includegraphics[width=1\linewidth]{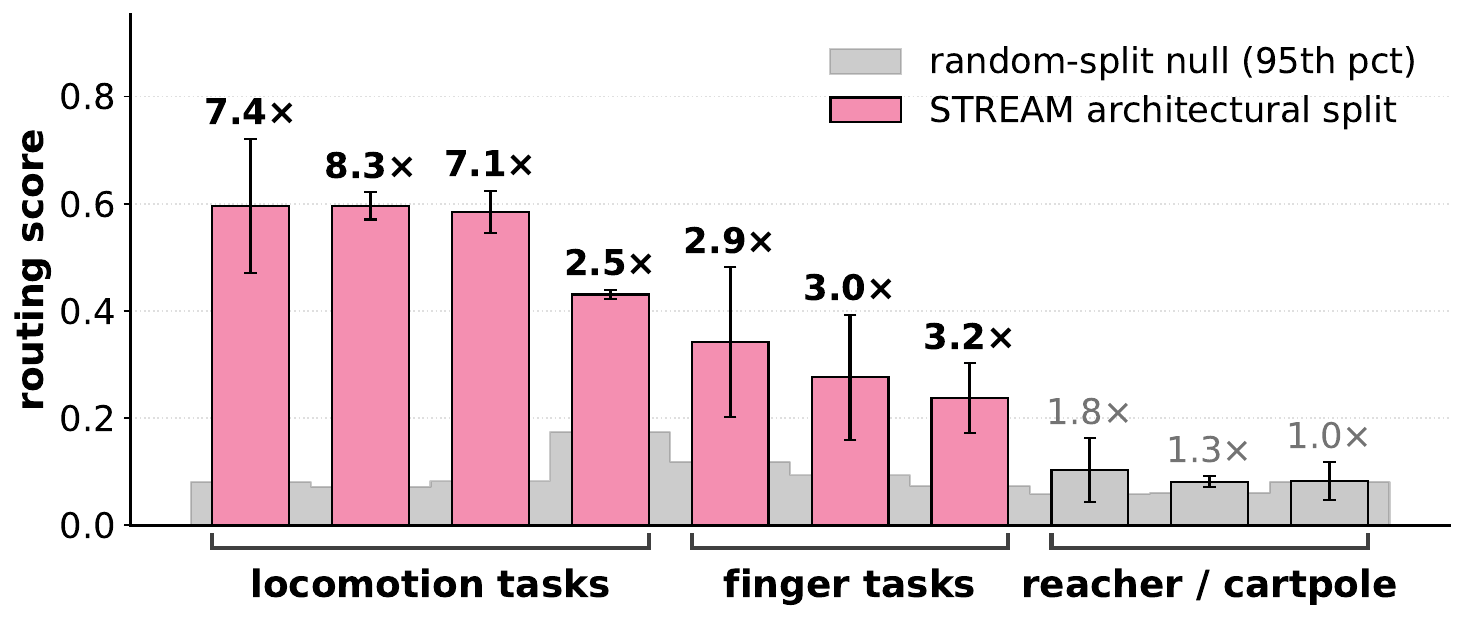}
    \caption{Per-task routing score ($|\text{share}_{\text{slow}}(c)-\text{share}_{\text{slow}}(\text{body})|$) against a same-size random-split.}
     \label{fig:routing}
\end{figure}
We attribute each latent dimension to the ground-truth factors by held-out
single-dimension probing, and measure how asymmetrically the slow context $c$ is
routed across the two streams relative to a same-size random split
(Figure~\ref{fig:routing}; Appendix~\ref{app:Slow-Context}). On the locomotion tasks the architectural split
reaches seven to eight times the random-split null, with $96$--$98\%$ of $c$'s
attribution mass landing in the slow stream, and the finger tasks retain a
threefold effect.  The effect vanishes on \texttt{reacher} and \texttt{cartpole}, the
lowest-inertia tasks, where the target is reached almost reactively and little
temporal integration is needed.

\paragraph{The slow context survives imagination.}
\begin{figure}[htbp!]
    \centering
    \includegraphics[width=1\linewidth]{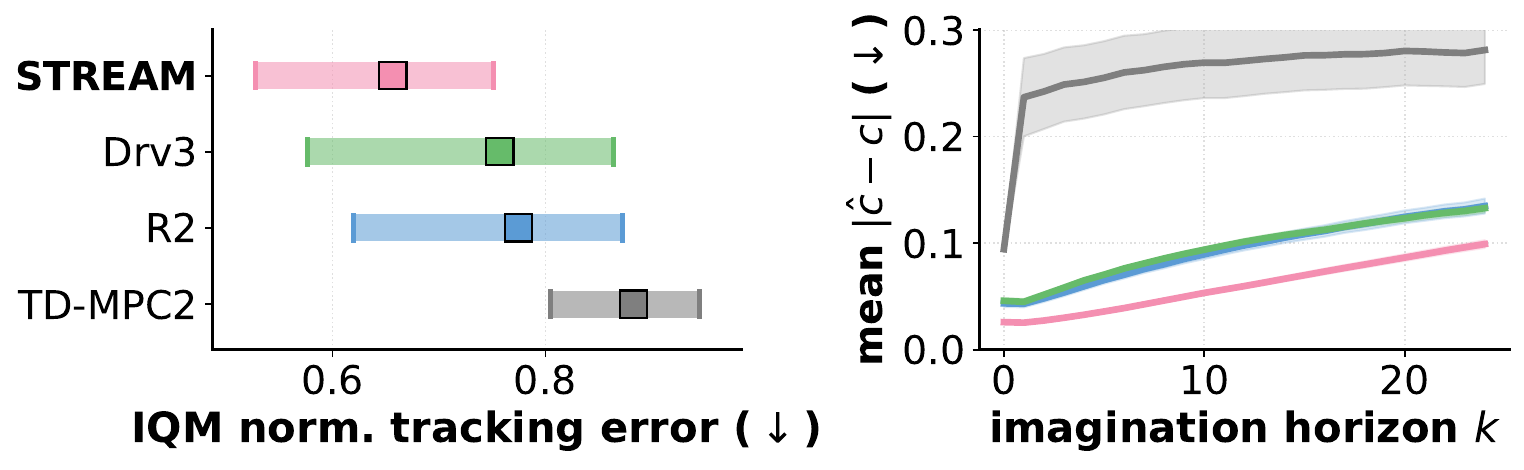}
    \caption{The slow context survives imagination. \emph{Left:} per-task-normalized IQM of the average slow-context tracking error ($\downarrow$). \emph{Right:} mean error ($\downarrow$) between the recovered slow context and ground truth over the open-loop imagination horizon $k$. }
     \label{fig:t3}
\end{figure}
\stream{} learns behavior in imagination, so the slow context must persist under
open-loop latent rollout for the actor to condition on it. When rolled forward with each frozen world model, \stream{} attains both the lowest online tracking error and
the slowest imagination-time drift (Figure~\ref{fig:t3}; Appendix~\ref{app:drift}). TD-MPC2 drifts fastest,
as expected for a planner with no persistent latent to maintain. A context that
decays during rollout cannot support phase-appropriate imagined control, so this
gap mirrors the return gap above.

\begin{figure}[t]
\centering
\includegraphics[height=0.161\linewidth]{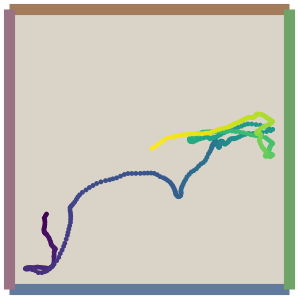}\hspace{0.0067\linewidth}%
\includegraphics[height=0.161\linewidth]{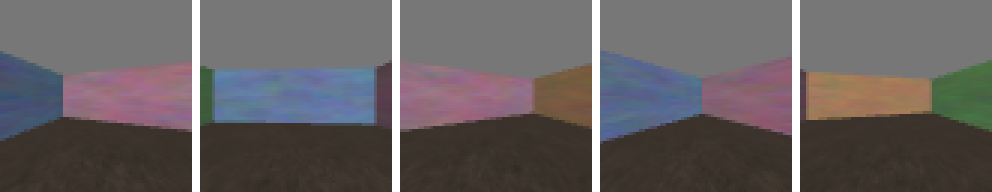}\\[1pt]
{\footnotesize (a) position slow, heading fast}

\includegraphics[height=0.161\linewidth]{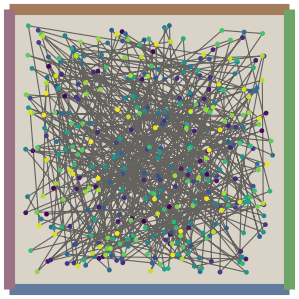}\hspace{0.0067\linewidth}%
\includegraphics[height=0.161\linewidth]{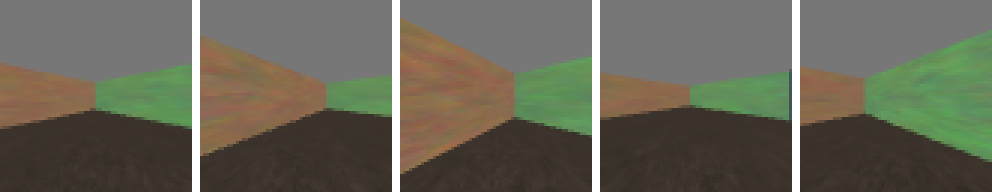}\\[1pt]
{\footnotesize (b) heading slow, position fast}
\caption{The two conditions of the reward-free test in the textured room. }
    \Description{Two rows. Each row starts with a top-down map of a random walk in a square room with four differently tinted walls and continues with five first-person frames. In the first row the walk is a smooth path and every frame shows different walls. In the second row the walk is a dense scatter of jumps and the same two walls appear at different sizes.}
\label{fig:room}
\end{figure}

\paragraph{Reward-free test of the R2-to-SFA continuum.}
To verify that the slow target isolates persistent structure independently of reward or control, we train the world models without rewards on random walks in a textured room, following the classic slow-feature setup of \citet{franzius2007slowness} in Figure~\ref{fig:room}. In the main setting, the agent's position drifts slowly with a correlation time of about 55 steps, while its heading is resampled randomly at every step; a second setting reverses these roles. Evaluating held-out ridge probes on each latent block in Table~\ref{tab:room} confirms our theoretical spectrum. While R2-Dreamer and \stream{}'s fast stream decode both variables nearly perfectly, \stream{}'s slow stream keeps the slow position and progressively drops the fast heading as $\gamma_S$ increases from $0.5$ to $0.98$, smoothly moving from R2-Dreamer toward a hierarchical-SFA reference. This selection depends on how fast a variable changes instead of what the variable represents: when heading is slow and position jumps rapidly, the slow stream instead retains heading with $R^2 = 1.00$ and suppresses position to $R^2 = 0.77$. Moreover, replacing the successor target with a past EMA using $\lambda = 0.9$ fails to filter out the fast factor, leaving $R^2 = 0.96$, and introduces a $3$-step decoding lag behind the slow factor, whereas the successor readout tracks it with zero lag, as detailed in Appendix~\ref{app:room}.

\begin{table}[t]
\caption{Held-out probe $R^2$ (mean over 3 seeds) on reward-free textured-room walks (slow position, fast heading). \emph{Lag} denotes the step delay at which the slow readout best decodes the slow factor.}
\label{tab:room}
\centering
\small
\setlength{\tabcolsep}{4pt}
\begin{tabular}{@{}lccc@{}}
\toprule
Latent block & slow factor & fast factor & lag \\
\midrule
R2-Dreamer latent                      & $0.994$ & $0.995$ & -- \\
\stream{} fast stream                  & $0.997$ & $0.990$ & -- \\
\stream{} slow stream, $\gamma_S=0.5$  & $0.996$ & $0.910$ & $\le0$ \\
\stream{} slow stream, $\gamma_S=0.9$  & $0.994$ & $0.436$ & $\le0$ \\
\stream{} slow stream, $\gamma_S=0.98$ & $0.994$ & $0.081$ & $\le0$ \\
slow stream, EMA target ($\lambda=0.9$) & $0.995$ & $0.958$ & $+3$ \\
hierarchical SFA (4 slowest)           & $0.907$ & $-0.001$ & -- \\
\bottomrule
\end{tabular}
\end{table}

\section{Related work}
\label{sec:related}

\paragraph{Decoder-free world models.}
R2-Dreamer replaces pixel reconstruction in Dreamer-style RSSMs with a Barlow Twins objective, avoiding data augmentation \citep{morihira2026rdreamer}. Barlow Twins and VICReg prevent representation collapse through feature standardization and decorrelation instead of negative pairs \citep{zbontar2021barlow,bardes2022vicreg}, which enables the alignment loss in Eq.~\ref{eq:generic-gamma-target} to train on a bootstrapped target without an explicit anti-collapse regularizer. DreamerPro and related methods also remove pixel reconstruction, though they typically rely on data augmentations or auxiliary clustering objectives \citep{deng2022dreamerpro}. \stream{} keeps this decoder-free, augmentation-free design while generalizing the target to multi-timescale successor alignment.

\paragraph{Predictive objectives beyond one step.}
Several world models extend representation prediction beyond the current frame: NE-Dreamer predicts the next encoder embedding \citep{bredis2026next}, SPR unrolls a latent transition model for five steps against a momentum encoder \citep{schwarzer2021spr}, and TWISTER adds action-conditioned contrastive prediction across ten offsets to a reconstruction-based world model \citep{burchi2025twister}. While we share the premise that a single-step horizon is too short, these methods predict individual future frames separately, rewarding frame-specific details. By contrast, a successor target forms a single exponentially weighted average where each frame receives weight $1-\gamma$, filtering out transient noise to isolate persistent structure along a continuous spectrum between R2-Dreamer and SFA.

\paragraph{Slowness as a representation target.}
SFA extracts slowly varying features from time series \citep{wiskott2002slow}, and joint-embedding predictive architectures have similarly been observed to emphasize slow features \citep{sobal2022jepa}. When task performance depends on hidden, slowly drifting factors, slow features carry precisely the context an agent needs; \stream{} therefore parameterizes this slowness bias with $\gamma$ and isolates it from the fast stream. This parameterization builds on successor representations and successor features, which encode discounted future state occupancy or feature expectations \citep{dayan1993improving,barreto2017successor} across multiple timescales \citep{sutton1995td,momennejad2018predicting}.
Whereas $\gamma$-models bootstrap state-occupancy distributions to replace rollouts \citep{janner2020gamma}, \stream{} regresses onto future encoder embeddings to shape the latent state while leaving rollouts to the RSSM prior. Consistent with human inductive biases toward slow features \citep{hedrich2024human}, our slow objective ($\gamma=0.9$) reproduces this preference on their bandit task while instantaneous alignment ($\gamma=0$) does not (Appendix~\ref{app:cognitive}).

\paragraph{Multi-timescale structure and moving targets.}
Prior work typically induces multi-timescale structure architecturally, via hierarchical latent dynamics, clockwork update schedules, or manager--worker policy hierarchies \citep{kim2019variational,saxena2021clockwork,gumbsch2024learning,hafner2022deep}. \stream{} instead induces timescale separation through its representation objective, supported by a split RSSM and low-pass state update. This setting also differs from episodic memory, which stores discrete past events for distant recall, whereas our tasks require low-pass integration of a continuously drifting factor. Finally, tracking drifting hidden targets relates to goal-conditioned RL \citep{schaul2015uvfa,andrychowicz2017her} and non-stationary RL methods based on change-point detection or meta-learning \citep{padakandla2020nonstationary,chen2022nonstationary,poiani2021trio}; rather than leaving an unstructured POMDP latent to implicitly track non-stationarity \citep{adaptiveworldmodels2024}, \stream{} distills the drifting factor into a dedicated slow stream that a feedforward policy can read directly.

\section{Conclusion}
\label{sec:conclusion}

\stream{} makes the temporal horizon of a decoder-free world model an explicit design choice. Single-horizon models fall short on both extremes: an all-fast representation loses track of slow context, whereas an all-slow one cannot support reactive control. Splitting the latent state into fast and slow streams captures both timescales without increasing the total state size. Because the slow stream maintains the drifting context stably during open-loop imagination, a simple feedforward policy can act on it directly without online planning.
Finally, as this target only requires a sequence of encoder embeddings, it can be readily applied to other decoder-free representation objectives.

\paragraph{Scope and limitations.}
Our experiments clarify when two time\-scales help. \stream{} improves control when rewards depend on a slowly drifting factor that requires multi-step commitment, such as high-inertia locomotion (cheetah, hopper, walker) and ChronoControl, even with noise-free cues. By contrast, it offers no benefit when control is purely reactive (reacher, cartpole), when the context changes rapidly (finger-spin, coffee-push), or when no hidden slow factor exists, as in standard DMC where \stream{} performs slightly below R2-Dreamer. In practice, the routing score in Figure~\ref{fig:routing} acts as a simple diagnostic, since chance-level routing indicates that the slow stream is unnecessary. Finally, we fix the two-stream split and hyperparameters $(\alpha_S, \gamma_S)$ a priori; learning adaptive horizons, adding more timescales, and applying successor targets directly to value learning or planning remain open directions.

\bibliographystyle{ACM-Reference-Format}
\bibliography{sample}

\clearpage
\newgeometry{letterpaper,top=1in,bottom=1in,left=1in,right=1in,footskip=0.4in}
\onecolumn
\appendix
\counterwithin{figure}{subsection}
\counterwithin{table}{subsection}
\renewcommand{\thefigure}{\thesubsection.\arabic{figure}}
\renewcommand{\thetable}{\thesubsection.\arabic{table}}
\renewcommand{\theHfigure}{appendix.\thefigure}
\renewcommand{\theHtable}{appendix.\thetable}
\setcounter{secnumdepth}{2}
\setlength{\emergencystretch}{3em}

\addtocontents{toc}{\protect\setcounter{tocdepth}{2}}
\begin{center}
  \Large\bfseries Appendix
\end{center}
\vspace{0.5em}
\hrule
\vspace{1em}
\begingroup
\makeatletter
\setTrue{toc}
\def\l@section#1#2{\addvspace{6pt}{\bfseries\@tocline{1}{0pt}{0pt}{2em}{}{#1}{#2}}}
\def\l@subsection{\@tocline{2}{0pt}{2em}{3em}{}}
\@input{\jobname.toc}
\if@filesw
  \expandafter\newwrite\csname tf@toc\endcsname
  \immediate\expandafter\openout\csname tf@toc\endcsname \jobname.toc\relax
\fi
\global\@nobreakfalse
\par
\makeatother
\endgroup
\vspace{1em}
\hrule
\vspace{1.5em}

\section{Experiment Details}
\label{app:experiment_details}
\subsection{Implementation Details}
\label{app:implementation}

\stream{} is implemented on top of the R2-Dreamer code base, which is itself a
decoder-free DreamerV3 variant. We keep the encoder, reward and continuation
heads, imagination-based actor--critic, replay buffer, optimizer, and all
control-side hyperparameters identical to R2-Dreamer, and change \emph{only} the
latent backbone (a single RSSM becomes a two-stream split RSSM) and the
representation objective (a single instantaneous Barlow-Twins alignment becomes
a fast instantaneous stream plus a slow $\gamma_S$-discounted successor stream,
with a cross-stream decorrelation penalty). This section gives the concrete
architectural dimensions, the exact loss definitions (including the DreamerV3
terms deferred from the main text), the training loop as pseudocode, and the
full hyperparameter tables. The method is decoder-free and
data-augmentation-free throughout.

\paragraph{Encoder and latent dimensions.}
Observations are $64\times64$ RGB frames. The encoder $f_\phi^{\mathrm{enc}}$ is
the DreamerV3 CNN (stride-2 convolutions with $5\times5$ kernels, channel
multipliers $[2,3,4,4]$ over a base depth of $16$, RMSNorm and SiLU, down to a
$4\times4$ spatial grid), producing an embedding
$e_t=f_\phi^{\mathrm{enc}}(o_t)\in\R^{D_e}$ with $D_e=1024$. The RSSM latent is
categorical: $S=32$ stochastic slots each of $K_{\mathrm{cls}}=16$ classes
(flattened size $S\cdot K_{\mathrm{cls}}=512$) and a deterministic recurrent
state of width $2048$. \stream{} splits both halves evenly between the fast and
slow streams, so each stream owns $16$ stochastic slots ($256$ flattened) and a
$1024$-wide deterministic state. The per-stream state used by the readouts is
$s_t^m=(h_t^m,z_t^m)$ of dimension
$D_{\mathrm{state}}=256+1024=1280$ for each $m\in\{F,S\}$, and the concatenated
feature read by the reward, continuation, actor and critic heads is
$s_t=[s_t^F;s_t^S]\in\R^{2560}$.

\paragraph{Split RSSM transition.}
Each stream carries its own \code{GRUCell} and its own prior and posterior MLP
heads. Before entering either cell the previous action is magnitude-normalized,
$a\leftarrow a/\max(1,\lVert a\rVert_\infty)$, as in R2-Dreamer. Writing
$\mathrm{flat}(z^m)$ for the flattened one-hot stochastic state and
$\sg[\cdot]$ for stop-gradient, the fast cell is a standard GRU that reads the
slow stream as detached context,
\begin{equation}
    h_t^F=\mathrm{GRU}_F\!\big(h_{t-1}^F,\;[\mathrm{flat}(z_{t-1}^F),\,a_{t-1},\,\sg(h_{t-1}^S),\,\sg(\mathrm{flat}(z_{t-1}^S))]\big),
\end{equation}
while the slow cell produces a candidate that is blended into the previous state
with a low-pass gain $\alpha_S$ (implemented as a residual update, which is the
exact discretization used in code),
\begin{align}
    \tilde h_t^S&=\mathrm{GRU}_S\!\big(h_{t-1}^S,\;[\mathrm{flat}(z_{t-1}^S),\,a_{t-1},\,\sg(h_{t-1}^F),\,\sg(\mathrm{flat}(z_{t-1}^F))]\big),\nonumber\\
    h_t^S&=(1-\alpha_S)\,h_{t-1}^S+\alpha_S\,\tilde h_t^S .
\end{align}
The cross-stream context is always detached, so a stream may condition on the
other but the representation loss of one does not backpropagate through the
other's recurrent state. The posterior heads $q_\phi^m(z_t^m\mid h_t,e_t)$ read
the \emph{concatenated} deterministic state $h_t=[h_t^F;h_t^S]$ together with the
embedding; the prior heads $p_\phi^m(z_t^m\mid h_t)$ read $h_t$ alone. Both emit
categorical logits mixed with a uniform distribution at ratio
$0.01$ (\emph{unimix}). The initial deterministic state is a learned parameter
per stream. (An ablation flag \code{posterior\_own\_h\_only} restricts each
posterior to its own slice $h_t^m$; it is off by default.)

\paragraph{Representation readouts.}
The fast readout is a bias-free linear projector of the fast state,
\begin{equation}
    k_t^F=W^F s_t^F,\qquad W^F\in\R^{D_e\times D_{\mathrm{state}}},
\end{equation}
aligned to the instantaneous embedding. The slow readout is an
\emph{action-conditioned} successor head
$g_\phi^S:\R^{D_{\mathrm{state}}+A}\!\to\!\R^{D_e}$, a two-layer MLP
(Linear--RMSNorm--SiLU, $\times2$, then a linear output) of width $D_e$,
\begin{equation}
    k_t^S=g_\phi^S(s_t^S,a_t).
\end{equation}
Its bootstrap target uses the \emph{recorded next action} from the replay
sequence and is a semi-gradient successor,
\begin{equation}
    y_t^S=(1-\gamma_S)\,e_t+\gamma_S\,k_{t+1}^S,\qquad
    y_{T-1}^S=e_{T-1}\ \text{(sequence boundary)},
    \label{eq:app-slow-target}
\end{equation}
with $\sg$ applied to the entire right-hand side. The fast stream is the
$\gamma_F=0$ special case of Eq.~\ref{eq:app-slow-target}, for which the target
collapses to $e_t$ and no successor head or action conditioning is needed.

\paragraph{Barlow-Twins and decorrelation losses.}
For two batches $u,v\in\R^{N\times D_e}$ ($N=B\cdot T$ flattening batch and
time), each coordinate is standardized and the empirical cross-correlation is
formed,
\begin{equation}
    C=\frac1N\,\tilde u^\top\tilde v,\qquad
    \tilde u_{n,i}=\frac{u_{n,i}-\mu_i^u}{\sigma_i^u+\epsilon},\quad\epsilon=10^{-5}.
\end{equation}
The Barlow-Twins loss is the standard invariance-plus-redundancy form
\begin{equation}
    \BT(u,v)=\sum_i(1-C_{ii})^2+\rho\sum_{i\ne j}C_{ij}^2,\qquad \rho=5\times10^{-4},
\end{equation}
and the stream losses are $\mathcal{L}_F=\BT(k_t^F,\sg[e_t])$ and
$\mathcal{L}_S=\BT(k_t^S,\sg[y_t^S])$. The cross-stream decorrelation penalty
uses the same standardization on $k_t^F$ and $k_t^S$ and penalizes all entries
of the cross-correlation, normalized by $D_e^2$,
\begin{equation}
    \mathcal{L}_\perp=\frac{1}{D_e^2}\sum_{i,j}\big(C_{ij}^{F,S}\big)^2 ,
\end{equation}
computed \emph{without} stop-gradient so both streams are pushed apart.

\paragraph{DreamerV3 world-model terms.}
\label{app:losses}
The remaining world-model terms follow DreamerV3 and are the definitions
deferred from the main text. The prediction loss is the negative log-likelihood
of reward and continuation read from the concatenated feature $s_t$,
\begin{equation}
    \mathcal{L}_{\mathrm{pred}}
    =-\log p_\phi(r_t\mid s_t)-\log p_\phi(c_t\mid s_t),
\end{equation}
where the reward head is a symexp two-hot classifier over $255$ bins and the
continuation head is Bernoulli. The dynamics and representation losses are the
free-bits KL between prior and posterior, computed per stream and summed, with
free-bits threshold $\tau=1$~nat,
\begin{align}
    \mathcal{L}_{\mathrm{dyn}}&=\sum_{m\in\{F,S\}}\max\!\big(\tau,\;\KL[\,\sg(q_\phi^m)\,\|\,p_\phi^m\,]\big),\nonumber\\
    \mathcal{L}_{\mathrm{rep}}&=\sum_{m\in\{F,S\}}\max\!\big(\tau,\;\KL[\,q_\phi^m\,\|\,\sg(p_\phi^m)\,]\big).
\end{align}
The complete world-model loss is Eq.~\ref{eq:hr2-world-model-loss} of the main
text,
\begin{equation}
    \mathcal{L}_{\mathrm{WM}}
    =\mathcal{L}_{\mathrm{pred}}
    +\beta_{\mathrm{dyn}}\mathcal{L}_{\mathrm{dyn}}
    +\beta_{\mathrm{rep}}\mathcal{L}_{\mathrm{rep}}
    +\beta_{\BT}(\mathcal{L}_F+\mathcal{L}_S)
    +\beta_\perp\mathcal{L}_\perp ,
\end{equation}
with $\beta_{\mathrm{dyn}}=1$, $\beta_{\mathrm{rep}}=0.1$,
$\beta_{\BT}=0.05$, and $\beta_\perp=0.01$ (Table~\ref{tab:app-losses}).

\paragraph{Actor--critic and imagination.}
Policy learning is unchanged from R2-Dreamer / DreamerV3. From each replay
posterior state the world model imagines $H=15$ steps under actions sampled from
the actor, using the priors of both streams. Rewards, continuations and values
are predicted from the concatenated feature, and the critic is trained on
$\lambda$-returns with $\lambda=0.95$ and discount $\gamma=1-1/H_{\mathrm{ret}}$
($H_{\mathrm{ret}}=333$):
\begin{equation}
    V_t^\lambda=r_t+\gamma c_t\Big[(1-\lambda)v(s_{t+1})+\lambda V_{t+1}^\lambda\Big],
    \qquad V_H^\lambda=v(s_H).
\end{equation}
Returns are normalized by an exponential-moving-average of their
$5\text{th}$--$95\text{th}$ percentile scale (\code{ReturnEMA}); the actor
maximizes the normalized advantage plus an entropy bonus of $3\times10^{-4}$,
and the critic is a symexp two-hot classifier ($255$ bins) regularized toward a
slowly updated target critic (Polyak fraction $0.02$ per step). In addition to
the imagined critic loss, a replay-based value term (\code{repval}, weight
$0.3$) fits the critic to $\lambda$-returns computed directly on replay
transitions. Following R2-Dreamer, inference and imagination read from
\emph{frozen clones} of the encoder, RSSM, heads, actor and critic whose
parameter tensors \emph{share storage} with the live modules, so in-place
optimizer updates propagate to the clones while gradients never flow back
through them.

\paragraph{Optimization.}
All modules are optimized jointly with LaProp (lr $=4\times10^{-5}$,
$\beta_1=0.9$, $\beta_2=0.999$, $\epsilon=10^{-20}$) under a $1000$-step linear
warmup, adaptive gradient clipping (AGC clip $0.3$, $p_{\min}=10^{-3}$), and
fp16 automatic mixed precision with dynamic loss scaling. We train with batch
size $16$, sequence length $64$, replay capacity $5\times10^5$, action repeat
$2$, and a replay ratio of $512$ gradient steps per environment step, for
$\approx\!1.0\times10^6$ environment steps on slow-context DMC / Meta-World and
$10^6$ on \code{ChronoControl}. Results are reported as mean and standard
deviation over $3$ seeds. Algorithm~\ref{alg:stream} summarizes one update.

\begin{algorithm}[t]
\caption{\stream{} training update (one gradient step)}
\label{alg:stream}
\begin{algorithmic}[1]
\REQUIRE replay batch $(o_{1:T},a_{1:T},r_{1:T},c_{1:T})$; parameters $\phi$;
         frozen clones $\bar\phi$ (shared storage); slow critic $\phi^-$
\smallskip
\STATE \textbf{// World-model rollout}
\STATE $e_t \gets f_\phi^{\mathrm{enc}}(o_t)$
       \COMMENT{encode observations}
\STATE $\{(h_t^F,z_t^F),(h_t^S,z_t^S)\}_{t=1}^T \gets \mathrm{SplitRSSM}_\phi(e_{1:T},a_{1:T})$
       \COMMENT{posterior}
\STATE $s_t \gets [\,s_t^F;\,s_t^S\,]$
       \COMMENT{concatenated feature}
\smallskip
\STATE \textbf{// Representation losses}
\STATE $k_t^F \gets W^F s_t^F$,\quad $k_t^S \gets g_\phi^S(s_t^S,a_t)$
       \COMMENT{fast / slow readouts}
\STATE $y_t^S \gets (1-\gamma_S)\,e_t + \gamma_S\,\sg[k_{t+1}^S]$,\quad $y_{T-1}^S \gets e_{T-1}$
\STATE $\mathcal{L}_F \gets \BT(k_t^F,\sg[e_t])$,\quad $\mathcal{L}_S \gets \BT(k_t^S,\sg[y_t^S])$
\STATE $\mathcal{L}_\perp \gets D_e^{-2}\,\lVert C^{F,S}\rVert_F^2$
       \COMMENT{cross-stream decorrelation}
\smallskip
\STATE \textbf{// DreamerV3 terms}
\STATE $\mathcal{L}_{\mathrm{dyn}},\,\mathcal{L}_{\mathrm{rep}} \gets$ per-stream free-bits KL
\STATE $\mathcal{L}_{\mathrm{pred}} \gets -\log p_\phi(r_t\!\mid\! s_t) - \log p_\phi(c_t\!\mid\! s_t)$
\STATE $\mathcal{L}_{\mathrm{WM}} \gets \mathcal{L}_{\mathrm{pred}} + \beta_{\mathrm{dyn}}\mathcal{L}_{\mathrm{dyn}} + \beta_{\mathrm{rep}}\mathcal{L}_{\mathrm{rep}} + \beta_{\BT}(\mathcal{L}_F{+}\mathcal{L}_S) + \beta_\perp\mathcal{L}_\perp$
\smallskip
\STATE \textbf{// Actor--critic in imagination}
\STATE imagine $H$ steps with $\bar\phi$ from $\sg[s_t]$; compute $\lambda$-returns $V^\lambda$
\STATE $\mathcal{L}_{\mathrm{actor}} \gets -\big(\text{normalized advantage} + \eta\,\mathcal{H}[\pi]\big)$
\STATE $\mathcal{L}_{\mathrm{critic}} \gets$ two-hot NLL to $V^\lambda$ and $\phi^-$ target $+\;0.3\,\mathcal{L}_{\mathrm{repval}}$
\smallskip
\STATE \textbf{// Optimize}
\STATE $\phi \gets \mathrm{LaProp}\big(\phi,\;\nabla_\phi[\mathcal{L}_{\mathrm{WM}}+\mathcal{L}_{\mathrm{actor}}+\mathcal{L}_{\mathrm{critic}}]\big)$
       \COMMENT{AGC, fp16 AMP}
\STATE refresh $\bar\phi$ (shared storage);\quad Polyak-update $\phi^-$
\end{algorithmic}
\end{algorithm}

\begin{table}[t]
\centering
\small
\caption{\stream{}-specific and split-RSSM hyperparameters.}
\label{tab:app-stream}
\begin{tabular}{lll}
\toprule
Symbol & Meaning & Value \\
\midrule
$\gamma_F$ & fast-stream discount & $0$ \\
$\gamma_S$ & slow-stream discount & $0.9$ \\
$\alpha_S$ & slow-stream low-pass gain & $0.1$ \\
$\rho$ & Barlow-Twins off-diagonal weight & $5\times10^{-4}$ \\
$D_e$ & encoder embedding dim (readout dim) & $1024$ \\
--- & stochastic slots per stream $\times$ classes & $16\times16$ \\
--- & deterministic width per stream & $1024$ \\
$D_{\mathrm{state}}$ & per-stream state dim $s_t^m$ & $1280$ \\
--- & concatenated feature dim $s_t$ & $2560$ \\
$g_\phi^S$ & successor head & 2-layer MLP, width $1024$ \\
$W^F$ & fast projector & linear, no bias \\
--- & unimix ratio & $0.01$ \\
--- & initial deterministic state & learned \\
\bottomrule
\end{tabular}
\end{table}

\begin{table}[t]
\centering
\small
\caption{World-model loss weights. \code{barlow} is applied identically to
$\mathcal{L}_F$ and $\mathcal{L}_S$; \code{cross} is $\beta_\perp$.}
\label{tab:app-losses}
\begin{tabular}{lll}
\toprule
Term & Symbol & Weight \\
\midrule
Reward + continuation NLL & --- & $1.0$ \\
Dynamics free-bits KL & $\beta_{\mathrm{dyn}}$ & $1.0$ \\
Representation free-bits KL & $\beta_{\mathrm{rep}}$ & $0.1$ \\
Free-bits threshold & $\tau$ & $1.0$~nat \\
Barlow-Twins alignment (per stream) & $\beta_{\BT}$ & $0.05$ \\
Cross-stream decorrelation & $\beta_\perp$ & $0.01$ \\
Imagined critic / actor & --- & $1.0$ \\
Replay value regression & --- & $0.3$ \\
\bottomrule
\end{tabular}
\end{table}

\begin{table}[t]
\centering
\small
\caption{Control, optimization, and training budget (shared with the
R2-Dreamer baseline).}
\label{tab:app-train}
\begin{tabular}{ll}
\toprule
Hyperparameter & Value \\
\midrule
Optimizer & LaProp \\
Learning rate & $4\times10^{-5}$ \\
$(\beta_1,\beta_2,\epsilon)$ & $(0.9,\,0.999,\,10^{-20})$ \\
Warmup steps (linear) & $1000$ \\
Adaptive grad clip (clip, $p_{\min}$) & $(0.3,\,10^{-3})$ \\
Mixed precision & fp16 AMP, dynamic scale \\
Batch size $\times$ sequence length & $16\times64$ \\
Replay capacity & $5\times10^5$ \\
Replay ratio (grad steps / env step) & $512$ \\
Action repeat & $2$ \\
Imagination horizon $H$ & $15$ \\
Return discount horizon $H_{\mathrm{ret}}$ & $333$ \\
$\lambda$-return & $0.95$ \\
Actor entropy bonus & $3\times10^{-4}$ \\
Slow-critic Polyak fraction & $0.02$ \\
Critic / reward head & symexp two-hot, $255$ bins \\
Actor / critic MLP & 3 layers, width $256$ \\
Env steps (DMC / Meta-World) & $\approx\!1.0\times10^6$ \\
Env steps (\code{ChronoControl}) & $1.0\times10^6$ \\
Seeds & $3$ \\
\bottomrule
\end{tabular}
\end{table}

\subsection{Environment Details}
\label{app:environments}
\paragraph{ChronoControl}
\texttt{ChronoControl} is a self-built $64\times64$ RGB benchmark with a
$3$-dimensional continuous action $a\in[-1,1]^3$, an action repeat of $2$, and
fixed $1000$-step episodes (reward in $[0,1]$, truncation only). It renders three
things: a fast dot at position $p_t\in[0,1]^2$ and two small target markers $A,B$
whose positions are drawn afresh each episode. The state factors evolve on
separate timescales:
\begin{itemize}
    \item \textbf{Fast (controllable).} The dot is directly actuated,
    $p_{t+1}=\mathrm{clip}(p_t+0.05\,a_{0:2},0,1)$, so $a_{0:2}$ is a force on
    $p_t$.
    \item \textbf{Slow (hidden).} A phase $\phi_t\in[0,2\pi)$ drifts at a fixed
    rate whose \emph{direction} is set by the sign of the third action,
    $\phi_{t+1}=(\phi_t+\tfrac{2\pi}{T_{\mathrm{slow}}}\,\mathrm{sgn}(a_2))\bmod 2\pi$.
    The phase is never observed directly.
\end{itemize}
The reward is a phase-weighted mixture of two target-reaching terms,
\begin{equation}
    r_t=w_A(\phi_t)\,e^{-8 d_A}+w_B(\phi_t)\,e^{-8 d_B},\quad
    w_A=\cos^2\!\tfrac{\phi_t}{2},\ w_B=\sin^2\!\tfrac{\phi_t}{2},
\end{equation}
with $d_A=\lVert p_t-A\rVert$, $d_B=\lVert p_t-B\rVert$. The weights sweep
smoothly between the two targets over one slow cycle, so the \emph{active} target
swaps as $\phi_t$ drifts. Both targets are always visible (and dimmed to $0.6$
intensity so they are not free shortcut features), so the difficulty is not
localization but acting on the right one at the right time; a phase-blind policy
can only solve the time-averaged task and plateaus near $0.5$ of maximum return.

The only exposure of $\phi_t$ is the dot's color: a phase-dependent RGB hue
$c(\phi_t)=0.5+0.5\cos(\phi_t+\{0,\tfrac{2\pi}{3},\tfrac{4\pi}{3}\})$ corrupted by
per-frame i.i.d.\ Gaussian noise,
$\tilde c_t=\mathrm{clip}(c(\phi_t)+\mathcal{N}(0,\sigma_c^2 I),0,1)$. Because the
noise is redrawn every frame, no single observation recovers $\phi_t$; only
temporal integration of the color stream does. We use two difficulty tiers
(Table~\ref{tab:app-chrono}): the \texttt{Hard} tier raises the color noise,
lengthens the slow period, and shrinks the target markers relative to
\texttt{Easy}. Following the main text we report eval return on both tiers
together with a behavioral phase-tracking readout (the anti-phase crossing of the
two target distances $d_A,d_B$ as $\phi_t$ drifts). The hidden factors
$(p_t,\phi_t,\text{targets})$ are exposed through a probe-only interface and are
never fed to the agent's encoder. Each method is trained from pixels for
$10^6$ environment steps, with mean and standard deviation over $3$ seeds.

\begin{table}[t]
\centering
\small
\caption{\texttt{ChronoControl} difficulty tiers.}
\label{tab:app-chrono}
\begin{tabular}{lccc}
\toprule
Tier & Color-noise std $\sigma_c$ & Slow period $T_{\mathrm{slow}}$ & Target marker (px) \\
\midrule
\texttt{Easy} & $0.25$ & $300$ & $6$ \\
\texttt{Hard} & $0.40$ & $600$ & $4$ \\
\bottomrule
\end{tabular}
\end{table}
\paragraph{DMC} We picked 10 tasks from the DMC-visual suite and modified them to moving-target variants. Each task hides a slow context $c(t)\in[0,1]$ that drifts along a smooth random path and sets a drifting target for the task's native controllable variable, so the original ``act at full effort'' objective is replaced by tracking this moving setpoint.
\begin{itemize}
    \item Cheetah-run: Track a drifting target forward speed over $[0, 8]$~m/s, shown as a top ``thermometer'' bar whose fill follows the setpoint. Reward is a tolerance band around the moving speed rather than the native run-as-fast-as-possible term.
    \item Walker-walk: Track a drifting target horizontal speed over $[0, 4]$~m/s via the same top thermometer cue, with reward on the moving speed band.
    \item Hopper-hop: Track a drifting target hop speed over $[0, 3]$~m/s through the thermometer cue and speed-band reward.
    \item Quadruped-walk: Track a drifting target forward (egocentric) speed over $[0, 4]$~m/s through the thermometer cue.
    \item Finger-spin: Track a drifting \emph{signed} spinner angular velocity over $[-20, 20]$~rad/s, so both the direction and the magnitude of the spin must follow the setpoint.
    \item Cartpole-balance: Keep the pole upright while tracking a drifting cart position over $[-0.8, 0.8]$~m, shown as a top position-bar slider. Reward multiplies an upright gate with the position-tracking band.
    \item Reacher-easy: Reach a 2-D target that drifts continuously within a $0.28\times0.28$~m box around the workspace center; the static goal is hidden and reward tracks finger-to-target distance.
    \item Reacher-hard: The same drifting 2-D target on DMC's harder reacher instance (a smaller native target), requiring more precise reaching.
    \item Finger-turn-easy: Turn the spinner tip to a drifting target angle around the hinge (the native fixed-angle goal made to drift), with reward on tip-to-target distance.
    \item Finger-turn-hard: The same drifting target angle on DMC's harder finger-turn instance (a smaller native target), requiring finer alignment.
\end{itemize}
On the locomotion and cartpole tasks the moving setpoint is revealed through an on-screen indicator (a thermometer fill bar for the speed-tracking tasks and a position-bar slider for cartpole), while reacher and finger-turn show the drifting target marker directly in the scene. In every case the per-frame cue is corrupted by noise, $\mathrm{clip}(c(t)+\mathcal{N}(0,\sigma^2),0,1)$, so a single observation cannot recover the target and only temporal integration over the slow context can. As with Meta-World, the target follows a fresh piecewise-linear random path each episode and changes on a slow timescale $T_{\mathrm{slow}}$; randomness is seeded for reproducibility. All slow-context DMC results use $T_{\mathrm{slow}}=200$ environment steps, cue noise $\sigma_{\mathrm{cue}}=0.3$, episodes of $1000$ environment steps and an action repeat of $2$; the clean-cue setting of Appendix~\ref{app:standard_dmc} sets $\sigma_{\mathrm{cue}}=0$. The ten tasks cover seven of the ten domains of the 20-task DMC vision suite and four constructions: speed tracking, balancing while tracking a position, reaching a drifting 2-D target, and reaching a drifting angle. Suite tasks that differ only in a fixed target speed, such as walker-walk and walker-run, coincide once the target drifts.

\paragraph{Meta-World} We modified 9 tasks from the Meta-World suite into moving-target variants. The five tasks of Figure~\ref{fig:dmc-slowcontext-curves} are:
\begin{itemize}
    \item Pick-Place: Place the object at a blue marker that drifts continuously in 3-D over an enlarged workspace box ($x \in [-0.30, 0.30]$, $y \in [0.75, 0.95]$, $z \in [0.10, 0.30]$ m), moving toward a fresh random waypoint every $\sim$10 sub-steps. The marker is enlarged (radius $0.04$ m vs.\ the native $0.02$ m) and moving rather than static, and each episode follows a fresh random path; reward is the native placement shaping retargeted to the drifting goal.
    \item Reach: Track a floating blue target that drifts in 3-D over a box like pick-place's but wider in $y$ and centred slightly lower ($x \in [-0.30, 0.30]$, $y \in [0.70, 1.0]$, $z \in [0.075, 0.275]$ m), moving toward a fresh random waypoint every $\sim$10 sub-steps along a new path each episode.
    \item Door-Open: Instead of fully opening the door, track a drifting target angle over $[-1.5, 0]$ rad (closed to fully open), shown as an orange marker riding along the handle's arc. The target angle shifts every $\sim$10 sub-steps, and reward is the native reach/grasp shaping plus a Gaussian band that tracks the target angle rather than rewarding full-open.
    \item Coffee-Push: Push the mug to a blue goal drifting over a table box widened $2\times$ ($x \in [-0.10, 0.10]$, $y \in [0.675, 0.775]$ m, at table height), moving every $\sim$10 sub-steps. The coffee machine stays put while the enlarged marker wanders, so the goal can separate from the machine (the machine-relative coffee-goal site is hidden).
    \item Window-Open: Instead of fully opening the window, track a drifting open fraction from closed to fully open, shown as a green marker sliding along the window's slide axis. The target shifts every $\sim$10 sub-steps along a fresh path each episode, and reward tracks the target opening (native reward retargeted) rather than full-open.
\end{itemize}

Across all tasks, the moving goal follows a smooth random path (piecewise-linear between random waypoints, changing roughly every 10 sub-steps). Each task reuses its native reward, except door-open, which uses a custom angle-tracking reward. Randomness is seeded for reproducibility, but every episode gets a distinct drift trajectory. Episodes last $500$ environment steps with an action repeat of $2$, so the nominal return ceiling is $5000$.

The four further tasks (dial-turn, drawer-open, plate-slide, reach-wall) are built in the same way: the native goal is replaced by a goal that drifts along a piecewise-linear random path. Their results are reported in Appendix~\ref{app:aggregate}.

\subsection{Computing Infrastructure}
\label{app:compute}

\paragraph{Hardware.} All experiments were run on a shared academic high-performance-computing cluster. Every training run was allocated a single GPU (NVIDIA~A100 (80~GB) or an NVIDIA~H100 (94~GB))-together with 16--32 AMD~EPYC (Zen~4, ``Genoa'' generation) CPU cores and 96--192~GB of host RAM per job. No run required more than one GPU or more memory than a single A100 provides. To use the hardware efficiently we co-located several independent seeds on one GPU: three seeds per GPU. The reported wall-clock times reflect this shared-GPU setting.

\paragraph{Software.} The host operating system was Red~Hat Enterprise Linux~9.6 (Linux kernel~5.14). All four methods were run inside a single Python~3.12 environment; the TD-MPC2 baseline was adapted to this same environment rather than its original one.  Off-screen rendering of the $64\times64$ pixel observations used MuJoCo's EGL backend. Experiment configuration and job composition were handled with Hydra/OmegaConf, and all random seeds were fixed for reproducibility.

\paragraph{Training cost.} Table~\ref{tab:traintime} summarizes the average wall-clock cost of a single training run (one method, one task, one seed) on the DMC slow-context benchmark at a fixed budget of $10^6$ environment frames. Because seeds share a GPU, we report GPU-hours \emph{amortized} by the number of seeds co-located on the device.

\begin{table}[htbp!]
\centering
\small
\begin{tabular}{lcc}
\hline
Method   & (amortized) GPU-hours/run &GPU-hours/job (3-seeds) \\
\hline
STREAM (ours)  & $\approx 4.1$ &$\approx 12.2$\\
R2-Dreamer      & $\approx 4.1$ &$\approx 12.2$\\
DreamerV3     & $\approx 5.4$ &$\approx 16.1$\\
TD-MPC2        & $\approx 3.0$ &$\approx 8.9$\\
\hline
\end{tabular}
\caption{Average wall-clock training cost ($10^6$ environment frames) on a single A100/H100 GPU. }
\label{tab:traintime}
\end{table}

\section{Theoretical Analysis of the Multi-Discount Objective}
\label{app:theory}

This appendix proves the statements summarized in the main text. We use
the notation of the Method section; in particular $k_t^m$ denotes the
representation \emph{readout} of stream $m$ (the quantity Barlow Twins
aligns) and $z_t^m$ the stream's \emph{stochastic latent} (the quantity
the RSSM KL regularizes). The organization is:
the first subsection fixes notation and assumptions;
the second proves the two endpoint results
($\gamma=0$ recovers R2-Dreamer, and the loss-level $\gamma\to1$ limit
recovers the anti-collapse structure of Slow Feature Analysis);
and the third gives an informal predictive-information reading of the
full multi-stream loss.

\subsection{Setup, Notation, and Assumptions}
\label{app:theory-setup}

An observation--action trajectory $(o_t,a_t)_{t\ge1}$ is generated by a
policy $\pi$. The encoder maps observations to embeddings
$e_t=f^{\mathrm{enc}}_\phi(o_t)\in\R^D$. The RSSM latent state is split
into $M$ streams; stream $m\in\{1,\dots,M\}$ carries state
$s_t^m=(h_t^m,z_t^m)$ and produces a readout
\[
    k_t^m=g_\phi^m(s_t^m,a_t)\in\R^D,
\]
with an associated discount $\gamma_m\in[0,1)$. (The fast readout of the
main text drops the action argument; this changes none of the statements
below.) \stream{} is the case $M=2$ with $\gamma_1=\gamma_F=0$ and
$\gamma_2=\gamma_S>0$; we keep general $M$ because every result
specializes cleanly.

Recall from the main text the one-step successor target and its loss: for
discount $\gamma$,
\[
    y_t^\gamma=(1-\gamma)e_t+\gamma\,k_{t+1}^\gamma,
    \qquad
    \mathcal{L}_\gamma=\BT\!\big(k_t^\gamma,\,\sg[y_t^\gamma]\big),
\]
where $\sg[\cdot]$ blocks gradients. It is convenient to write the
bootstrap as an operator on a readout sequence,
\[
    (\mathcal{T}^\gamma k)_t \;\triangleq\; (1-\gamma)e_t+\gamma\,k_{t+1},
    \qquad\text{so } y_t^\gamma=(\mathcal{T}^\gamma k^\gamma)_t .
\]
The $\gamma$-discounted successor embedding is
\begin{equation}
    e_t^{(\gamma)} \;\triangleq\; (1-\gamma)\sum_{j\ge0}\gamma^j e_{t+j}
    \;=\;(1-\gamma)e_t+\gamma\,e_{t+1}^{(\gamma)} .
    \label{eq:app-successor}
\end{equation}
Up to the normalization $(1-\gamma)$, $e_t^{(\gamma)}$ is the successor
representation of the embedding features under $\pi$
\citep{dayan1993improving,barreto2017successor}, and coincides with the
$\gamma$-model expectation of \citet{janner2020gamma} applied to $e$; the
object itself is standard, and our contribution is its use as a
discount-indexed \emph{alignment target} rather than as a value-function
component.

\paragraph{Lemma 1 (Bootstrap contraction).}
\emph{The operator $\mathcal{T}^\gamma$ is a $\gamma$-contraction on
bounded ($\ell^\infty$) sequences, with unique fixed point
$e^{(\gamma)}$ given by Eq.~\eqref{eq:app-successor}.}

\noindent\emph{Proof.}
$\|\mathcal{T}^\gamma f-\mathcal{T}^\gamma g\|_\infty=\gamma\|f-g\|_\infty$,
so $\mathcal{T}^\gamma$ is a contraction; substitution
in~\eqref{eq:app-successor} verifies $e^{(\gamma)}$ is fixed; Banach's
theorem gives uniqueness.\hfill$\square$

\paragraph{Remark (finite sequences).}
Replay sequences are finite; the boundary target $y_{T-1}=e_{T-1}$ of the
main text makes the empirical fixed point the \emph{truncated} discounted
sum, which deviates from $e_t^{(\gamma)}$ by $O(\gamma^{T-t})$. For
$\gamma_S=0.9$ and typical sequence lengths this is negligible except in
the last few steps, and we ignore it below.

\paragraph{Remark (idealization of TD consistency).}
Lemma~1 concerns the target operator, not the Barlow Twins minimizer:
because Barlow Twins standardizes both arguments, driving its invariance
term to zero fixes the readout only up to a per-coordinate increasing
affine map of its target. Statements below that refer to the fixed point
$k_t=e_t^{(\gamma)}$ are therefore an idealization (exact target-tracking
by the semi-gradient update); no proof in this appendix depends on it,
and it is used only for interpretation.

\medskip
For two batches $u,v\in\R^{N\times D}$ ($N$ flattening batch and time),
Barlow Twins standardizes each coordinate and forms the
cross-correlation
\[
    C_{ij}=\frac1N\sum_{n=1}^N \tilde u_{n,i}\,\tilde v_{n,j},
    \qquad
    \tilde u_{n,i}=\frac{u_{n,i}-\mu_i^u}{\sigma_i^u+\epsilon},
\]
and
\[
    \BT(u,v)=\underbrace{\textstyle\sum_i (1-C_{ii})^2}_{\text{invariance}}
    +\rho\underbrace{\textstyle\sum_{i\ne j}C_{ij}^2}_{\text{redundancy}} .
\]
The full representation loss over $M$ streams is
\[
    \mathcal{L}_{\mathrm{rep\text{-}total}}
    =\beta_{\BT}\sum_{m=1}^M \mathcal{L}_{\gamma_m}
    +\beta_\perp\,\mathcal{L}_\perp,
    \qquad
    \mathcal{L}_\perp=\frac{1}{D^2}\sum_{m<n}\sum_{i,j}\big(C_{ij}^{m,n}\big)^2,
\]
where $C^{m,n}$ is the cross-correlation between standardized $k_t^m$ and
$k_t^n$. For $M=2$ this is exactly the loss of the main text.

\paragraph{Assumptions.}
\emph{(A1) Bounded features}: encoder embeddings and readouts have
bounded coordinates (LayerNorm and bounded activations), so all
sequences below live in $\ell^\infty$.
\emph{(A2) Stationarity and ergodicity}: under a fixed policy $\pi$, the
process $(o_t,a_t,e_t)_{t\in\mathbb{Z}}$ is strictly stationary and
ergodic (time averages converge a.s.\ to expectations). (A2) is used
only to identify batch averages with expectations in the proof of
Theorem~1; during training $\pi$ drifts, and we treat it as
quasi-stationary.

\subsection{Endpoint Derivations: R2-Dreamer and Slow Feature Analysis}
\label{sec:endpoints}

This subsection is the endpoint derivation referenced in the Method
section. We show $\gamma=0$ reproduces R2-Dreamer, and the loss-level
$\gamma\to1$ limit reproduces the anti-collapse structure of Slow
Feature Analysis.

\paragraph{Proposition 1 (R2-Dreamer is the $\gamma=0$ endpoint).}
\emph{For any readout $k$ and embedding $e$,
$\mathcal{L}_{\gamma=0}=\BT(k_t,\sg[e_t])$, the R2-Dreamer alignment loss.}

\noindent\emph{Proof.}
By definition $(\mathcal{T}^0 k)_t=(1-0)e_t+0\cdot k_{t+1}=e_t$, so
$y_t^0=e_t$ and
$\mathcal{L}_{\gamma=0}=\BT(k_t,\sg[e_t])$.\hfill$\square$

\paragraph{Corollary 1.1.}
Setting $M=1$, $\gamma_1=0$, and $\beta_\perp=0$ reduces
$\mathcal{L}_{\mathrm{rep\text{-}total}}$ to
$\beta_{\BT}\,\BT(k_t,\sg[e_t])$, the R2-Dreamer representation objective.
R2-Dreamer is therefore a point in the family, not an external baseline.

\medskip
Classical Slow Feature Analysis \citep{wiskott2002slow} solves
\begin{equation}
\min_g \E\big\|g(x_{t+1})-g(x_t)\big\|^2
\;\;\text{s.t.}\;\;
\E[g_i]=0,\;\; \E[g_i^2]=1,\;\; \E[g_ig_j]=0\;(i\ne j),
\label{eq:app-sfa}
\end{equation}
where the three constraints prevent, respectively, constant,
zero-variance, and single-direction (redundant) collapse. Theorem~1
shows the loss-level $\gamma\to1$ limit reproduces the slowness objective
in~\eqref{eq:app-sfa}, and that the two Barlow Twins terms supply exactly
these constraints.

\paragraph{Theorem 1 (High-discount endpoint; necessity of both BT terms).}
\emph{Let $k$ be a readout and $u_t=\sg[(\mathcal{T}^\gamma k)_t]$.}

\emph{(a) TD consistency implies slowness.} \emph{If
$k_t=(\mathcal{T}^\gamma k)_t=(1-\gamma)e_t+\gamma k_{t+1}$, then
$\|k_t-k_{t+1}\|=(1-\gamma)\|e_t-k_{t+1}\|$. Under (A1),
$\|e_t-k_{t+1}\|\le M_0$ uniformly for some $M_0<\infty$, so
$\|k_t-k_{t+1}\|\le(1-\gamma)M_0\to0$
as $\gamma\to1$: the readout varies arbitrarily slowly.}

\emph{(b) The $\gamma=1$ alignment target is degenerate.}
\emph{$(\mathcal{T}^1 k)_t=k_{t+1}$, whose fixed-point equation
$k_t=k_{t+1}$ is satisfied by every constant trajectory $k_t\equiv c$.
Hence the pure alignment (invariance) part of $\mathcal{L}_\gamma$, taken
alone, is degenerate at $\gamma=1$.}

\emph{(c) The two BT terms exclude both SFA collapses.} \emph{In the
loss-level limit $\gamma\to1$ (so $u_t\to k_{t+1}$), minimizing
$\mathcal{L}_\gamma$ drives}
\emph{(P1) slowness in standardized space, $\tilde k_{t,i}=\tilde k_{t+1,i}$
a.s.; (P2) no constant collapse and unit variance; and
(P3) pairwise decorrelation, $\Corr(k_{t,i},k_{t,j})=0$ for $i\ne j$.}
\emph{(P1)--(P3) are the slowness objective together with the three
constraints of~\eqref{eq:app-sfa}, in standardized coordinates.}

\noindent\emph{Proof.}
Parts (a) and (b) are the displayed substitutions. For (c), as
$\gamma\to1$ we have $u_t\to k_{t+1}$.

\emph{Step 1 (P1).} The invariance term $\sum_i(1-C_{ii})^2$ attains its
minimum (value $0$) iff $C_{ii}=1$ for all $i$. By definition
$C_{ii}=\E_n[\tilde k_{t,i}\tilde k_{t+1,i}]=\Corr(k_{t,i},k_{t+1,i})$.
Since standardization fixes $\E[\tilde k]=0$ and $\E[\tilde k^2]=1$,
perfect correlation $C_{ii}=1$ forces $\tilde k_{t,i}=\tilde k_{t+1,i}$
a.s.

\emph{Step 2 (P2).} If coordinate $i$ is constant across the batch,
$k_{t,i}\equiv c$, then $\sigma_i^k=0$ and
$\tilde k_{t,i}=(c-c)/(0+\epsilon)=0$, so $C_{ii}=0$ and the coordinate
contributes $(1-0)^2=1$ to the invariance term---its maximum, not its
minimum. Constant collapse is thus strictly penalized. Unit variance
holds by construction:
$\Var(\tilde k_{t,i})=\sigma_i^2/(\sigma_i+\epsilon)^2\approx1$, the SFA
constraint $\E[g_i^2]=1$.

\emph{Step 3 (P3).} For $i\ne j$ the redundancy term
$\rho\sum_{i\ne j}C_{ij}^2$ is minimized at $C_{ij}=0$. Using Step~1's
$\tilde k_{t+1,j}=\tilde k_{t,j}$ a.s.,
\[
C_{ij}=\E_n[\tilde k_{t,i}\tilde k_{t+1,j}]
      =\E_n[\tilde k_{t,i}\tilde k_{t,j}]
      =\Corr(k_{t,i},k_{t,j}),
\]
so driving the redundancy term to $0$ enforces coordinate
decorrelation.\hfill$\square$

\paragraph{Corollary 1.2 (BT as a differentiable SFA surrogate).}
In the loss-level $\gamma\to1$ limit,
$\BT(k_t,\sg[(\mathcal{T}^\gamma k)_t])$ is a differentiable surrogate for
classical SFA in standardized coordinates: the invariance term realizes
slowness, the redundancy term realizes decorrelation, and standardization
realizes unit variance. This mirrors the align/variance/covariance
decomposition of VICReg \citep{bardes2022vicreg}, differing only in how
positive pairs are formed---data augmentations in self-supervised
learning, adjacent frames here.

\subsection{An Informal Predictive-Information Reading}
\label{app:pib}

The two endpoints suggest reading the whole family as shaping predictive
information at multiple time scales.
Because Barlow Twins operates on correlations, its terms control
\emph{second-order} (linear) dependence. To make the information-theoretic
reading honest, define the coordinatewise \emph{Gaussian-surrogate mutual
information}
\[
    I_G(X;Y)\;\triangleq\;-\tfrac12\log\!\big(1-\Corr(X,Y)^2\big)
    \qquad\text{for scalar }X,Y,
\]
i.e.\ the mutual information of the bivariate Gaussian with the same
second moments. $I_G$ is exact when $(X,Y)$ is jointly Gaussian; for
general distributions it measures linear dependence only, and is neither
an upper nor a lower bound on the true mutual information. With this
convention, the loss terms admit the following correspondence.

\begin{center}
\begin{tabular}{lll}
\toprule
Loss term & Information-theoretic reading & Status \\
\midrule
BT invariance (stream $m$)
  & fidelity of $k_t^m$ to the horizon-$\gamma_m$ target:
    driving $C_{ii}\!\to\!1$ drives
  & Gaussian surrogate\\
  & $I_G\big(k_{t,i}^m;\,y_{t,i}^{\gamma_m}\big)\to\infty$ per coordinate
  &  \\
\addlinespace
BT redundancy (stream $m$)
  & within-stream decorrelation: linear redundancy

  & Gaussian surrogate \\
    &  $\sum_{i\ne j}\Corr(k_{t,i}^m,k_{t,j}^m)^2\to0$
  &  \\
\addlinespace
RSSM KL (stream $m$)
  & per-step compression:
    $I\big(z_t^m;o_t\mid h_t^m\big)\le
    \E_q\big[\KL\big(q_\phi^m\,\|\,p_\phi^m\big)\big]$
  & rigorous bound \\
\addlinespace
$\mathcal{L}_\perp$
  & cross-stream linear redundancy:
    $\|C^{m,n}\|_F^2\to0$
  & Gaussian surrogate \\
\bottomrule
\end{tabular}
\end{center}

Under this reading, each stream maximizes (surrogate) predictive fidelity
to a discounted future summary $e_t^{(\gamma_m)}$ at its own horizon,
subject to per-step compression, while $\mathcal{L}_\perp$ forces streams
to occupy linearly non-redundant subspaces. For $M=1$, $\gamma_1=0$ this
is exactly the successor-information-bottleneck reading of R2-Dreamer,
which the family therefore contains as its fastest point. It also gives a
controllable form of the observation that joint-embedding predictive
architectures tend to focus on slow features \citep{sobal2022jepa}: here
the horizon is an explicit dial $\gamma$, not an emergent tendency.
\section{Additional Experiments and Results}
\label{app:additional}
Unless stated otherwise, experiments in this appendix use the noisy-cue slow-context protocol of the main results ($T_{\mathrm{slow}}=200$ environment steps,$\sigma_{\mathrm{cue}}=0.3$, $10^6$ environment steps, $3$ seeds). In tables, the final return of a run is the mean of its last five evaluations, reported as mean $\pm$ s.d.\ over seeds.

\subsection{Aggregate statistics and additional Meta-World tasks}
\label{app:aggregate}
\begin{figure*}[htbp!]
\centering
\includegraphics[width=0.82\linewidth]{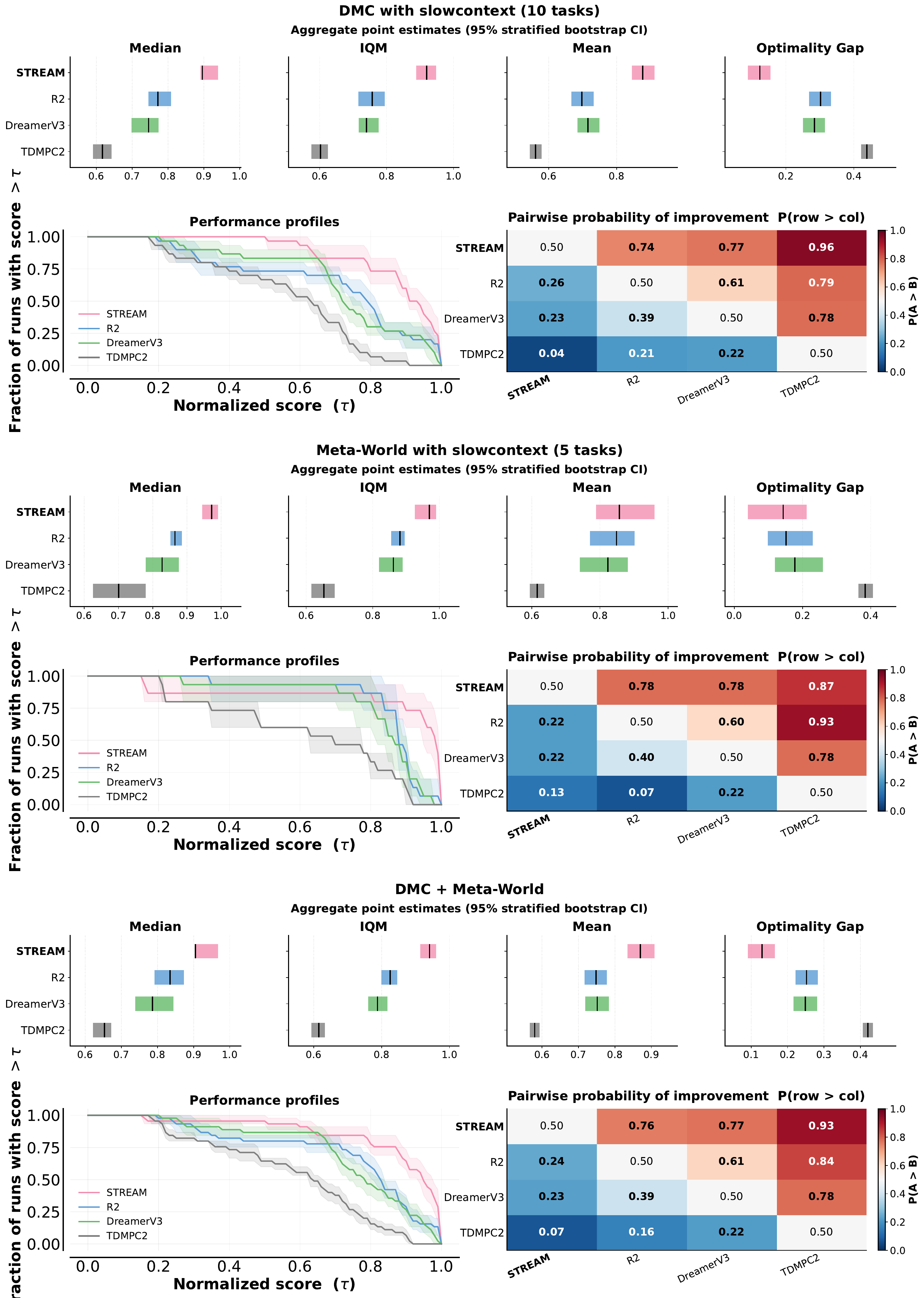}
\caption{\textbf{Aggregate statistical analysis.} Median, IQM, mean, and
optimality gap (95\% stratified-bootstrap CIs, per-task max-normalized), with
performance profiles and pairwise $P(\text{row}>\text{col})$, over slow-context DMC
(10 tasks), Meta-World (5 tasks), and their union, across $3$ seeds. \stream{}
separates from all baselines on every metric and dominates the performance
profiles.}
\label{fig:rliable_all}
\end{figure*}

We aggregate the per-task learning curves of Figure~\ref{fig:dmc-slowcontext-curves}
following the rliable protocol \citep{agarwal2021deep}, which reports
distribution-level statistics with stratified-bootstrap confidence intervals rather
than per-task means. Scores are per-task max-normalized before aggregation, and all
intervals are 95\% stratified-bootstrap CIs over the $15$ tasks $\times$ $3$ seeds.
Figure~\ref{fig:rliable_all} reports the median, interquartile mean (IQM), mean,
and optimality gap, together with performance profiles and the matrix of pairwise
probabilities of improvement $P(\text{row}>\text{col})$, for the slow-context DMC
suite, the slow-context Meta-World suite, and their union.

\paragraph{Point estimates.}
On the combined suite, \stream{} attains the highest median, IQM, and mean and the
smallest optimality gap, with confidence intervals separated from all three
baselines on every metric. The two amortized baselines, R2-Dreamer and DreamerV3,
overlap on all four statistics and are therefore statistically indistinguishable in
aggregate, so the improvement is attributable to the multi-timescale objective
rather than to being decoder-free or reconstruction-based. TD-MPC2 is the weakest
on the return-based statistics and has the largest optimality gap; as discussed in
the main text, its planner has no reward-model shortcut on these tasks. The same
ordering holds within each suite separately (top and middle blocks of
Figure~\ref{fig:rliable_all}).

\paragraph{Performance profiles.}
The performance profiles show the fraction of runs exceeding a normalized-score
threshold $\tau$. \stream{}'s profile stochastically dominates the baselines across
essentially the entire range of $\tau$: its curve lies above the others for all but
the smallest thresholds, indicating the advantage is broad across tasks and seeds
rather than driven by a few high-scoring runs.

\paragraph{Probability of improvement.}
The pairwise matrix gives the probability that a random \stream{} run exceeds a
random baseline run. On the combined suite \stream{} improves on R2-Dreamer,
DreamerV3, and TD-MPC2 with probability $0.76$, $0.77$, and $0.93$ respectively,
and the individual suites give consistent values ($0.74$--$0.78$ against the
Dreamer baselines, $0.87$--$0.96$ against TD-MPC2). Between the two amortized
baselines the probability is near chance ($0.61$), consistent with their
overlapping point estimates.

\paragraph{Additional Meta-World tasks.}
Table~\ref{tab:mw10} lists final returns on nine moving-target Meta-World tasks: the five of Figure~\ref{fig:dmc-slowcontext-curves} and four further tasks (Appendix~\ref{app:environments}), which were trained with the three Dreamer-family methods. \stream{} has the highest return on seven of the nine tasks; it is slightly behind R2-Dreamer on \texttt{plate-slide} and behind both baselines on \texttt{coffee-push}. The last column is the native Meta-World success flag, which marks an episode as successful if the success condition holds at any one step. With a drifting goal it does not measure tracking: a randomly initialized policy already reaches $1.00$ on \texttt{door-open}, $0.79$ on \texttt{dial-turn} and $0.64$ on \texttt{window-open}, and on \texttt{drawer-open} the flag stays near $0.3$ throughout training. Methods are therefore compared by return, the per-step tracking reward summed over the episode.

\begin{table}[h]
\centering
\small
\caption{Slow-context Meta-World, nine tasks (final return; nominal ceiling $5000$). The last column gives the native success signal for \stream{} / R2-Dreamer / DreamerV3.}
\label{tab:mw10}
\begin{tabular}{lcccc}
\toprule
Task & \stream{} & R2-Dreamer & DreamerV3 & native success \\
\midrule
\texttt{coffee-push} & $918\pm889$   & $1631\pm678$ & $1558\pm698$ & $0.93$ / $0.94$ / $0.96$ \\
\texttt{door-open}   & $3504\pm23$   & $2944\pm174$ & $2743\pm210$ & $1.00$ / $1.00$ / $1.00$ \\
\texttt{pick-place}  & $2155\pm171$  & $1939\pm123$ & $1938\pm46$  & $0.98$ / $0.97$ / $0.95$ \\
\texttt{reach}       & $2868\pm38$   & $2666\pm26$  & $2515\pm44$  & $1.00$ / $1.00$ / $1.00$ \\
\texttt{window-open} & $3227\pm152$  & $2946\pm94$  & $3102\pm130$ & $1.00$ / $1.00$ / $1.00$ \\
\midrule
\texttt{dial-turn}   & $3942\pm33$   & $3523\pm57$  & $3787\pm190$ & $0.91$ / $0.79$ / $0.85$ \\
\texttt{drawer-open} & $3597\pm64$   & $3455\pm150$ & $3492\pm180$ & $0.25$ / $0.27$ / $0.26$ \\
\texttt{plate-slide} & $4020\pm61$   & $4074\pm26$  & $3923\pm146$ & $1.00$ / $1.00$ / $0.98$ \\
\texttt{reach-wall}  & $4771\pm2$    & $4703\pm23$  & $4728\pm14$  & $1.00$ / $1.00$ / $1.00$ \\
\bottomrule
\end{tabular}
\end{table}

\subsection{Ablation studies}
\label{app:ablation}

\subsubsection{Experiment details}
The ablation uses four slow-context tasks chosen to span control types: two
high-inertia locomotion tasks (\texttt{cheetah-run}, \texttt{hopper-hop}), one
balance task (\texttt{cartpole-balance}), and one manipulation-style reaching task
(\texttt{finger-turn-easy}). All variants share \stream{}'s training setup, encoder,
actor--critic, replay, and optimizer, and differ only in the slow-stream
configuration; results are the noisy-cue setting ($\sigma_{\mathrm{cue}}=0.3$) over
$3$ seeds. Table~\ref{tab:ablation-configs} lists the seven configurations. The slow
stream is defined by two knobs, the low-pass leak $\alpha_S$ and the successor
discount $\gamma_S$, whose off-values ($\alpha_S{=}1$, $\gamma_S{=}0$) recover a
fast, instantaneous stream. \stream{} sets $(\alpha_S,\gamma_S)=(0.1,0.9)$ on its
slow stream and $(1,0)$ on its fast stream. The \emph{EMA target} configuration keeps this architecture and replaces the slow target $y_t^S$ by a causal exponential moving average of past embeddings, $\bar y_t=(1-\lambda)e_t+\lambda\bar y_{t-1}$ with $\lambda=0.9$. The aggregate of Figure~\ref{fig:ablation-bars} scores each run by the mean of its last three evaluations, normalizes each task by \stream{}'s mean, and reports the interquartile mean over the pooled $4$ tasks $\times$ $3$ seeds with a 95\% task-stratified bootstrap interval.

\begin{table}[htbp!]
\centering
\caption{Ablation configurations. Each row lists the leak $\alpha_S$ and successor
discount $\gamma_S$ of the two streams; ``--'' denotes a single-stream architecture.
All variants match \stream{} in every other respect.}
\label{tab:ablation-configs}
\setlength{\tabcolsep}{5pt}
\small
\begin{tabular}{@{}lcccc@{}}
\toprule
Configuration & \multicolumn{2}{c}{Stream 1} & \multicolumn{2}{c}{Stream 2} \\
              & $\alpha_S$ & $\gamma_S$ & $\alpha_S$ & $\gamma_S$ \\
\midrule
\stream{} (full)     & $1$   & $0$   & $0.1$ & $0.9$ \\
w/o slow dyn.        & $1$   & $0$   & $1$   & $0.9$ \\
w/o slow obj.        & $1$   & $0$   & $0.1$ & $0$   \\
two fast streams     & $1$   & $0$   & $1$   & $0$   \\
two slow streams     & $0.1$ & $0.9$ & $0.1$ & $0.9$ \\
single slow stream   & $0.1$ & $0.9$ & --    & --    \\
EMA target & $1$ & $0$ & $0.1$ & past EMA, $\lambda{=}0.9$ \\
\bottomrule
\end{tabular}
\end{table}

\subsubsection{Per-task results}
\begin{figure*}[htbp!]
\centering
\includegraphics[width=1\linewidth]{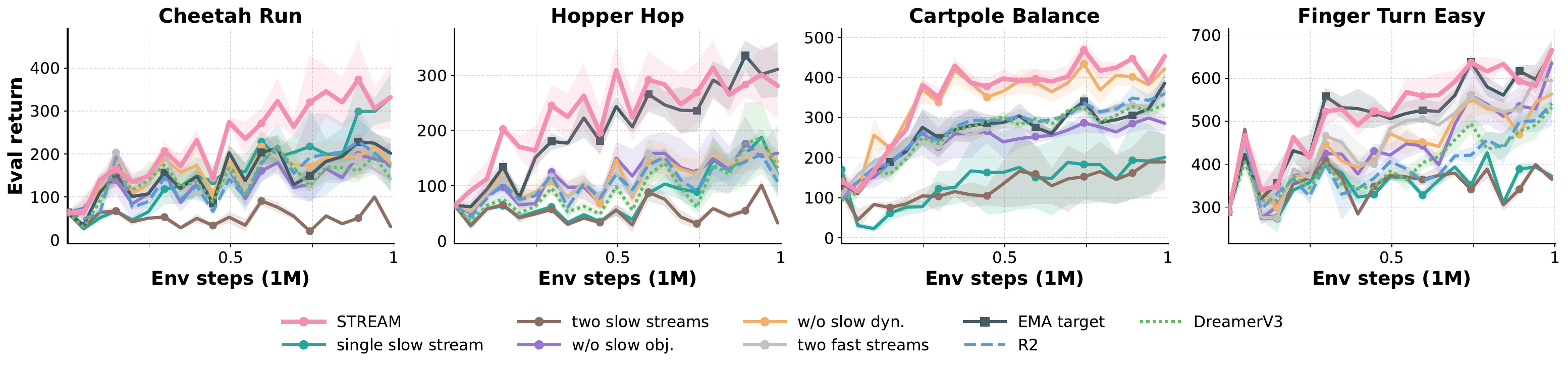}
\caption{\textbf{Per-task ablation learning curves} (noisy cue, mean $\pm$ standard error over
$3$ seeds). \stream{} is the best or tied-best configuration on every task.}
\label{fig:ablation_pertask}
\end{figure*}

Figure~\ref{fig:ablation_pertask} shows the per-task learning curves underlying the
aggregate of Figure~\ref{fig:ablation-bars}. \stream{} is the best or tied-best configuration on every task.
\emph{Single slow stream} matches it on \texttt{cheetah-run} but is far lower on the other three tasks, and the
\emph{EMA target} matches it on \texttt{hopper-hop} and \texttt{finger-turn-easy} but is at the single-stream level on
\texttt{cheetah-run} and \texttt{cartpole-balance}. \emph{Two slow streams} is the weakest configuration overall,
dropping far below the single-stream baselines on \texttt{cheetah-run} and
\texttt{hopper-hop}, where removing the fast stream leaves no reactive control. On
\texttt{cartpole-balance}, a low-inertia task, \emph{w/o slow dyn.} nearly matches
\stream{} while \emph{w/o slow obj.} lags, indicating the successor objective
carries the gain there and the low-pass update contributes little. On
\texttt{finger-turn-easy} the configurations with a fast stream converge late in training, mirroring
the weaker routing effect on finger tasks reported in the main text.

\subsubsection{Successor target versus past moving average}
Table~\ref{tab:abl-ema} gives the final returns of the \emph{EMA target} configuration. It matches \stream{} on \texttt{hopper-hop} and \texttt{finger-turn-easy} and is at R2-Dreamer's level on \texttt{cheetah-run} and \texttt{cartpole-balance}; in the aggregate of Figure~\ref{fig:ablation-bars} it reaches $0.86$ $[0.76,0.96]$, against $0.97$ $[0.89,1.09]$ for \stream{}. A shorter average with $\lambda=0.75$, the realized discount of the successor head (Appendix~\ref{app:gamma-hat}), is lower on both tasks tried ($132\pm25$ on \texttt{cheetah-run}, $216\pm105$ on \texttt{hopper-hop}).

\begin{table}[h]
\centering
\small
\caption{Successor target against a past moving-average target (final return).}
\label{tab:abl-ema}
\begin{tabular}{lccc}
\toprule
Task & \stream{} & EMA target, $\lambda=0.9$ & R2-Dreamer \\
\midrule
\texttt{cheetah-run}        & $352\pm113$ & $203\pm31$ & $183\pm119$ \\
\texttt{hopper-hop}         & $269\pm70$  & $301\pm73$ & $115\pm31$ \\
\texttt{cartpole-balance}   & $439\pm15$  & $372\pm24$ & $353\pm42$ \\
\texttt{finger-turn-easy}   & $645\pm7$   & $645\pm31$ & $526\pm35$ \\
\texttt{ChronoControl}-hard & $582\pm70$  & $497\pm32$ & $342\pm18$ \\
\bottomrule
\end{tabular}
\end{table}

To see what each target teaches the slow head, we apply the probes of Appendices~\ref{app:gamma-hat} and~\ref{app:encoder-cue} to the final checkpoints of both configurations (Table~\ref{tab:abl-heads}). The realized-horizon estimator is run twice: against future successor averages $e^{(\gamma)}$, and against causal past averages $\bar y^{(\lambda)}$ built with the recursion above, discarding the first $\lceil 5/(1-\lambda)\rceil$ steps of each episode. Each readout dimension takes its best-correlated candidate, and we report the median over dimensions and seeds; a value of $0$ means that no average in that direction fits better than the current embedding.

Successor-trained heads match a future average ($\hat\gamma=0.70$--$0.80$) and EMA-trained heads a past one ($\hat\lambda=0.85$--$0.90$). Both suppress the per-frame cue: its $R^2$ is $0.14$--$0.20$ for the EMA head and $0.11$--$0.44$ for the successor head, against $0.98$ or more for the encoder embedding ($0.60$--$0.64$ on \texttt{finger-turn-easy}). Both also recover the context ($R^2$ of $0.51$--$0.77$ for the EMA head and $0.48$--$0.73$ for the successor head). The two heads thus differ in temporal direction and not in cue removal. In closed loop both readouts trail the true context, by $4$--$12$ steps for the successor target and $9$--$10$ steps for the EMA target (cross-correlation peak on \texttt{cheetah-run} and \texttt{hopper-hop}).

\begin{table}[h]
\centering
\small
\caption{Slow heads trained with the successor target ($\gamma_S=0.9$) and with the past-EMA target ($\lambda=0.9$): realized horizons and held-out probe $R^2$ from the slow readout (mean over 3 seeds). $\dagger$: one of the three seeds gives a degenerate probe ($0.42$, $0.46$, $-1.98$).}
\label{tab:abl-heads}
\begin{tabular}{llcccc}
\toprule
Task & slow target & best future $\hat\gamma$ & best past $\hat\lambda$ & cue $R^2$ & $c$ $R^2$ \\
\midrule
\texttt{cheetah-run}      & successor & $0.80$ & $0.20$ & $0.15$ & $0.64$ \\
                          & past EMA  & $0.30$ & $0.90$ & $0.14$ & $0.69$ \\
\texttt{hopper-hop}       & successor & $0.70$ & $0.10$ & $0.40$ & $0.73$ \\
                          & past EMA  & $0.50$ & $0.90$ & $0.20$ & $0.77$ \\
\texttt{cartpole-balance} & successor & $0.75$ & $0.00$ & $-0.37^{\dagger}$ & $0.58$ \\
                          & past EMA  & $0.00$ & $0.85$ & $0.20$ & $0.69$ \\
\texttt{finger-turn-easy} & successor & $0.80$ & $0.40$ & $0.11$ & $0.48$ \\
                          & past EMA  & $0.60$ & $0.88$ & $0.14$ & $0.51$ \\
\bottomrule
\end{tabular}
\end{table}

\subsubsection{Further variants}
\paragraph{Filtered input.} Giving single-stream R2-Dreamer a non-learned moving average of the encoder embedding ($\lambda=0.9$) as an additional state input, held at its last value during imagination, yields $113\pm6$ on \texttt{cheetah-run} and $67\pm20$ on \texttt{hopper-hop}, below R2-Dreamer ($183\pm119$ and $115\pm31$). Low-pass filtering the input does not reproduce the gain of the slow stream.

\paragraph{Slow readout as policy input.} Appending the stop-gradient, layer-normalized slow readout $k_t^S$ to the inputs of the actor and the critic reaches $446\pm17$ on slow-context \texttt{walker-walk}, against $525\pm4$ for \stream{}. The policy does not benefit from reading the successor estimate in addition to the latent state.

\paragraph{Gradient path through the posteriors.} Each recurrent cell of \stream{} sees the other stream through a stop-gradient, while both posterior heads read the concatenated deterministic state $[h_t^F;h_t^S]$. Letting each posterior read only its own $h_t^m$ gives $377$, $575$ and $980$ at $T_{\mathrm{slow}}=100$, $200$ and $500$, against $382$, $504$ and $1026$ for \stream{} (\texttt{cheetah-run}, setting of Appendix~\ref{app:sens-drift}). The gain does not depend on this gradient path.

\subsection{Clean-cue and standard benchmarks}
\label{app:standard_dmc}
This section supports the main-text claim that \stream{}'s advantage is not merely
noise averaging and reports its behavior when no slow context
is present. We evaluate two settings on the ten DMC tasks. In the \emph{noise-free
slow-context} setting the drifting setpoint is retained but the on-screen cue is
clean ($\sigma_{\mathrm{cue}}{=}0$), so the target is readable from a single frame.
In the \emph{standard} setting the tasks are the unmodified DMC tasks, with no slow
context injected. Figure~\ref{fig:t4} shows the aggregate over the ten tasks (per-task max-normalized task-mean return, mean$\pm$std over $3$ seeds).

\begin{figure*}[htbp!]
\centering
\includegraphics[width=1\linewidth]{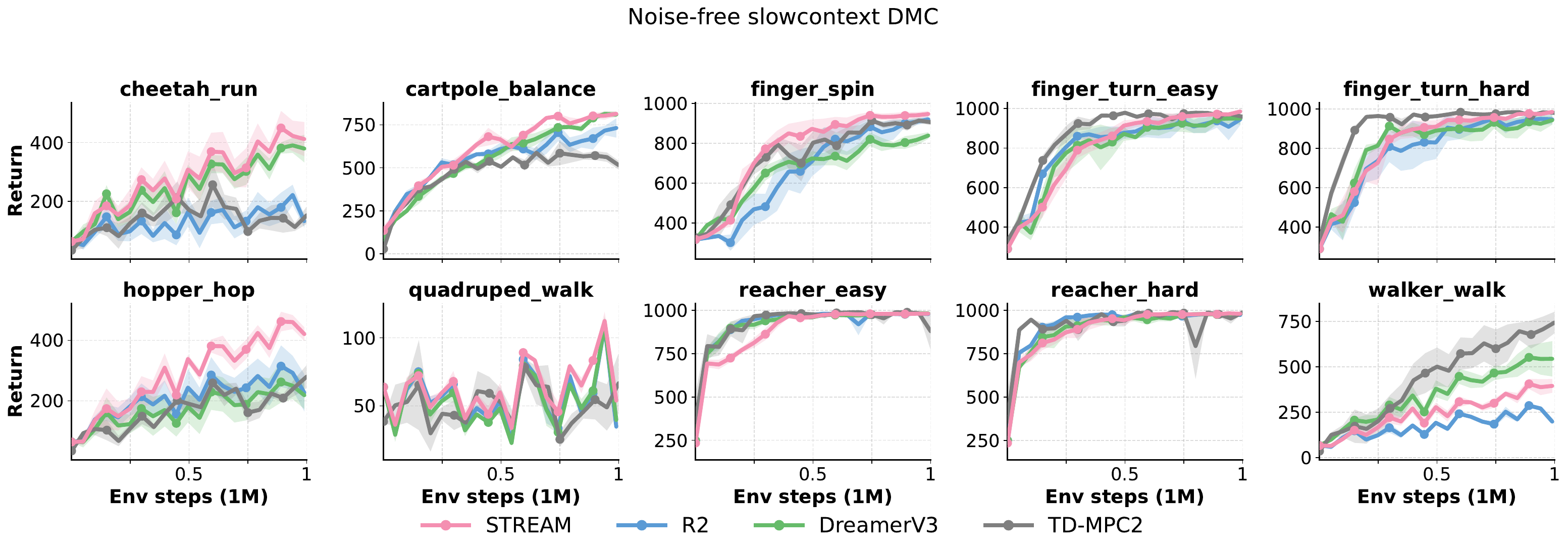}
\caption{\textbf{Per-task learning curves, noise-free slow-context DMC}
(mean$\pm$std over $3$ seeds).}
\label{fig:pertask-clean}
\end{figure*}

\paragraph{Clean-cue slow context.}
Figure~\ref{fig:t4} (left) shows that when the slow-context cue is made noise-free,
\stream{} still leads the other learned-policy methods in aggregate. Because the
setpoint is now recoverable from a single frame, any remaining advantage cannot be
attributed to averaging out cue noise; the slow stream supplies temporal
task-context structure that a clean single-frame cue does not already expose. The
per-task curves (Figure~\ref{fig:pertask-clean}) show the gain concentrated on the
high-inertia locomotion tasks (\texttt{cheetah\_run}, \texttt{hopper\_hop}), while
the near-saturated tasks (\texttt{reacher}, \texttt{cartpole}) are close across
methods, mirroring the noisy-cue pattern in the main text.

\begin{figure*}[htbp!]
\centering
\includegraphics[width=1\linewidth]{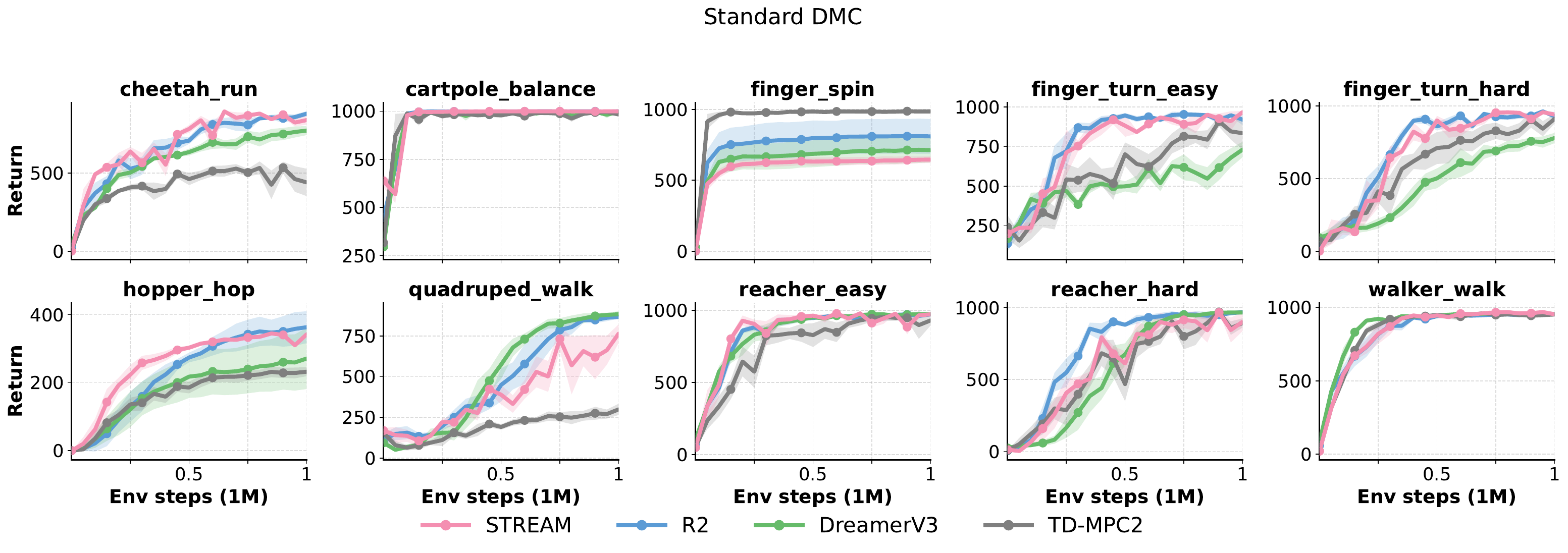}
\caption{\textbf{Per-task learning curves, standard DMC} (mean$\pm$std over $3$
seeds).}
\label{fig:pertask-standard}
\end{figure*}

\paragraph{Standard DMC.}
On the unmodified tasks, where no slow factor is present to integrate,
Figure~\ref{fig:t4} (right) shows all four methods clustered together, with \stream{} second behind R2-Dreamer.
The per-task curves (Figure~\ref{fig:pertask-standard}) show that
\stream{} tracks R2-Dreamer and DreamerV3 across the suite, trading
per-task wins and losses (for example, \texttt{finger\_spin} favors the
single-horizon methods while \texttt{hopper\_hop} favors \stream{}).
The baseline curves in these figures are those released with R2-Dreamer~\citep{morihira2026rdreamer}.
Table~\ref{tab:std-dmc} additionally compares \stream{} with R2-Dreamer re-run in our code base under the same protocol:
each method is ahead on five tasks, and the task means are $828$ and $855$.

\begin{table}[h]
\centering
\small
\caption{Unmodified DMC tasks, same code base and protocol for both methods (final return; per-seed values in brackets where seeds differ widely).}
\label{tab:std-dmc}
\begin{tabular}{lcc}
\toprule
Task & \stream{} & R2-Dreamer \\
\midrule
\texttt{cartpole-balance} & $1000\pm0$ & $999\pm1$ \\
\texttt{cheetah-run}      & $863\pm13$ & $856\pm20$ \\
\texttt{finger-spin}      & $646\pm35$ [598, 657, 683] & $739\pm173$ [983, 616, 616] \\
\texttt{finger-turn-easy} & $950\pm9$  & $951\pm16$ \\
\texttt{finger-turn-hard} & $907\pm34$ & $931\pm22$ \\
\texttt{hopper-hop}       & $345\pm3$  & $327\pm5$ \\
\texttt{quadruped-walk}   & $731\pm147$ [526, 854, 814] & $869\pm46$ [901, 901, 803] \\
\texttt{reacher-easy}     & $978\pm2$  & $957\pm15$ \\
\texttt{reacher-hard}     & $903\pm89$ [960, 778, 973] & $964\pm8$ \\
\texttt{walker-walk}      & $959\pm4$  & $955\pm6$ \\
\midrule
Task mean & $828$ & $855$ \\
\bottomrule
\end{tabular}
\end{table}

\paragraph{Standard Meta-World.}
On five unmodified Meta-World tasks (Table~\ref{tab:std-mw}), \stream{} and R2-Dreamer are level on \texttt{door-open} and \texttt{window-open} and close on \texttt{reach}; \stream{} is lower on \texttt{pick-place} and \texttt{coffee-push}, where one seed each stays low. The aggregate success IQM (last ten evaluations, 95\% stratified-bootstrap interval) is $0.93$ $[0.83,0.95]$ against $0.97$ $[0.94,0.98]$. Without a slow context, \stream{} thus stays close to R2-Dreamer and slightly below it.

\begin{table}[h]
\centering
\small
\caption{Unmodified Meta-World tasks, same code base and protocol for both methods (final success rate; per-seed values in brackets).}
\label{tab:std-mw}
\begin{tabular}{lcc}
\toprule
Task & \stream{} & R2-Dreamer \\
\midrule
\texttt{pick-place}  & $0.63\pm0.34$ [0.94, 0.16, 0.78] & $0.80\pm0.12$ [0.94, 0.64, 0.82] \\
\texttt{reach}       & $0.87\pm0.07$ [0.96, 0.86, 0.80] & $0.93\pm0.05$ [0.94, 0.86, 0.98] \\
\texttt{door-open}   & $1.00\pm0.00$ & $0.99\pm0.01$ \\
\texttt{coffee-push} & $0.67\pm0.21$ [0.40, 0.72, 0.90] & $0.95\pm0.02$ [0.96, 0.96, 0.92] \\
\texttt{window-open} & $1.00\pm0.00$ & $1.00\pm0.00$ \\
\bottomrule
\end{tabular}
\end{table}

\subsection{Realized-Horizon Measurement}
\label{app:gamma-hat}
This section measures the horizon the slow head actually realizes, supporting the
main-text claim (Figure~\ref{fig:gamma}).

\subsubsection{Why the nominal discount might not be the realized one}
The slow stream is trained with a successor bootstrap. Writing $e_t$ for the encoder
output and $\psi^S_t=\mathrm{sr\_head}(s^S_t,a_t)$ for the slow head, the target is
\begin{equation}
    y_t=(1-\gamma_S)\,e_t+\gamma_S\,\psi^S_{t+1},\qquad \gamma_S=0.9,
\end{equation}
so $\psi^S$ nominally summarizes an exponentially weighted future with timescale
$1/(1-\gamma_S)=10$ agent steps. This identification is not automatic. The loss is
Barlow Twins, which standardizes every dimension and is therefore invariant to
$k\mapsto a\,k+b$, whereas the bootstrap mixes in raw space. Any
$k_t=a\big[(1-\gamma_S)e_t+\gamma_S k_{t+1}\big]+b$ is thus also a minimizer, so the
effective discount is $a_i\gamma_S$ with $a_i$ unconstrained per dimension. We measure the
realized discount directly.

\subsubsection{Estimator}
Rather than query the network for its discount, we build ground-truth targets at a
range of candidate discounts and ask which one the trained head matches. For a
candidate $\gamma$ we form the exponentially weighted future encoding with the same
reverse recursion and boundary condition as training,
\begin{equation}
    e^{(\gamma)}_{T-1}=e_{T-1},\qquad
    e^{(\gamma)}_t=(1-\gamma)\,e_t+\gamma\,e^{(\gamma)}_{t+1},
\end{equation}
so any discrepancy reflects the trained head rather than a mismatched target
definition. Over a grid of $18$ values
$\gamma\in\{0,0.1,\dots,0.7,0.75,0.8,0.85,0.88,0.9,0.92,0.95,0.97,0.98,0.99\}$,
denser near $1$ where the timescale changes fastest, we assign each dimension
\begin{equation}
    \hat\gamma_i=\arg\max_{\gamma}\ \mathrm{corr}_t\big(\psi^S_{t,i},\,e^{(\gamma)}_{t,i}\big),
    \qquad \hat a_i=\hat\gamma_i/\gamma_S,
\end{equation}
where $\hat a_i$ directly estimates the unconstrained scale factor above. We use
correlation rather than squared error because Barlow Twins constrains only
per-dimension correlation and is affine-invariant, so correlation is the only
identifiable quantity.

We add three controls. A positive control runs the identical estimator on the
fast-stream projection $k^F=\mathrm{proj\_fast}(s^F)$, whose nominal discount is $0$.
A shuffled null recomputes the correlations against time-permuted encodings. A
truncation guard uses, for each $\gamma$, only timesteps with remaining horizon
$\ge\lceil 5/(1-\gamma)\rceil$ (neglected tail mass ${<}1\%$), with episodes extended
to $2000$ physics steps ($1000$ agent steps at action-repeat $2$) so that large
$\gamma$ stays well conditioned. We measure four tasks (\texttt{cheetah\_run},
\texttt{walker\_walk}, \texttt{hopper\_hop}, \texttt{cartpole\_balance}), three seeds
each, four on-policy episodes per seed, encoder width $D_e=1024$: $12{,}288$
dimensions in total.

\subsubsection{Results}
\begin{table}[htbp!]
\centering
\caption{Realized discount for the two heads, pooled over four tasks and three seeds.}
\label{tab:gamma-hat-summary}
\small
\begin{tabular}{@{}lccl@{}}
\toprule
Head (nominal $\gamma$) & median $\hat\gamma$ & $\hat a=\hat\gamma/\gamma_S$ & \\
\midrule
slow $\psi^S$ ($0.9$) & $0.75$ & $0.83$ & $95\%$ of dims $\hat\gamma{>}0.5$ \\
fast $k^F$ ($0$)      & $0.20$ & --     & $67\%$ of dims $\hat\gamma{<}0.3$ \\
\bottomrule
\end{tabular}
\end{table}

\begin{table}[htbp!]
\centering
\caption{Per-task results (median $\hat\gamma$ and $\hat a$ across three seeds; peak
correlation at the nominal $\gamma_S$, at $\hat\gamma$, and under the time-shuffled
null).}
\label{tab:gamma-hat-pertask}
\small
\setlength{\tabcolsep}{4pt}
\begin{tabular}{@{}lccccc@{}}
\toprule
Task & $\hat\gamma$ & $\hat a$ & corr @ $\gamma_S$ & corr @ $\hat\gamma$ & null \\
\midrule
cheetah run       & $0.80$ & $0.89$ & $0.47$--$0.56$ & $0.51$--$0.62$ & $0.033$ \\
walker walk       & $0.72$ & $0.80$ & $0.54$--$0.57$ & $0.63$--$0.64$ & $0.030$--$0.070$ \\
hopper hop        & $0.67$ & $0.74$ & $0.60$--$0.64$ & $0.73$--$0.79$ & $0.028$--$0.136$ \\
cartpole balance  & $0.77$ & $0.85$ & $0.57$--$0.71$ & $0.62$--$0.76$ & $0.040$--$0.052$ \\
\bottomrule
\end{tabular}
\end{table}

The realized discount is shorter than the nominal one but does not collapse. The
median is $\hat\gamma=0.75$ against $\gamma_S=0.9$ ($\hat a\approx0.83$, a shrinkage
of about $17\%$). We therefore report $\hat\gamma$ wherever the temporal extent of the
slow stream is discussed rather than treating the configured $\gamma_S$ as the
operative horizon.

The head does not degenerate into a second fast stream: $95\%$ of dimensions have
$\hat\gamma>0.5$ (median $0.75$), so the window is substantially longer than a single
step. The two heads are also cleanly separated in timescale, with nearly disjoint
$\hat\gamma$ distributions ($0.75$ vs $0.20$; Figure~\ref{fig:gamma}, right), so the
intended specialization is empirically real. Peak correlations of $0.51$--$0.79$ sit
far above the time-shuffled null of ${\approx}0.03$, ruling out autocorrelation
artifacts as the source of the signal. Finally, correlation at $\gamma_S$
($0.47$--$0.71$) is only slightly below correlation at $\hat\gamma$ ($0.51$--$0.79$),
so the objective at the configured discount is close to its achievable optimum: the
nominal value is imprecise but not misspecified. Appendix~\ref{app:sens-gamma} reports $\hat\gamma$ for other values of $\gamma_S$.

\subsection{Slow-Context Routing}
\label{app:Slow-Context}
This section reports the check behind the main-text claim (Figure~\ref{fig:routing})
that the split routes the slow context $c$ into the slow stream. The partition is
architectural and pre-specified: no training signal supervises which stream a factor
lands in, so whether the intended specialization emerges is an empirical question.

\subsubsection{Protocol}
For each task, seed, and model we roll out the trained deterministic policy for $16$
episodes, with the context following the standard slow
waypoint trajectory, logging the observation, action, and ground-truth latent factors
at every step. We record $K=7$ factors: the clean context $c$ (never observed by the
agent), the noisy on-screen cue, the measured tracked quantity $q_{\mathrm{meas}}$, and
four proprioceptive channels; \emph{body} denotes the pooled attribution mass of the
four proprioceptive channels.

Observations are replayed through the model's RSSM, and we take the posterior state the
actor actually consumes. For \stream{} this is $L=[s^F;s^S]$, a $2560$-dimensional
vector split as $1280$ fast and $1280$ slow. We analyze the actor input rather than an
internal activation because the claim concerns what the policy can read. For every
latent dimension $j$ and factor $f$ we fit a univariate linear regression $L_j\mapsto f$
on $11$ episodes and evaluate the held-out coefficient of determination on the remaining
$5$, clipping negatives to zero:
\begin{equation}
    R[j,f]=\max\!\big(0,\ R^2_{\mathrm{held\text{-}out}}(L_j\to f)\big)
    \in\mathbb{R}^{2560\times 7}.
\end{equation}
Univariate fits are used deliberately: under collinearity a multivariate solution
distributes weight arbitrarily across dimensions, destroying the per-dimension reading
the analysis depends on.

\subsubsection{Routing score and matched null}
Let the fraction of a factor's attribution mass carried by the slow block be
$\mathrm{share}_{\mathrm{slow}}(f)=\sum_{j\in\text{slow}}R[j,f]/\sum_j R[j,f]$, and
define the routing score
\begin{equation}
    \rho=\big|\,\mathrm{share}_{\mathrm{slow}}(c)-\mathrm{share}_{\mathrm{slow}}(\text{body})\,\big|\in[0,1].
\end{equation}
A value of $0$ means the two factors are distributed identically across the streams, so
the partition performs no separation; $1$ means they occupy disjoint blocks. Because
$\rho$ is a ratio statistic, it is not zero in expectation under a random partition, so
we report a matched random-split null: we draw $1280$ of the $2560$ dimensions uniformly
at random as a surrogate slow block, recompute $\rho$, repeat $200$ times, and take the
$95$th percentile. Matching the block size is essential, since the sampling variability
of $\rho$ depends on it.

The null height
varies across tasks with how many dimensions carry $c$'s mass: in
\texttt{quadruped\_walk} the mass concentrates on an effective $33$ dimensions
($1/\sum_j p_j^2$ with $p=R[:,c]/\sum R[:,c]$), so a random half is highly variable and
the null rises to $0.175$, whereas in \texttt{cheetah\_run} the mass spreads over
${\approx}134$ dimensions and the null is $0.081$.

\subsubsection{Results}
\begin{table}[htbp!]
\centering
\caption{Block-level routing of $c$ (mean$\pm$s.d.\ over seeds). ``seeds${>}$null''
counts seeds whose own routing score exceeds their own null. The last column is the
held-out $R^2$ of a full multivariate ridge probe for $c$, which gates whether $\rho$
is interpretable. $\dagger$: see limitations.}
\label{tab:routing}
\small
\setlength{\tabcolsep}{3.5pt}
\begin{tabular}{@{}lcccccc@{}}
\toprule
Task & $\rho$ & null$_{95}$ & $\times$chance & seeds${>}$null & $\mathrm{sh}_{\mathrm{slow}}(c)$ & $c$ ridge \\
\midrule
cheetah run       & $0.60$ & $0.081$ & $\mathbf{7.4}$ & $3/3$ & $0.98$ & $+0.70$ \\
hopper hop        & $0.60$ & $0.072$ & $\mathbf{8.3}$ & $3/3$ & $0.98$ & $+0.72$ \\
walker walk       & $0.59$ & $0.082$ & $\mathbf{7.1}$ & $3/3$ & $0.96$ & $+0.63$ \\
quadruped walk    & $0.43$ & $0.175$ & $\mathbf{2.5}$ & $3/3$ & $0.96$ & $+0.47$ \\
finger spin       & $0.24$ & $0.074$ & $\mathbf{3.2}$ & $3/3$ & $0.55$ & $+0.65$ \\
finger turn easy  & $0.28$ & $0.093$ & $3.0$ & $3/3$ & $0.71$ & $+0.09^\dagger$ \\
finger turn hard  & $0.34$ & $0.119$ & $2.9$ & $2/2^\dagger$ & $0.78$ & $+0.00^\dagger$ \\
reacher easy      & $0.10$ & $0.058$ & $1.8$ & $2/3$ & $0.41$ & $+0.74$ \\
cartpole balance  & $0.08$ & $0.061$ & $1.3$ & $3/3$ & $0.37$ & $+0.64$ \\
reacher hard      & $0.08$ & $0.082$ & $1.0$ & $1/3$ & $0.40$ & $+0.65$ \\
\bottomrule
\end{tabular}
\end{table}

On \texttt{cheetah\_run}, \texttt{hopper\_hop}, and \texttt{walker\_walk} the partition
places $96$--$98\%$ of $c$'s attribution mass in the slow stream, $7$--$8\times$ the
size-matched null, with $c$ itself strongly decodable (ridge $R^2$ $0.63$--$0.72$).
\texttt{quadruped\_walk} and \texttt{finger\_spin} are weaker but clearly above chance
($2.5\times$, $3.2\times$).

The effect is asymmetric rather than block-diagonal. Averaged over tasks,
$\mathrm{share}_{\mathrm{slow}}(c)=0.71$ whereas
$\mathrm{share}_{\mathrm{slow}}(\text{body})=0.42$: the slow stream is $c$'s territory,
but the fast stream is not the exclusive territory of body state, which appears on both
sides. Three tasks sit at chance
and are reported as such, drawn in grey in Figure~\ref{fig:routing}.

\subsection{Per-task tracking error and imagination drift}
\label{app:drift}
This section reports the two behavioral measurements behind the usability leg of the
mechanism argument (main-text Figure~\ref{fig:t3}): whether the retained slow context
is used to act (tracking error) and whether it survives imagined rollout (imagination
drift). Both use the noisy condition, three seeds per model, and
on-policy rollouts of the trained deterministic policy. Errors are mean$\pm$s.d.\ (tracking) or mean$\pm$s.e.\ (drift) over
seeds.

\subsubsection{Tracking error}
\begin{figure*}[htbp!]
\centering
\includegraphics[width=\linewidth]{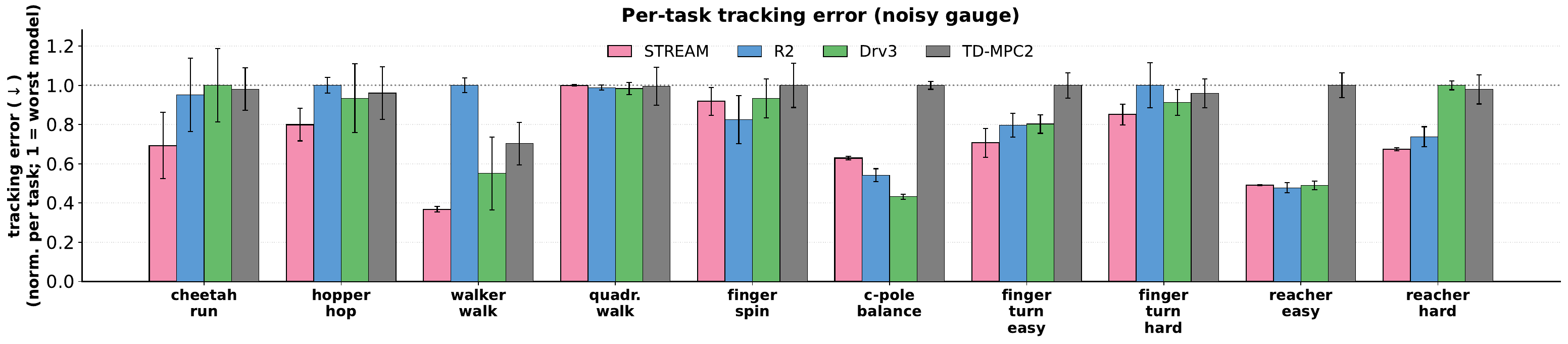}
\caption{\textbf{Per-task tracking error} (noisy \texttt{gauge}, per-task-max
normalized so $1.0$ is the worst model; lower is better; mean$\pm$s.d.\ over $3$ seeds).
}
\label{fig:tracking-pertask}
\end{figure*}

With $q_{\mathrm{meas}}$ the tracked physical quantity and $q^\star$ its commanded
setpoint, the tracking error is the pooled $\mathrm{RMSE}(q_{\mathrm{meas}},q^\star)$
over time and over the context dimension ($\mathtt{cdim}{=}2$ for the reacher tasks, $1$
otherwise). Figure~\ref{fig:tracking-pertask} normalizes each task by the worst
of the four models on that task (the per-task-max convention).

\stream{} attains the lowest raw tracking error on $6$ of $10$ tasks. The margins are largest where the slow context most directly governs the gait and the locomotion tasks generally.

\subsubsection{Imagination drift}
\begin{figure*}[htbp!]
\centering
\includegraphics[width=\linewidth]{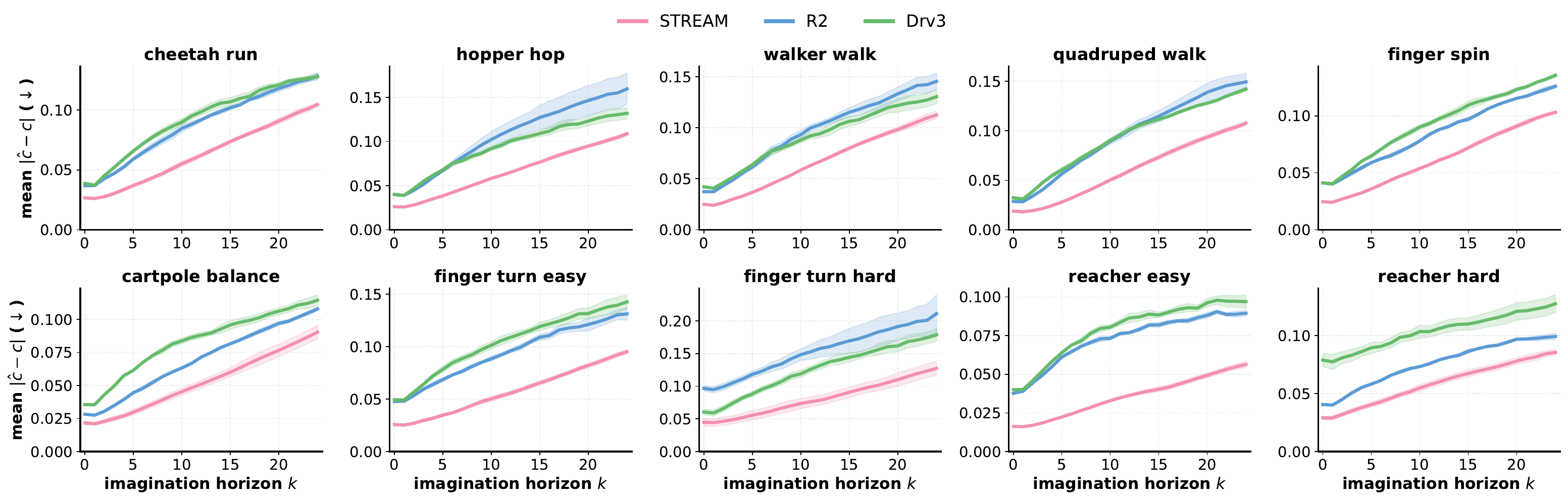}
\caption{\textbf{Per-task imagination drift} $|\hat c-c|$ over the open-loop horizon
$k$ (per-panel $y$-axis, mean$\pm$s.e.\ over $3$ seeds). \stream{} has the lowest drift
on all ten tasks; TD-MPC2 is off-scale and omitted (see text).}
\label{fig:cdrift-pertask}
\end{figure*}

Tracking error measures closed-loop behavior with a real observation available at every
step. Imagination drift measures the complementary open-loop property: once the model
imagines forward without new observations, does the slow context it holds decay? For
each model we fit a single linear ridge probe ($\alpha{=}100$) from the model's
slow-carrying deterministic state to the true context $c$ on grounded (observed)
trajectories. From start points spaced every
$12$ steps we imagine open-loop for $H{=}24$ steps, replaying the recorded actions so
that drift reflects latent dynamics rather than policy divergence, apply the same fixed
probe to the imagined states, and record
\begin{equation}
    \text{c-drift}(k)=\operatorname*{mean}_{\text{starts}}\big|\hat c(k)-c(k)\big|.
\end{equation}
Figure~\ref{fig:cdrift-pertask} shows one panel per task with a per-panel $y$-axis.

\stream{} has the lowest drift on all $10$ tasks across the full horizon.  Notably, tasks where \stream{}'s tracking advantage was weakest
or absent (\texttt{quadruped\_walk}, \texttt{cartpole\_balance}, the reachers) still show
a clear drift advantage, consistent with the two-stream design helping the model retain
the context under imagination even where closed-loop control is already saturated across
methods.

TD-MPC2 is shown for tracking but excluded from the drift figure. The drift metric
probes a property specific to imagination-based agents: Dreamer-style methods, including
\stream{}, learn their policy inside multi-step imagined rollouts, so the slow context
must remain decodable far into an open-loop rollout. TD-MPC2 does roll its latent model
forward, but only over the short horizon of its planner and under a
consistency-and-value objective that never requires the latent to preserve a slow factor
over tens of steps. Its decoded-$c$ error at $k{=}24$ is consequently about $100\times$
larger and on an incomparable scale. Plotting it on a shared panel would compress every
Dreamer-family curve to a flat line. We therefore omit rather than clip it.

\paragraph{Standard DMC.}
The unmodified DMC tasks have no slow context, so there we decode the joint positions along open-loop rollouts instead. \stream{} does not drift less than R2-Dreamer in this measure: the per-task-normalized drift IQM at horizon $48$ is $0.92$ against $0.82$ along each model's own trajectories, and $0.96$ against $0.89$ on shared trajectories (lower is better). The persistence advantage is specific to the slow context.

\subsection{The Encoder Carries the Cue; the Successor Head Integrates It}
\label{app:encoder-cue}
This section tests the mechanistic account behind \stream{}'s slow stream: that the
successor target integrates the encoder embedding over time and denoises the persistent
structure into the clean context $c$. The account rests on two premises: (i) $e_t$ reliably carries the noisy per-frame cue but
not the clean context $c$, and (ii) the slow successor head $\psi^S$ performs the
integration. We test both directly.

\subsubsection{Protocol}
On on-policy rollouts of the trained \stream{} policy, we extract at every step, exactly as training builds them:
the encoder embedding $e_t$, the slow state $s^S_t$, and the slow successor head
$\psi^S_t$. Against two ground-truth factors, the clean
context $c$ and the observed noisy cue, we fit held-out linear ridge probes
($\alpha{=}100$, per-dimension standardized), training on $11$ episodes and scoring
$R^2$ on the $5$ held out. The decisive quantity is the integration gain
$R^2(\psi^S\!\to c)-R^2(e\!\to c)$: positive means the successor head recovers context
that the encoder alone does not linearly expose.

Both premises hold on the tasks where the mechanism should matter. On the locomotion
tasks the encoder carries the noisy cue almost perfectly ($0.97$--$0.98$) yet exposes
the clean context only weakly ($0.28$--$0.36$); after the slow successor head integrates
it, the clean-context $R^2$ roughly doubles to $0.58$--$0.72$, a gain of $+0.30$ to
$+0.42$, exactly the pattern the denoising account predicts. Pooled over all $30$ runs,
$R^2(e\!\to\text{cue})=0.88$, $R^2(e\!\to c)=0.24$, and $R^2(\psi^S\!\to c)=0.50$; the
integration gain averages $+0.26$ and is positive in $97\%$ of runs.

A complementary control confirms the direction of the transformation. While the
encoder's cue readout is high ($0.88$ pooled), the successor head's is low
($R^2(\psi^S\!\to\text{cue})=0.15$ pooled): the integration does not copy $e$ forward but
discards the fast noisy cue and retains the slow context. A delayed copy of $e$ would keep both. A slow head trained on a past moving average also discards the cue (Appendix~\ref{app:ablation}).

\begin{figure*}[htbp!]
\centering
\includegraphics[width=\linewidth]{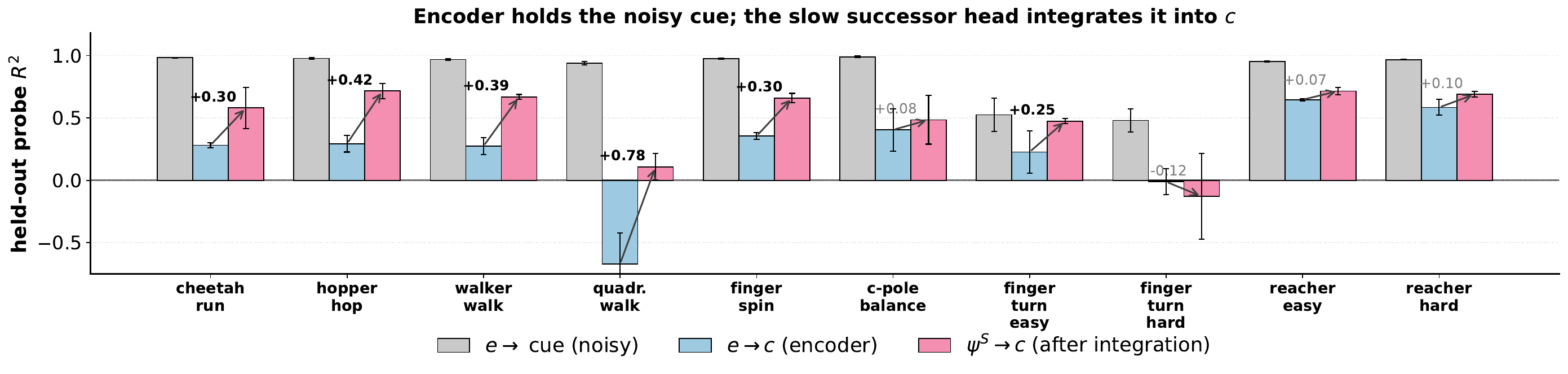}
\caption{\textbf{The encoder holds the noisy cue; the slow successor head integrates it
into $c$.} Held-out probe $R^2$ per task (mean$\pm$s.d.\ over three seeds): the encoder
decodes the noisy cue ($e\!\to$cue, grey) but not the clean context ($e\!\to c$, blue),
while the successor head recovers the context ($\psi^S\!\to c$, pink). Arrows mark the
integration gain. \texttt{quadruped\_walk} and \texttt{finger\_turn\_hard} are
degenerate (negative encoder baselines; see text).}
\label{fig:encoder-cue}
\end{figure*}

\subsection{Reward-free textured-room experiment}
\label{app:room}
This section gives the setup and the full results of the reward-free test of Section~\ref{sec:mechanism} (Figure~\ref{fig:room}, Table~\ref{tab:room}); Table~\ref{tab:room-full} lists all latent blocks in both conditions.

\begin{figure}[!htbp]
\centering
\begin{minipage}[b]{0.23\linewidth}\centering
\includegraphics[width=\linewidth]{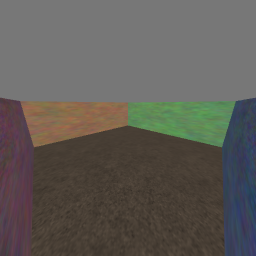}\\[2pt]{\small (a) the room}
\end{minipage}\hfill
\begin{minipage}[b]{0.23\linewidth}\centering
\includegraphics[width=\linewidth]{figures/room_A_map.png}\\[2pt]{\small (b) condition A, one walk}
\end{minipage}\hfill
\begin{minipage}[b]{0.23\linewidth}\centering
\includegraphics[width=\linewidth]{figures/room_B_map.png}\\[2pt]{\small (c) condition B, one walk}
\end{minipage}

\vspace{5pt}
\includegraphics[width=0.88\linewidth]{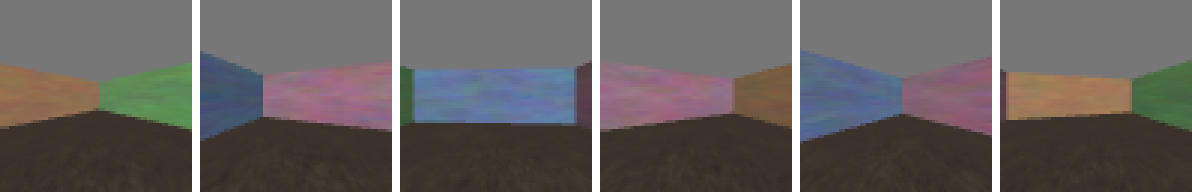}\\[2pt]
{\small (d) condition A, six consecutive model inputs}

\vspace{5pt}
\includegraphics[width=0.88\linewidth]{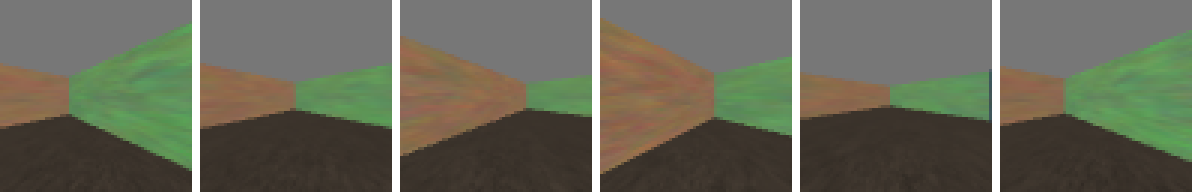}\\[2pt]
{\small (e) condition B, six consecutive model inputs}
\caption{The textured room. (a) The room seen from one corner. (b, c) Top-down view of one 400-step walk per condition; dots are colored by time from dark to bright, and the colored borders mark the four walls. (d, e) Six consecutive $64\times64$ inputs from these walks. In A the heading is redrawn at every step, so each frame faces different walls although the camera has hardly moved. In B the heading is almost constant, so the same walls stay in view while their apparent size changes with the redrawn position.}
\label{fig:room-env}
\end{figure}

\paragraph{Setup.} The environment is a $6\times6\times2$\,m room with four differently tinted pink-noise walls and a textured floor (Figure~\ref{fig:room-env}), rendered at $64\times64$ pixels with a $110^\circ$ field of view, following the slow-feature experiments of \citet{franzius2007slowness}. There is no reward and no policy. In condition A the position follows a random walk with momentum (correlation time of about $55$ steps) and the heading is redrawn at every step; in condition B the roles are swapped (heading correlation time of about $65$ steps). The \stream{} and R2-Dreamer world models are trained offline on $500$ episodes of $500$ steps for $60{,}000$ updates with the reward, continuation, actor and critic losses switched off. Ridge probes ($45$/$15$ episode split, 20-step burn-in) then decode position and heading from each latent block on held-out episodes. As a reference we train a three-layer quadratic hierarchical SFA network \citep{franzius2007slowness} on the same data.

\begin{table}[!htbp]
\centering
\small
\caption{Textured room: held-out probe $R^2$ (mean $\pm$ s.d.\ over 3 seeds; s.d.\ omitted where below $0.02$). $s_S$: slow state; $k^S$: slow readout. Lag: delay in steps at which the slow factor decoded from $k^S$ correlates best with the truth (positive: the decoded value trails).}
\label{tab:room-full}
\begin{tabular}{llccc}
\toprule
Condition & latent block & position & heading & lag of $k^S$ \\
\midrule
A (position slow) & R2-Dreamer latent                 & $0.994$ & $0.995$ & -- \\
 & \stream{} fast state $s_F$                          & $0.997$ & $0.990$ & -- \\
 & \stream{} $s_S$, $\gamma_S=0.5$                     & $0.996$ & $0.910$ & $0$ or $-1$ \\
 & \stream{} $s_S$, $\gamma_S=0.9$                     & $0.994$ & $0.436\pm0.130$ & $0$ or $-1$ \\
 & \stream{} $s_S$, $\gamma_S=0.98$                    & $0.994$ & $0.081\pm0.032$ & $0$ or $-1$ \\
 & \stream{} $k^S$, $\gamma_S=0.9$                     & $0.987$ & $0.244\pm0.093$ & $0$ or $-1$ \\
 & $s_S$, past-EMA target ($\lambda=0.9$)              & $0.995$ & $0.958$ & $+3$ \\
 & hierarchical SFA, 4 slowest features                & $0.907$ & $-0.001$ & -- \\
\midrule
B (heading slow) & R2-Dreamer latent                  & $0.979$ & $0.995$ & -- \\
 & \stream{} fast state $s_F$                          & $0.962$ & $0.999$ & -- \\
 & \stream{} $s_S$, $\gamma_S=0.9$                     & $0.769$ & $0.997$ & $0$ \\
 & $s_S$, past-EMA target ($\lambda=0.9$)              & $0.828\pm0.019$ & $0.996$ & $+4$ \\
 & hierarchical SFA, 4 slowest features                & $0.000$ & $0.953$ & -- \\
\bottomrule
\end{tabular}
\end{table}

\paragraph{Results.} R2-Dreamer's latent and \stream{}'s fast stream decode both factors in both conditions. The slow stream keeps the slow factor and suppresses the fast one, which is the heading in A and the position in B. In condition A the discount grades the effect, from R2-like at $\gamma_S=0.5$ (heading $R^2$ of $0.91$) to close to the SFA reference at $\gamma_S=0.98$ ($0.08$), while the position stays decodable with $R^2\ge0.99$; this is the continuum of Appendix~\ref{sec:endpoints} measured on a trained model. With the past-EMA target the slow state retains more of the fast factor ($0.96$ in A, $0.83$ in B), and the slow factor decoded from its readout trails the truth by three to four steps, whereas the successor readout peaks at lag $0$ or $-1$.

\clearpage
\section{Cognitive Plausibility of the Slow Objective}

\label{app:cognitive}

The slow stream is motivated computationally, but it also makes a cognitive prediction:
slowly changing features are a \emph{documented inductive bias} in human reinforcement
learning \citep{hedrich2024human}. This appendix asks whether our $\gamma$-successor objective
reproduces that human bias in isolation. We reimplement the single-step bandit of
\citet{hedrich2024human} and ask three questions: (i) does an instantaneous ($\gamma{=}0$, i.e.\
R2) objective reproduce the human slow-feature advantage; (ii) does the slow ($\gamma{=}0.9$)
objective; and (iii) \stream{}'s actual configuration preserve it. This isolates the representation objective from the world-model dynamics. We consider this experiment as a motivation check rather than a claim regarding architecture or performance.

\begin{figure*}[htbp!]
\centering
\includegraphics[width=0.9\linewidth]{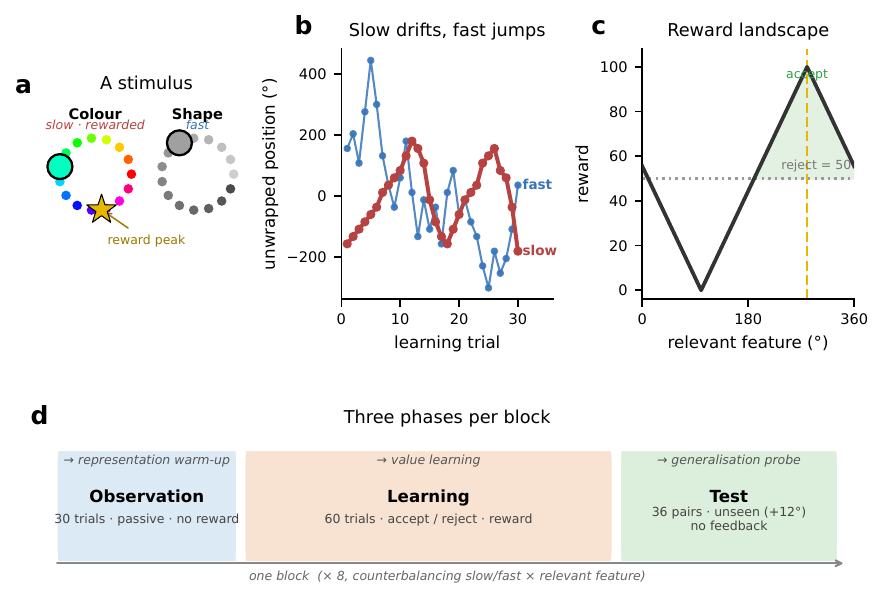}
\caption{\textbf{The single-step slow-feature bandit \citep{hedrich2024human}.}
\textbf{(a)} Each stimulus has two ring-valued features; one is slow, one is fast, and one is
rewarded (gold star: reward peak, which lies off the presented grid). \textbf{(b)} Within a block
the slow feature drifts in small steps while the fast feature jumps (angles unwrapped for
display). \textbf{(c)} Reward decreases with circular distance from the peak, rescaled to
$[0,100]$; rejecting pays $50$. \textbf{(d)} Three phases per block: passive observation
(30 trials; representation warm-up), accept/reject learning with reward (60 trials), and a 2-AFC
test over \emph{unseen} positions ($+12^\circ$) with no feedback (36 stratified pairs; the
generalisation probe). Eight blocks counterbalance slow/fast $\times$ relevant feature.}
\label{fig:cog-task}
\end{figure*}

\paragraph{Task.}
Figure~\ref{fig:cog-task} summarises the task. We keep the setting as the same in  \citet{hedrich2024human}. Each stimulus has two ring-valued features
(colour, shape) $\in[0,360^\circ)$ discretised to 15 positions $24^\circ$ apart. Within a block
one feature is slow and one is fast; both traverse all 15 positions once per lap
(sampled without replacement, no immediate repeats). The slow feature draws its next position
with probability $\propto\mathcal{N}(0,\sigma{=}30^\circ)$ over the signed circular step, so it
drifts; the fast feature draws uniformly subject to a minimum two-step jump (steps
of $0^\circ$ and $24^\circ$ are forbidden), so it \emph{jumps}. One feature is relevant:
reward decreases linearly with the circular distance $d_\circ$ between the relevant feature and a
hidden peak, $R=\mathrm{rescale}\big(180-d_\circ(\text{relevant},\text{peak})\big)$ to $[0,100]$,
while rejecting pays a fixed $50$. The peak lies \emph{off} the 15-position grid, so the
reward-maximising stimulus is never actually presented. Eight blocks counterbalance which feature
is slow and which is rewarded. Each block consists of three phases. First is a passive observation stream of 30 trials used for representation warm-up. This is followed by an accept/reject learning phase of 60 trials that includes reward feedback. Finally, there is a 2-AFC test involving 36 pairs at unseen feature positions shifted by $12^\circ$. These test pairs are stratified across three types (accept/accept, reject/reject, and mixed) and are further crossed with four reward-difference bins. The test is the key probe: it
asks whether an agent learned a feature$\,\to\,$value function that generalises, or merely
exploited within-block temporal continuity.

\paragraph{Learners.}
All learners share an identical Kalman-filter UCB value head and accept/reject rule; they
differ \emph{only} in the representation $\psi$ fed to it (Table~\ref{tab:cog-arms}). A fixed
von-Mises perceptual code $x\in\R^{30}$ (two $15$-d bumps, one per feature) feeds a learnable
projection $\phi$ ($d{=}16$) that is shaped during observation by a Barlow-Twins loss
$\BT(\phi(x_t),\sg[\,\cdot\,])$ against either the instantaneous embedding ($\gamma{=}0$) or the
$\gamma$-successor target $(1{-}\gamma)e_t+\gamma\,\sg[k^{}_{t+1}]$ ($\gamma{=}0.9$), exactly
mirroring the fast and slow streams in the main text. The \emph{slow-state} arm uses no learned
$\phi$ and instead low-passes the state; the \emph{WSLS} arm is the win-stay-lose-shift heuristic
that \citet{hedrich2024human} explicitly rule out. Crucially, \stream{} concatenates both
learned projections, $\psi=[\phi_{\mathrm{fast}}(x);\phi_{\mathrm{slow}}(x)]\in\R^{32}$, into the
\emph{same} value head, as \stream{}'s representation objective in the bandit setting.
\emph{slow-obj}\,($d{=}32$) is a capacity control: an isolated slow objective at the same total
dimensionality as \stream{}.

\begin{table}[htbp!]
\centering
\small
\caption{The learners differ only in the representation $\psi$; the value head is shared.}
\label{tab:cog-arms}
\begin{tabular}{ll}
\toprule
Arm & Representation $\psi$ fed to the shared value head \\
\midrule
R2 & $\phi(x)$, aligned to the \emph{instantaneous} embedding ($\gamma{=}0$), $d{=}16$ \\
slow objective & $\phi(x)$, aligned to the \emph{$\gamma$-successor} target ($\gamma{=}0.9$), $d{=}16$ \\
slow objective ($d{=}32$) & as above at $d{=}32$ (capacity control for \stream{}) \\
slow state & low-pass of the state (no learned $\phi$) \\
WSLS & win-stay-lose-shift (no feature$\to$value map) \\
\textbf{\stream{}} & $[\phi_{\mathrm{fast}}(x);\phi_{\mathrm{slow}}(x)]$ ($\gamma{=}0\,\oplus\,0.9$), $d{=}32$ \\
\bottomrule
\end{tabular}
\end{table}

\begin{figure*}[htbp!]
\centering
\includegraphics[width=0.8\linewidth]{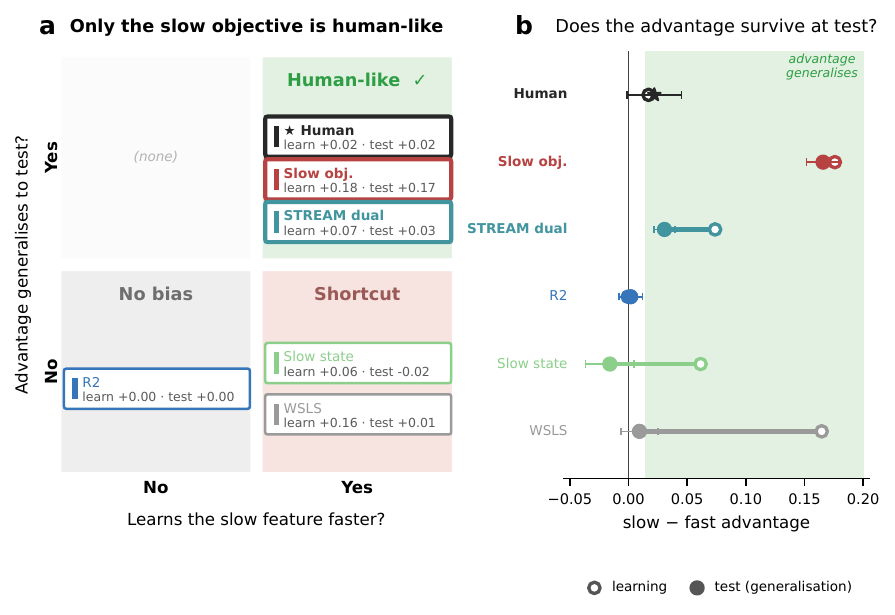}
\caption{\textbf{Only the slow objective reproduces the human slow-feature bias.}
\textbf{(a)} Each arm classified by whether it learns slow-relevant blocks faster
(\emph{x}) and whether that advantage generalises to the held-out test (\emph{y}).
Humans, the slow objective and \stream{} share the human-like cell; the instantaneous R2
baseline shows no bias; the low-pass slow-state and the excluded WSLS heuristic learn a slow
advantage that does not generalise. \textbf{(b)} The slow$-$fast advantage at learning
(open) and test (filled); it remains in the ``generalises'' band (green) at test only for
humans, the slow objective and \stream{}. Agent statistics: 100 seeds; humans:
$n{=}50$ \citep{hedrich2024human}.}
\label{fig:cog-motiv}
\end{figure*}

\paragraph{Sanity and generalization.}
The instantaneous (R2) objective shows no slow-over-fast learning advantage ($-0.001$, $d_z{=}-0.01$, $p{=}0.90$; Fig.~\ref{fig:cog-motiv}a, lower-left), so any asymmetry we observe elsewhere reflects the objective rather than the task itself.

The human signature is a slow advantage that generalizes to a held-out test, not one that only appears during learning. Only the slow objective reproduces it: a large slow-over-fast advantage in learning ($+0.176$, $d_z{=}2.38$, $p{=}8.6\times10^{-43}$) that persists at test ($+0.166$, $p{=}1.3\times10^{-41}$), with test accuracy well above chance ($0.77$). Humans behave the same way, generalizing to the test ($0.75\gg0.5$, $n{=}50$).

The remaining arms diverge from humans in two different ways. The win-stay-lose-shift heuristic that \citet{hedrich2024human} exclude reproduces the learning asymmetry ($+0.165$) but drops to chance at test ($0.50$, $p{=}0.77$). The low-pass slow-state develops a smaller learning advantage ($+0.061$) that does not carry to test ($-0.016$, $p{=}0.14$). Its raw test accuracy stays high ($0.75$), so the failure is not one of accuracy but of persistence.

Among the four arms, only the slow objective and \stream{} stays positive from learning to test and lands with humans in the human-like region of Fig.~\ref{fig:cog-motiv}(a,b).

\begin{figure*}[htbp!]
\centering
\includegraphics[width=0.8\linewidth]{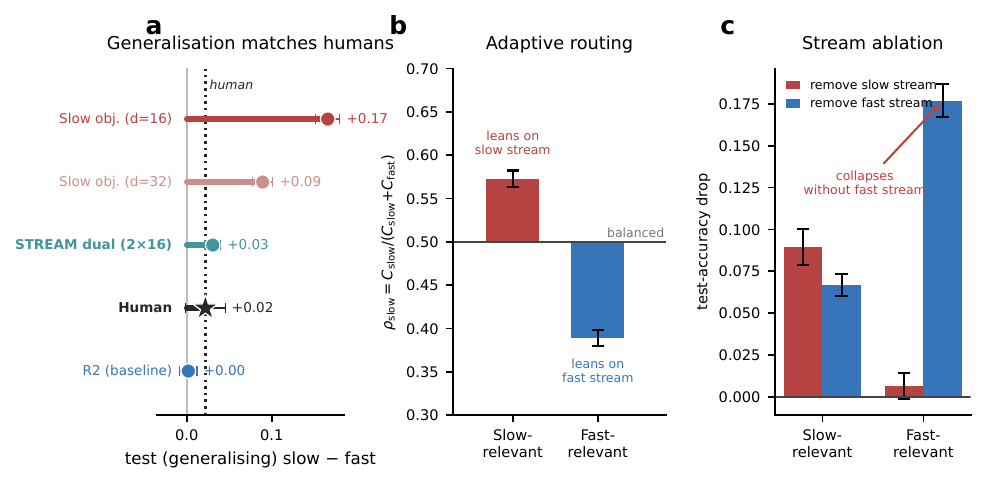}
\caption{\textbf{\stream{}'s dual objective is human-aligned.}
\textbf{(a)} Test-phase (generalising) slow$-$fast advantage. The R2 baseline has none; an
isolated slow objective overshoots the human level (dotted); \stream{}falls inside the
human interval ($+0.031$, 95\% CI $[+0.021,+0.040]$; human $+0.022$, CI $[-0.001,+0.045]$). The
$d{=}16$ / $d{=}32$ / $2{\times}16$ rows are a capacity control: at equal dimensionality the dual
arm is much gentler (isolated$-$dual gap $+0.059$, $p{<}10^{-10}$), so the effect is routing, not
capacity. \textbf{(b)} The shared value head leans on the slow stream in slow-relevant blocks and
on the fast stream in fast-relevant blocks ($\rho_{\mathrm{slow}}{=}0.57$ vs.\ $0.39$).
\textbf{(c)} Zeroing one stream's value weights produces a strong crossover interaction
($p{<}10^{-37}$), but an asymmetric one: the slow stream is dispensable for fast-relevant
generalisation ($0.006$, n.s.), whereas the fast stream is indispensable for fast-relevant
accuracy ($0.177$) and still contributes on slow-relevant blocks ($0.067$).
Models: 100 seeds; humans: $n{=}50$. Error bars: 95\% CI.}

\label{fig:cog-dual}
\end{figure*}

\paragraph{\stream{}'s dual objective.}
Running both objectives in parallel, which is \stream{}'s actual configuration, preserves the
human-aligned bias and separates \stream{} from its R2 baseline (Fig.~\ref{fig:cog-dual}). Since
the human signature is a slow advantage that generalizes, we compare arms on their test-phase
advantage (Fig.~\ref{fig:cog-dual}a). The R2 baseline shows none ($+0.002$, $p{=}0.72$), an
isolated slow objective overshoots the human level ($+0.166$), and \stream{} is statistically
indistinguishable from it: $+0.031$ (95\% CI $[+0.021,+0.040]$), lying inside the human interval
($+0.022$, CI $[-0.001,+0.045]$).

This calibration comes from the fast stream, not from reduced capacity. Matching an isolated slow
objective at $d{=}32$ against \stream{} at $2{\times}16$ (equal dimensionality), the isolated
version still overshoots while \stream{} does not (isolated$-$dual gap $+0.059$, $p{<}10^{-10}$),
so it is the routing between streams, not the parameter budget, that produces the human-level bias.

Two further results show the streams specialize by timescale. The shared value head relies more on
the slow stream in slow-relevant blocks and on the fast stream in fast-relevant ones
($\rho_{\mathrm{slow}}{=}0.57$ vs.\ $0.39$, $p{<}10^{-54}$; Fig.~\ref{fig:cog-dual}b). Stream
ablations produce a strong crossover interaction ($p{<}10^{-37}$; Fig.~\ref{fig:cog-dual}c):
removing the slow stream costs $0.089$ test accuracy on slow-relevant blocks but nothing
measurable on fast-relevant ones ($0.006$, $p{=}0.12$), whereas removing the fast stream collapses
fast-relevant accuracy ($0.177$) and costs a smaller but reliable $0.067$ on slow-relevant blocks.
The dissociation is thus asymmetric: the fast stream is selectively necessary for fast-relevant
generalization, while slow-relevant generalization draws on both streams.

\paragraph{Conclusion.}
This experiment isolates the representation objective in a single-step bandit, where the recurrent state and dynamics play no role. It shows that our slow objective is human-aligned: it reproduces the documented human slow-feature advantage and its generalization, which the instantaneous objective does not, and \stream{}'s dual configuration preserves this at a human-like magnitude through adaptive routing. We present it as cognitive grounding for the slow stream rather than as architectural or performance evidence.

\clearpage
\section{Sensitivity Analyses}
\label{app:sens}
This appendix gives the full results behind Section~\ref{sec:sensitivity}. Runs follow the protocol of Appendix~\ref{app:additional}.

\subsection{Slow discount}
\label{app:sens-gamma}
We vary $\gamma_S$ with $\alpha_S=0.1$ fixed. Table~\ref{tab:sens-gamma} gives the returns of Figure~\ref{fig:sweeps}a. Table~\ref{tab:sens-gamma-probe} adds the realized discount $\hat\gamma$ of the slow head (Appendix~\ref{app:gamma-hat}) and held-out probes from the slow readout $k^S$ to the noisy cue and to the clean context $c$ (Appendix~\ref{app:encoder-cue}).

\begin{table}[h]
\centering
\small
\caption{Slow-discount sweep: final return (per-seed values in brackets).}
\label{tab:sens-gamma}
\begin{tabular}{lcc}
\toprule
$\gamma_S$ & \texttt{cheetah-run} & \texttt{hopper-hop} \\
\midrule
$0$    & $185\pm62$ [265, 114, 177]  & $183\pm18$ [159, 191, 200] \\
$0.5$  & $196\pm22$ [209, 214, 165]  & $187\pm38$ [133, 216, 212] \\
$0.8$  & $364\pm187$ [166, 312, 614] & $348\pm84$ [441, 364, 238] \\
$0.9$ (default) & $352\pm113$ [511, 251, 295] & $269\pm70$ [368, 228, 212] \\
$0.95$ & $342\pm155$ [561, 224, 241] & $374\pm111$ [514, 242, 365] \\
$0.99$ & $399\pm182$ [415, 168, 613] & $274\pm98$ [198, 412, 213] \\
\midrule
R2-Dreamer & $183\pm119$ [350, 116, 81] & $115\pm31$ [109, 81, 156] \\
\bottomrule
\end{tabular}
\end{table}

\begin{table}[h]
\centering
\small
\caption{Slow-discount sweep: realized discount $\hat\gamma$ of the slow head, and held-out probe $R^2$ from the slow readout to the noisy cue and to the clean context $c$. The \texttt{cheetah-run} run at $\gamma_S=0$ (\emph{w/o slow obj.}) was not probed.}
\label{tab:sens-gamma-probe}
\begin{tabular}{lccc}
\toprule
$\gamma_S$ & $\hat\gamma$ & cue $R^2$ & $c$ $R^2$ \\
\midrule
\multicolumn{4}{l}{\texttt{cheetah-run}} \\
$0.5$  & $0.30$ & $0.93$ & $0.35$ \\
$0.8$  & $0.60$ & $0.76$ & $0.68$ \\
$0.9$ (default) & $0.80$ & $0.15$ & $0.64$ \\
$0.95$ & $0.85$ & $0.16$ & $0.74$ \\
$0.99$ & $0.85$ & $0.20$ & $0.69$ \\
\midrule
\multicolumn{4}{l}{\texttt{hopper-hop}} \\
$0$    & $0.10$ & $0.95$ & $0.33$ \\
$0.5$  & $0.30$ & $0.91$ & $0.53$ \\
$0.8$  & $0.40$ & $0.78$ & $0.74$ \\
$0.9$ (default) & $0.70$ & $0.40$ & $0.73$ \\
$0.95$ & $0.80$ & $0.23$ & $0.76$ \\
$0.99$ & $0.80$ & $0.23$ & $0.76$ \\
\bottomrule
\end{tabular}
\end{table}

Returns form a plateau for $\gamma_S\in[0.8,0.99]$ and fall to the level of the instantaneous target for $\gamma_S\le0.5$. The realized discount $\hat\gamma$ increases monotonically with $\gamma_S$ and saturates near $0.8$--$0.85$, below the nominal value, as expected from the scale freedom of the Barlow-Twins loss (Section~\ref{sec:mechanism}). With a longer discount the readout carries less of the per-frame cue and more of the clean context. The context $R^2$ is $0.33$--$0.35$ at the smallest discount measured, reaches $0.68$--$0.74$ at $\gamma_S=0.8$, where the return plateau begins, and stays at $0.64$--$0.76$ for larger discounts; the cue $R^2$ falls to $0.15$--$0.40$ from $\gamma_S=0.9$ on.

On \texttt{ChronoControl}-hard a single-seed sweep gives final returns of $491$, $531$, $494$, $584$ and $608$ for $\gamma_S=0$, $0.5$, $0.8$, $0.95$ and $0.99$ (default: $582\pm70$; R2-Dreamer: $342\pm18$). Here the low-pass slow state alone already exceeds R2-Dreamer, and longer discounts add a smaller gain.

\subsection{Low-pass gain}
\label{app:sens-alpha}
Table~\ref{tab:sens-alpha} varies $\alpha_S$ at $\gamma_S=0.9$ (Figure~\ref{fig:sweeps}b). The default $\alpha_S=0.1$ is best on both tasks. A factor of three in either direction lowers the return, and for $\alpha_S\ge0.5$, a time constant of at most two steps, it is at R2-Dreamer's level on \texttt{cheetah-run}. The time constant of the default, $1/\alpha_S=10$ steps, equals the nominal horizon of $\gamma_S=0.9$.

\begin{table}[h]
\centering
\small
\caption{Low-pass gain sweep: final return (per-seed values in brackets). $\alpha_S=1.0$ is the \emph{w/o slow dyn.}\ configuration of Appendix~\ref{app:ablation}.}
\label{tab:sens-alpha}
\begin{tabular}{lc}
\toprule
$\alpha_S$ & final return \\
\midrule
\multicolumn{2}{l}{\texttt{cheetah-run}} \\
$0.03$ & $256\pm55$ [334, 216, 219] \\
$0.1$ (default) & $352\pm113$ [511, 251, 295] \\
$0.3$  & $255\pm194$ [524, 171, 71] \\
$0.5$  & $184\pm35$ [231, 149, 171] \\
$1.0$  & $183\pm69$ [273, 103, 174] \\
R2-Dreamer & $183\pm119$ [350, 116, 81] \\
\midrule
\multicolumn{2}{l}{\texttt{hopper-hop}} \\
$0.03$ & $182\pm29$ [152, 221, 173] \\
$0.1$ (default) & $269\pm70$ [368, 228, 212] \\
$0.3$  & $161\pm48$ [108, 151, 225] \\
R2-Dreamer & $115\pm31$ [109, 81, 156] \\
\bottomrule
\end{tabular}
\end{table}

\subsection{Drift period}
\label{app:sens-drift}
Table~\ref{tab:sens-drift} crosses $\gamma_S\in\{0,0.9,1\}$ with the drift period $T_{\mathrm{slow}}$ on \texttt{cheetah-run}. The best discount increases with the period: $\gamma_S=0$ and $0.9$ are tied at $T_{\mathrm{slow}}=100$, $0.9$ is best at $200$, and $1$ is best at $500$, as expected if the useful horizon scales with the drift time. These runs show the setpoint as a colored patch instead of the gauge. An episode lasts at least four drift periods, so it has $2000$ environment steps at $T_{\mathrm{slow}}=500$ and $1000$ otherwise. The return ceiling is therefore $2000$ in the last row and $1000$ in the first two, and returns are comparable only within a row.

\begin{table}[h]
\centering
\small
\caption{Final return on \texttt{cheetah-run} for three drift periods (patch cue, mean over 3 seeds). The return ceiling is $1000$ for $T_{\mathrm{slow}}\le200$ and $2000$ for $T_{\mathrm{slow}}=500$.}
\label{tab:sens-drift}
\begin{tabular}{lccc}
\toprule
$T_{\mathrm{slow}}$ & $\gamma_S=0$ & $\gamma_S=0.9$ & $\gamma_S=1$ \\
\midrule
$100$ & $381$ & $382$  & $291$ \\
$200$ & $148$ & $504$  & $353$ \\
$500$ & $647$ & $1026$ & $1293$ \\
\bottomrule
\end{tabular}
\end{table}

\subsection{Abrupt changes}
\label{app:sens-abrupt}
\paragraph{Context jumps.} In the main tasks the context drifts along a piecewise-linear path. Here it is piecewise constant and jumps to a new random value every $T_{\mathrm{slow}}$ steps. \stream{} stays ahead of R2-Dreamer in return and tracking error (Table~\ref{tab:sens-jump}), with a smaller margin than under smooth drift. Aligned to the jump times, its tracking error shows no post-jump transient.

\begin{table}[h]
\centering
\small
\caption{Piecewise-constant context that jumps every $T_{\mathrm{slow}}$ steps. Tracking error as defined in Appendix~\ref{app:drift}, averaged over the episode.}
\label{tab:sens-jump}
\begin{tabular}{lcccc}
\toprule
 & \multicolumn{2}{c}{final return} & \multicolumn{2}{c}{tracking error} \\
\cmidrule(lr){2-3}\cmidrule(lr){4-5}
Task & \stream{} & R2-Dreamer & \stream{} & R2-Dreamer \\
\midrule
\texttt{cheetah-run} & $301\pm80$ & $188\pm9$ & $0.39$ & $0.54$ \\
\texttt{hopper-hop}  & $185\pm15$ & $121\pm9$ & $0.48$ & $0.54$ \\
\bottomrule
\end{tabular}
\end{table}

\paragraph{Hidden dynamics changes.} Following \citet{adaptiveworldmodels2024}, hidden dynamics parameters are resampled every $200$ environment steps within an episode and are never cued. Final returns are tied: $628\pm32$ / $598\pm26$ / $623\pm35$ on \texttt{cheetah-run} and $964$ / $956$ / $964$ on \texttt{walker-walk} for \stream{} / R2-Dreamer / DreamerV3. In this setting the hidden factor acts on the dynamics instead of the reward and changes abruptly, so it offers no slowly drifting context for the slow stream to integrate.

\end{document}